\documentclass{article} 
\PassOptionsToPackage{table}{xcolor}
\usepackage{iclr2027_conference,times}

\usepackage{amsmath,amsfonts,bm}

\def\eqref#1{equation~\ref{#1}}

\def\1{\bm{1}}

\DeclareMathAlphabet{\mathsfit}{\encodingdefault}{\sfdefault}{m}{sl}
\SetMathAlphabet{\mathsfit}{bold}{\encodingdefault}{\sfdefault}{bx}{n}

\usepackage{type1cm}
\usepackage{graphicx}
\usepackage{booktabs}
\usepackage{colortbl}
\usepackage{amssymb}
\usepackage{xspace}
\usepackage{multirow}
\usepackage[section]{placeins}
\usepackage{float}
\usepackage{adjustbox}
\usepackage{wrapfig}
\usepackage{longtable}
\usepackage{etoolbox}
\usepackage{algorithm}
\usepackage{algpseudocode}
\usepackage{mathtools}
\usepackage[breakable]{tcolorbox}
\usepackage{titletoc}
\usepackage{tabularx}
\usepackage{enumitem}
\usepackage{needspace}
\usepackage{makecell}
\usepackage{microtype}
\usepackage{tikz}
\usetikzlibrary{arrows.meta,calc,positioning,fit}

\makeatletter
\patchcmd{\LT@output}
  {\copy\LT@foot\vss}
  {\copy\LT@foot\vskip\z@\@plus1fil\@minus\normalbaselineskip}
  {}{}
\patchcmd{\LT@output}
  {\copy\LT@foot\vss}
  {\copy\LT@foot\vskip\z@\@plus1fil\@minus\normalbaselineskip}
  {}{}
\makeatother

\AtBeginEnvironment{figure}{%
  \setlength{\abovecaptionskip}{3pt}%
  \setlength{\belowcaptionskip}{0pt}%
}
\AtBeginEnvironment{wrapfigure}{%
  \setlength{\abovecaptionskip}{3pt}%
  \setlength{\belowcaptionskip}{0pt}%
}
\AtBeginEnvironment{table}{%
  \setlength{\abovecaptionskip}{0pt}%
  \setlength{\belowcaptionskip}{3pt}%
}
\AtBeginEnvironment{wraptable}{%
  \setlength{\abovecaptionskip}{0pt}%
  \setlength{\belowcaptionskip}{3pt}%
}

\newcommand{\method}{ESTA-Mem\xspace}
\newcommand{\tablebodyfont}{\fontsize{7.2pt}{8.3pt}\selectfont}

\newcommand{\indicator}{\mathbb{1}}

\definecolor{resultgreen}{HTML}{FFFFFF}
\definecolor{resultgreentext}{RGB}{24,120,62}
\definecolor{resultgreenbest}{HTML}{FFFFFF}
\definecolor{resultbesttext}{HTML}{000000}
\definecolor{resultredbest}{HTML}{FFFFFF}
\definecolor{resultredtext}{RGB}{150,30,30}
\definecolor{auditheader}{HTML}{FFFFFF}
\definecolor{auditstripe}{HTML}{FFFFFF}
\definecolor{auditblue}{RGB}{229,239,250}
\definecolor{auditamber}{HTML}{FFFFFF}
\definecolor{auditgray}{HTML}{FFFFFF}
\definecolor{auditpurple}{RGB}{241,234,248}

\definecolor{darkgreen}{RGB}{0,181,18}
\definecolor{darkred}{RGB}{252,90,90}
\definecolor{resultgreenink}{HTML}{137A3B}
\definecolor{DeltaBg}{HTML}{D4F2D7}
\definecolor{GainBgLight}{HTML}{D8EEDC}
\definecolor{GainBg}{HTML}{ADDDB7}
\definecolor{GainBgStrong}{HTML}{7FC58E}
\definecolor{SearchBg}{HTML}{C2E6F5}
\definecolor{AgenticBg}{HTML}{F5C2CC}
\definecolor{MathBg}{HTML}{E6D4F2}
\definecolor{ScienceBg}{HTML}{FBE0BC}
\definecolor{SourceBg}{HTML}{D9EAF7}
\definecolor{StateBg}{HTML}{DDF1E3}
\definecolor{LedgerBg}{HTML}{F6E0DA}
\definecolor{ControlBg}{HTML}{E8E1F4}

\newcommand{\gain}[1]{$\uparrow$ #1}
\newcommand{\loss}[1]{$\downarrow$ #1}
\newcommand{\resultbox}[2]{{\setlength{\fboxsep}{1.15pt}\colorbox{#1}{\strut\textbf{#2}}}}
\newcommand{\gaincell}[1]{\resultbox{GainBgLight}{\gain{#1}}}
\newcommand{\gaincellmid}[1]{\resultbox{GainBg}{\gain{#1}}}
\newcommand{\gaincellstrong}[1]{\resultbox{GainBgStrong}{\gain{#1}}}
\newcommand{\bestcell}[1]{\resultbox{GainBg}{#1}}
\newcommand{\keycell}[1]{\resultbox{GainBgStrong}{#1}}
\newcommand{\softloss}[1]{\cellcolor{darkred!16}\loss{#1}}
\newcommand{\tableheadrow}{\rowcolor{white}}
\newcommand{\tablebestrow}{\rowcolor{white}}

\definecolor{toolcardbox}{RGB}{240,248,255}
\definecolor{toolcardborder}{RGB}{52,52,173}
\definecolor{failbg}{RGB}{248,230,234}
\definecolor{failframe}{RGB}{176,36,24}
\definecolor{successbg}{RGB}{239,255,229}
\definecolor{successframe}{RGB}{34,139,34}

\newtcolorbox{exampleprompt}[1]{
  colback=toolcardbox,
  colframe=toolcardborder,
  coltitle=white,
  arc=1pt,
  boxrule=1pt,
  fonttitle=\bfseries,
  title=#1,
  left=5pt,
  right=5pt,
  top=5pt,
  bottom=5pt,
  before skip=1em,
  after skip=1em,
  fontupper=\small,
  breakable,
  width=\linewidth
}

\newtcolorbox{tracebox}[3]{
  colback=#1,
  colframe=#2,
  coltitle=white,
  arc=1pt,
  boxrule=1pt,
  fonttitle=\bfseries,
  title=#3,
  left=5pt,
  right=5pt,
  top=5pt,
  bottom=5pt,
  before skip=7pt,
  after skip=7pt,
  fontupper=\small,
  breakable,
  width=\linewidth
}

\newtcolorbox{tracecode}[1]{
  colback=#1,
  colframe=#1,
  arc=1pt,
  boxrule=0pt,
  top=2pt,
  bottom=2pt,
  left=3pt,
  right=3pt,
  boxsep=0pt,
  fontupper=\ttfamily\fontsize{7.7}{9.2}\selectfont,
  breakable
}

\newlist{traceitems}{itemize}{1}
\setlist[traceitems]{label=\textbullet,leftmargin=1.25em,itemsep=1.5pt,topsep=2pt,parsep=0pt}

\usepackage{hyperref}
\usepackage{url}

\title{ESTA-Mem: Compiling Multi-Agent\\
Trajectories into Auditable Memory for\\
High-Resolution Visual Reasoning}

\author{Ziwei Yan\textsuperscript{1,*}, Yunkai Dang\textsuperscript{1,*}, Tianyu Ding\textsuperscript{2}, Qi Fan\textsuperscript{1}, Wenbin Li\textsuperscript{1,\ensuremath{\dagger}}, Yang Gao\textsuperscript{1} \\
  \normalfont\textsuperscript{1}School of Intelligence Science and Technology, Nanjing University \quad \textsuperscript{2}Microsoft
}

\hypersetup{
  pdftitle={ESTA-Mem: Compiling Multi-Agent Trajectories into Auditable Memory for High-Resolution Visual Reasoning},
  pdfauthor={Ziwei Yan, Yunkai Dang, Tianyu Ding, Qi Fan, Wenbin Li, Yang Gao}
}

\iclrfinalcopy
\begin{document}

\maketitle
\fancyhead{}
\begingroup
\renewcommand{\thefootnote}{\fnsymbol{footnote}}
\footnotetext[1]{These authors contributed equally.}
\renewcommand{\thefootnote}{\ensuremath{\dagger}}
\footnotetext[2]{Corresponding author: \texttt{liwenbin@nju.edu.cn} or \texttt{yanziwei@smail.nju.edu.cn}.}
\endgroup

\begin{abstract}
Cognitive science shows that human visual memory binds observations to their sources for reliable decisions.
In recent years, multimodal large language models (MLLMs) have approached human visual reasoning ability, but processing high-resolution images remains challenging.
Existing agent methods enhance the visual perception ability of MLLMs, and multi-agent systems further improve complex reasoning by splitting tasks and assigning them to specialized roles.
However, as multi-agent interactions increase, the shared history grows longer without clear links between visual findings and reasoning conclusions.
Inspired by cognitive science, we propose \mbox{ESTA-Mem}, an \emph{\textbf{E}vent-\textbf{S}ourced, \textbf{T}yped, and \textbf{A}uditable} Memory system that integrates interaction history into an evolving task state.
Linked structures explicitly bind candidate answers to corresponding observations and verification records, while a memory agent proposes updates.
Each agent receives these relations through a view tailored to its role, avoiding repeated reconstruction from mixed histories.
This clarifies the current task state and next steps for each agent, making memory an active driver of multi-agent visual reasoning.
We test our method on five high-resolution benchmarks.
ESTA-Mem improves the baseline by 2.6 and 4.2 percentage points on V$^\star$ and TreeBench, respectively, and outperforms the compared memory methods. 
Results show that memory organization itself matters, improving visual reasoning without stronger models or longer reasoning.
\end{abstract}

\section{Introduction}
\label{sec:introduction}

\begingroup
\setlength{\intextsep}{2pt}
\setlength{\columnsep}{4pt}
\begin{wrapfigure}[12]{r}{0.29\textwidth}
\centering
\includegraphics[width=\linewidth]{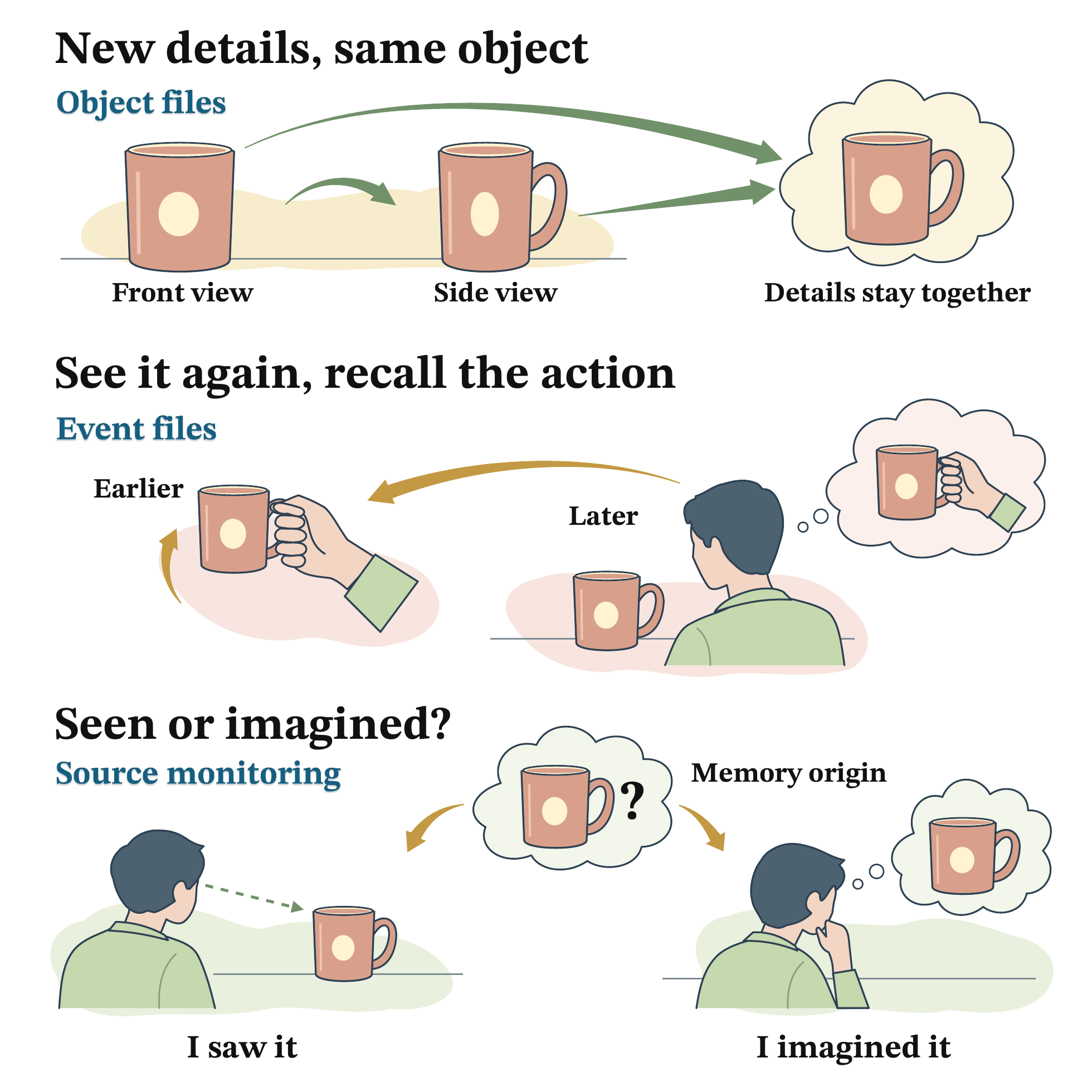}
\par\vspace{-1pt}
\setlength{\abovecaptionskip}{0pt}
\caption{Cognitive basis.}
\label{fig:cognitive_foundations}
\end{wrapfigure}
Cognitive research suggests that people link new and previously seen details of an object, 
keeping them together in object files~\citep{kahneman1992reviewing}.
Related research further suggests that event files link what we see to what we do~\citep{hommel1998event}.
Humans also try to distinguish what they saw from what they imagined, a process called source monitoring~\citep{johnson1993source}.
Consider seeing and using a cup, as illustrated in Figure~\ref{fig:cognitive_foundations}.
We recognize that its front and side views show the same cup, and seeing it again may remind us of holding it.
We may also wonder whether a detail on the cup was seen or only imagined.
These processes suggest that human visual memory does not passively accumulate what was seen.
It organizes links among objects, experiences, and sources to provide a basis for later judgments.

\begin{figure}[t]
\centering
\includegraphics[width=0.98\textwidth]{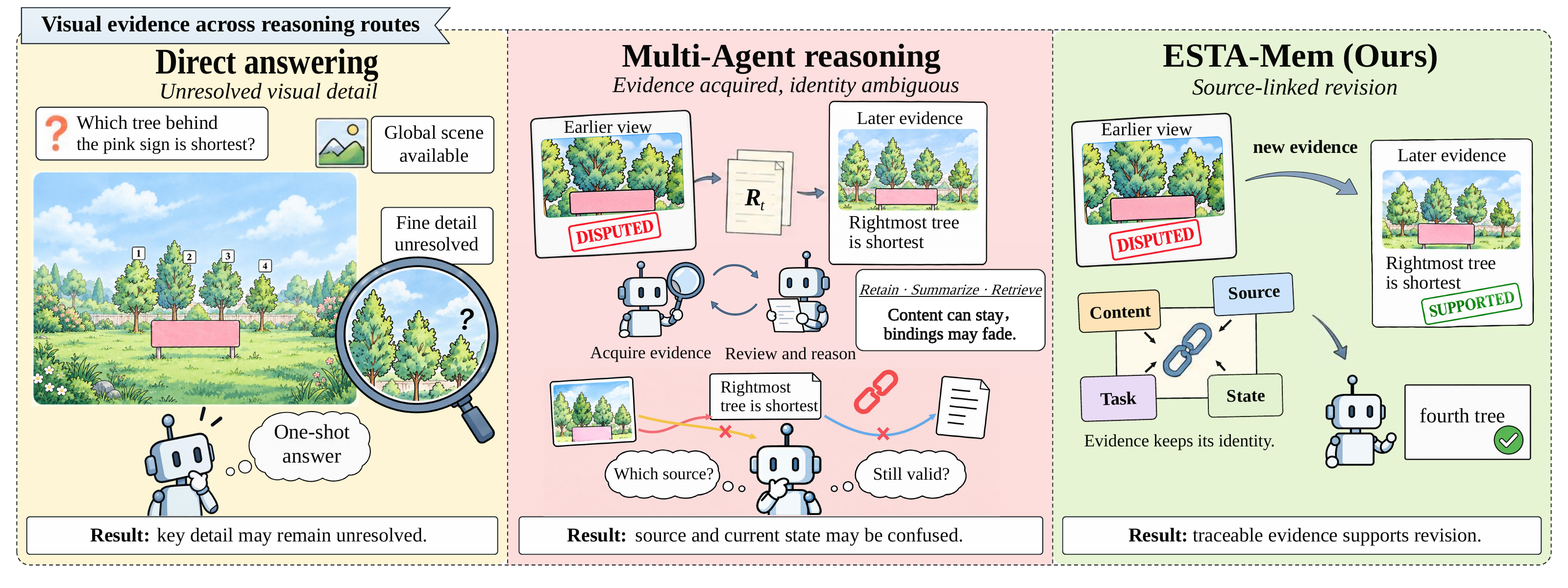}
\vspace{-0.1em}
\caption{Left: direct answers may miss details. Middle: agent histories can obscure observation sources and review states. Right: ESTA-Mem preserves these links to guide answer revision.}
\label{fig:intro_teaser}
\end{figure}

How, then, do artificial systems organize and use visual information?
In recent years, multimodal large language models (MLLMs) have demonstrated the ability to answer natural-language questions about images~\citep{li2023blip,liu2023visual,bai2025qwen3}.
However, many real-world applications, such as remote sensing and autonomous driving, require high-resolution images to capture fine details~\citep{wang2025xlrs,ding2025hilm,zhang2025mme}.
As illustrated in Figure~\ref{fig:intro_teaser} (left), MLLMs that answer directly from a global view may miss information required to answer correctly.
To address this limitation, recent work equips MLLMs with active visual exploration.
These systems use guided search and zooming to locate useful details~\citep{wu2024v,shen2025zoomeye}, reinforcement learning to decide where to look~\citep{zheng2026deepeyes,su2026pixel}, hierarchical scanning to examine an image at multiple scales~\citep{li2026deepscan}, or adaptive scanning to change the search when the current view is insufficient~\citep{li2026cvsearch}.
However, jointly handling visual localization, cross-region reasoning, and verification can place an added burden on a single agent.
\par
\endgroup

Unlike these single-agent systems, multi-agent systems distribute these responsibilities across specialized roles, allowing agents to focus on subtasks while exchanging findings and feedback.
AutoGen~\citep{wu2023autogen} connects diverse agents through conversation, while MetaGPT~\citep{hong2024metagpt} coordinates specialized roles through standardized development workflows.
Subsequent work explores memory mechanisms that organize information from past interactions to support decisions.
For example, MemGPT~\citep{packer2023memgpt} manages memory tiers, A-MEM~\citep{xu2026mem} links notes, and G-Memory~\citep{zhang2026g} organizes multi-agent experience.
However, these methods primarily categorize and organize past records without explicitly preserving the relations among observations, candidate answers, and reviews within the current reasoning trajectory.
\textit{Later agents repeatedly reconstruct these relations independently from history and risk linking evidence or feedback to the wrong claim.} Figure~\ref{fig:intro_teaser} (middle) illustrates the consequence: although the observations and reasoning steps are retained, later agents struggle to reconstruct these relations from separate records, leaving them uncertain about which source produced a claim and whether it is still valid.

Inspired by the cognitive research above, we introduce ESTA-Mem, an \emph{\textbf{E}vent-\textbf{S}ourced, \textbf{T}yped, and \textbf{A}uditable} Memory system that compiles histories into a task state that evolves during reasoning.
To reduce the risk of linking evidence or reviews to the wrong judgment, 
ESTA-Mem links three structures: a state tree organizing evidence combinations, a provenance graph preserving source and task links, and a candidate ledger tracking each candidate's evidence and reviews. 
To keep these links up to date as reasoning proceeds, a memory agent proposes updates to evidence associations and review states.
Role-specific views clarify these relations by providing relevant evidence and its updated status when agents consult memory, easing the burden of repeatedly reconstructing them from history.
The memory system thus shifts from organizing history to explicitly maintaining reasoning state across roles, evolving from a passive participant into an active driver of visual reasoning.

Our evaluation spans V$^\star$, TreeBench, HRBench-4K, HRBench-8K, and XLRS-Bench Lite. 
ESTA-Mem improves the full-history multi-agent baseline on all five benchmarks, including gains of 2.6 points on V$^\star$ and 4.2 points on TreeBench. 
Subsequent experiments show consistent gains across reasoning steps, strong late-stage error correction, and advantages over alternative memory methods.
A grouped analysis shows larger gains on tasks requiring evidence integration across image regions and reasoning steps.
Role-conditioned views reduce the memory text delivered to agents by 92.88\%.

Our contributions in this work are threefold:
\begin{itemize}[itemsep=2pt,parsep=0pt,topsep=2pt,partopsep=0pt]
    \item We recast multi-agent memory as online task-state compilation and introduce ESTA-Mem, turning passive history storage into an active driver of multi-agent visual reasoning.
    \item We develop an event-sourced, typed, and auditable memory compiler with role-conditioned readouts, which resolves uncertainty over each claim's source and validity, eliminates repeated evidence relation reconstruction from mixed histories, and prevents misreading.
    \item We demonstrate gains on five benchmarks, supported by memory comparisons, component ablations, and reasoning-budget analyses, with larger gains on complex multi-step reasoning.
\end{itemize}

\section{Related Work}
\label{sec:related_work}

\textbf{Multimodal large language models.}
MLLMs connect visual representations with language models to support image understanding and instruction following. 
BLIP-2~\citep{li2023blip} bridges pretrained vision and language models, while LLaVA~\citep{liu2023visual} develops multimodal instruction following through visual instruction tuning. 
LLaVA-OneVision~\citep{li2024llava} extends this capability across single-image, multi-image, and video tasks.
InternVL3~\citep{zhu2025internvl3} and the Qwen-VL series~\citep{bai2025qwen25vltechnicalreport,bai2025qwen3} further advance visual perception and multimodal reasoning through model and training improvements.
These models strengthen perception and reasoning but leave observations across regions and steps unorganized, which we address through online task-state compilation.

\textbf{Visual agent reasoning.}
Visual agents extend direct answering with regional inspection, tool use, and feedback.
V$^\star$~\citep{wu2024v}, ZoomEye~\citep{shen2025zoomeye}, and CVSearch~\citep{li2026cvsearch} guide search toward fine-grained image details needed to answer the question. 
PixelReasoner~\citep{su2026pixel}, DeepEyes~\citep{zheng2026deepeyes}, and DeepEyesV2~\citep{hong2026deepeyesv2} train models to integrate reasoning with visual operations and tool use.
Evidence organization also supports this process: DeepScan~\citep{li2026deepscan} aggregates multiscale views in a hybrid evidence memory, while TreeVGR~\citep{wang2026traceable} jointly trains localization and reasoning to produce traceable visual evidence.
Complementing these visual agents, AutoGen~\citep{wu2023autogen} and MetaGPT~\citep{hong2024metagpt} provide general frameworks for role-based collaboration.
MATA~\citep{cai2026mata} learns agent selection for visual reasoning, while AgentFlow~\citep{li2026flow} coordinates planning, execution, verification, and generation through evolving memory and optimizes the planner within the interaction loop.
These approaches strengthen visual search and agent coordination, but do not preserve how observations relate to candidate answers and later reviews.
Our method addresses this gap and complements them by maintaining these relations across steps and roles.

\textbf{Memory for language, multimodal, and multi-agent systems.}
Agent memory supports reuse of past information through structured storage and selective retrieval.
A-MEM~\citep{xu2026mem}, Mem0~\citep{chhikara2025mem0}, and AMA-Agent~\citep{zhao2026ama} organize linked notes, persistent facts, and causal relations, respectively. 
Beyond individual language agents, G-Memory~\citep{zhang2026g} supports cross-trial multi-agent collaboration, and MementoGUI~\citep{zeng2026mementogui} learns multimodal memory control for long-horizon GUI tasks.
Moving closer to evidence-aware memory, MemIR~\citep{jin2026mitigating} separates raw evidence, retrieval cues, and factual claims through typed representations, while MESA~\citep{zhao2026mesa} selects and fuses query-specific subsets of structured memory views.
These methods organize records for storage and retrieval, whereas our method introduces a different unit of memory: the evolving decision state.
It explicitly preserves how observations from particular sources support, conflict with, or revise candidate answers.
\section{Method}
\label{sec:method}

\begin{figure}[t]
\centering
\includegraphics[width=\linewidth]{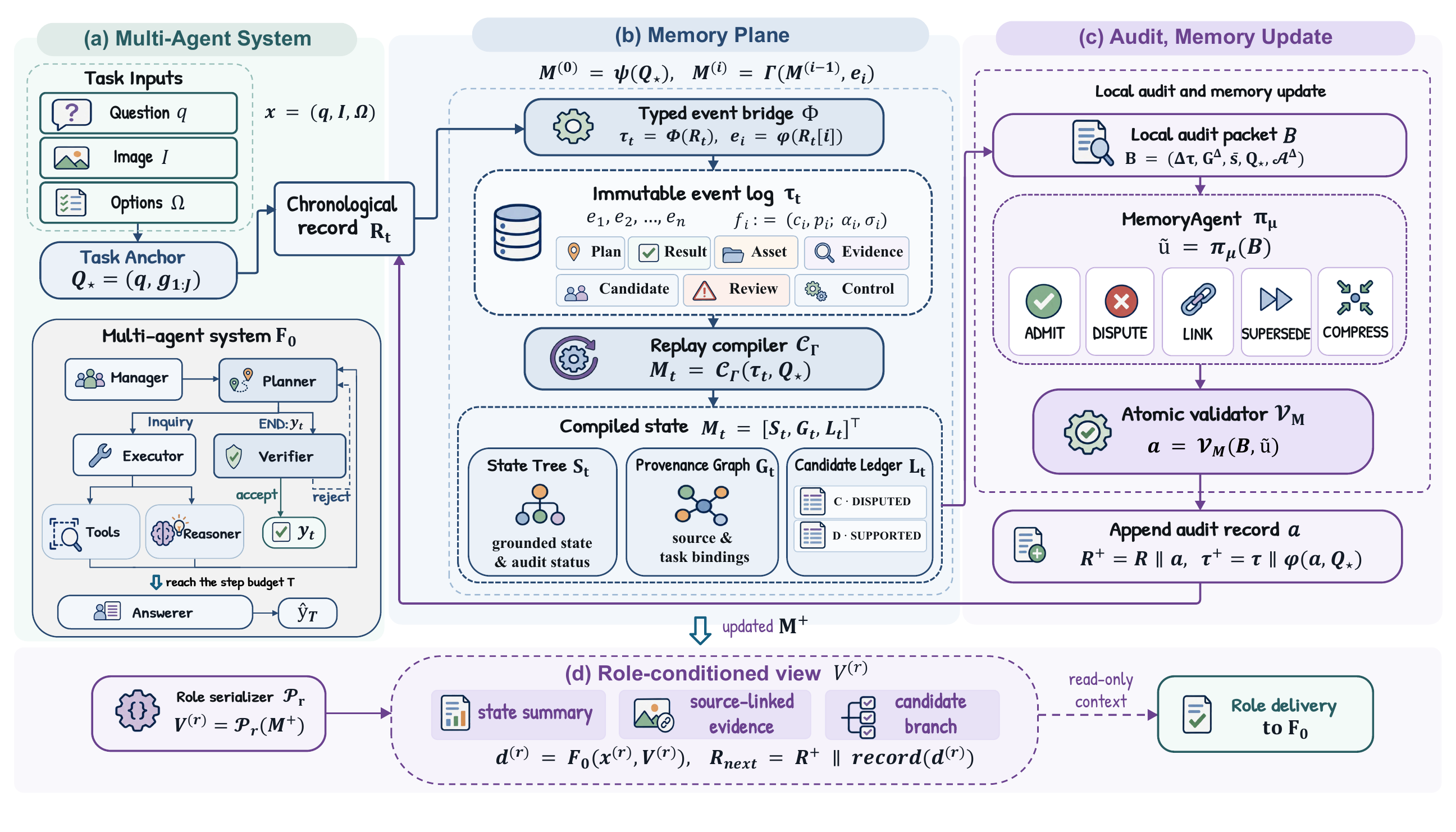}
\caption{Overview of \method. (a) Agents acquire evidence. (b) Events form linked memory structures. (c) Audits update evidence relations. (d) Role-specific views inform task agents.}
\label{fig:method_overview}
\end{figure}

In this section, we present details of our method, ESTA-Mem.
It tracks evidence, its sources, candidate answers, and reviews across visual reasoning steps. 
As Figure~\ref{fig:method_overview} shows, it builds memory from the raw multi-agent execution record $R$, updates it through a memory agent, 
and supplies relevant content to task agents. 
A memory update followed by a role-specific read and decision can be expressed as
\begingroup\small
\begin{equation}
 R
 \xrightarrow{\Phi} \tau
 \xrightarrow{\mathcal C_\Gamma} M
 \xrightarrow{\text{audit, append, replay}} M^+
 \xrightarrow{\mathcal P_r} V^{(r)}
 \xrightarrow{F_0} d^{(r)}.
\label{eq:pipeline}
\end{equation}
\endgroup
The mapper $\Phi$ converts records into the typed event sequence $\tau$, 
and the compiler $\mathcal C_\Gamma$ constructs memory $M$. 
After validating and recording changes proposed by the memory agent, 
the system rebuilds memory as $M^+$. 
For task-agent role $r$ (\emph{e.g.,} planner or verifier), the role-specific projection $\mathcal P_r$ selects and formats relevant content from $M^+$ into a memory view $V^{(r)}$, which the frozen system $F_0$ uses to make decision $d^{(r)}$.
The following subsections describe the multi-agent baseline, memory compilation, memory agent auditing, role-specific memory delivery, and terminal answering.

\subsection{Task Setup and Multi-Agent Baseline}
\label{sec:setup}

Given an instance $x=(q,I,\Omega)$ comprising a question, an image, and an answer space, 
the multi-agent system $F_0$ runs for at most $T$ steps. 
It includes the task agents \textit{planner}, \textit{executor}, \textit{verifier}, and \textit{answerer}, together with a \textit{manager}, \textit{tool agents}, a \textit{visual reflector}, and a \textit{reasoner}. 
The \textit{manager} first identifies the visual target instances to inspect. 
At step $t$, the \textit{planner} selects the next action or submits a candidate answer. 
An action instruction enters the inquiry branch, where the \textit{executor} translates it into calls to \textit{tool agents} for specific operations or to the \textit{reasoner} for cross-region reasoning. 
For crop actions, low-confidence proposals trigger the \textit{visual reflector} to suggest the next region to inspect. 
The system then begins step $t+1$ with the \textit{planner}. 
When the \textit{planner} instead submits a candidate answer, the system enters the end branch, where the \textit{verifier} checks it against the available evidence.
Acceptance ends the process and returns the candidate, while rejection returns control to the \textit{planner} for further reasoning.
If the step budget is exhausted without an accepted candidate, the \textit{answerer} produces the final answer from the available memory.
Throughout this process, the agent outputs of $F_0$ are recorded chronologically in $R$ and shared with the baseline task agents.
ESTA-Mem further organizes $R$ into a shared task state and selectively delivers role-relevant content to the task agents.

\subsection{Compiling History into Task State}
\label{sec:compile}

Memory uses task anchors $Q_{\star}=(q,g_{1:J})$, 
where $q$ is the question without answer options and $g_{1:J}$ contains the manager's ordered target instances. 
After control step $t$, the accumulated records $R_t$ are mapped to the typed event log $\tau_t=\Phi(R_t)$.
Since a step may produce multiple records, $i$ indexes individual events, with $e_i=\phi(R_t[i])$ for each record.
Each event has one of seven types: plan, result, asset, evidence, candidate, review, and control.
The mapping preserves event order, provenance, creation state, and references to parent events and visual assets, and recorded events remain immutable.
Evidence events, in particular, store semantic observations for subsequent review, association, and reuse.
For each such event $e_i$, replay constructs the corresponding observation frame
\begingroup\small
\begin{equation}
 f_i:=\bigl(c_i,\;p_i\;;\;\alpha_i,\;\sigma_i\bigr),
 \qquad e_i\in\tau_t.
 \label{eq:frame}
\end{equation}
\endgroup
Here, $c_i$ stores the observation content and $p_i$ records its source event, producing role, step, and visual-asset references, with both fields fixed after recording.
The task links $\alpha_i$ and review state $\sigma_i$ are computed from the current log $\tau_t$.
New memory operations or reviews can change which targets the observation is linked to and how it is judged, without altering its content or source.
The state tree $S_t$ organizes combinations of available visual assets and observations, while the provenance graph $G_t$ links observations to sources and task targets.
The candidate ledger $L_t$ records the observations and memory state available when each candidate was proposed, and links the candidate to its later reviews.
We use $\psi$ to initialize memory from the task anchors, $\Gamma$ to update it with each event, and $\mathcal C_\Gamma$ to denote the result of replaying the complete log in order:
\begingroup\small
\begin{equation}
 M^{(0)}=\psi(Q_{\star}),\quad
 M^{(i)}=\Gamma\!\left(M^{(i-1)},e_i\right),\quad
 M_t=\mathcal C_\Gamma(\tau_t,Q_{\star})=M^{(|\tau_t|)}=[S_t,G_t,L_t]^{\top}.
\label{eq:replay}
\end{equation}
\endgroup
\textbf{State Tree.}
The state tree $S_t$ records the usable information available at the end of each control step. 
Let $\mathcal A_t^{+}$ contain the visual assets acquired through step $t$ that remain available, 
and $\mathcal O_t^{+}$ contain observations currently admitted by the memory agent or accepted by the verifier. 
Sorting the identifiers in both sets produces the state signature $\kappa_t=\operatorname{canon}(\mathcal A_t^{+},\mathcal O_t^{+})$. 
This signature identifies whether the current combination of available visual assets and effective observations has appeared before. 
If $\kappa_t$ already corresponds to a node, the tree reuses that node. 
Otherwise, it creates a child of the current node. 
Disputed observations remain recorded with the node but are excluded from the signature. 
Repeating an action without obtaining new assets or observations therefore does not count as new state progress, so repeated attempts are tracked within the same evidence state for later review.

\textbf{Provenance Graph.}
The provenance graph $G_t$ expands $p_i$ into relations to source events, producing roles, and visual assets, and $\alpha_i$ into links to the corresponding targets in $Q_{\star}$. 
Ordinary events supply existing parent-event and visual-asset references, while validated audits add permitted task, support, conflict, or review relations. 
All relations retain their original event identifiers for later source tracing.

\textbf{Candidate Ledger.}
The candidate ledger $L_t$ records submitted candidates and uses observation identifiers to reference the observation frames visible at candidate production, the corresponding state nodes, and review results. 
Identical answer strings from different events are stored separately to preserve their source and state contexts for subsequent review and comparison with later candidates.

Let $\Delta\tau_t$ contain the new events produced during control step $t$. The following equation describes how the state tree, provenance graph, and candidate ledger update together at the end of the step:
\begingroup\small
\begin{equation}
 \begin{bmatrix}
 S_t\\[2pt]
 G_t\\[2pt]
 L_t
 \end{bmatrix}
 =
 \begin{bmatrix}
 \Gamma_S\!\left(S_{t-1},\kappa_t,\Delta\tau_t\right)\\[2pt]
 \mathcal D_G\!\left(G_{t-1}\cup\Delta G(\Delta\tau_t)\right)\\[2pt]
 \Gamma_L\!\left(L_{t-1},\Delta\tau_t,S_t\right)
 \end{bmatrix}.
 \label{eq:factor-update}
\end{equation}
\endgroup
$\Delta G(\Delta\tau_t)$ contains the relations introduced by this step's events, $\mathcal D_G$ removes exact duplicate edges without merging sources, and $\Gamma_L$ associates the step's candidate records with the updated state $S_t$.

\subsection{Auditing and State Updates}
\label{sec:audit}

A frozen memory agent $\pi_{\mu}$ audits new semantic observations, submitted candidates, rejection feedback, or repeated actions in the same evidence state. 
Its input includes new events $\Delta\tau$, the portion of the provenance graph directly connected to these events ($G^{\Delta}$), the frontier node $\bar s$, the task anchors $Q_{\star}$, and referenced cached visual assets $\mathcal A^{\Delta}$. 
These inputs together form the audit context:
\begingroup\small
\begin{equation}
 B=\bigl(\Delta\tau,G^{\Delta},\bar s,Q_{\star},\mathcal A^{\Delta}\bigr),
 \qquad \widetilde u=\pi_{\mu}(B).
 \label{eq:audit-input}
\end{equation}
\endgroup
The proposal $\widetilde u$ can use five operations to update observation states, evidence relations, and summaries of repeated attempts.
Specifically, admit marks observations as visually supported and eligible for the active set, dispute flags unresolved concerns, and link adds permitted source, task, support, or conflict relations between existing items.
The supersede operation connects a better-grounded observation to an older one about the same object and property, admitting the former and marking the latter as superseded.
The compress operation summarizes repeated attempts within a state while retaining event references.
Admission and supersession remain subject to verifier precedence.
The validator checks identifiers, types, scopes, required links, and asset availability against $M$. 
It keeps the full proposal when every operation passes these checks and records an empty transaction when any operation fails. 
Let $\mathcal V_M(B,\widetilde u)$ be the audit record created by this check, storing the proposal, retained operations, audited range, trigger, and status. 
It is appended before the next replay of the event log:
\begingroup\small
\begin{equation}
 a=\mathcal V_M(B,\widetilde u),\quad
 R^+=R\Vert a,\quad
 \tau^+=\tau\Vert\phi(a,Q_{\star}),\quad
 M^+=\mathcal C_\Gamma(\tau^+,Q_{\star}).
\label{eq:commit}
\end{equation}
\endgroup
Here $\Vert$ denotes appending.
Invalid or failed proposals produce an audit record with an empty transaction and error status, leaving $S$, $G$, and $L$ unchanged. 
Authority over visual correctness remains with $F_0$ and the verifier. 
For observation $i$, let $\sigma_i^0$, $\sigma_i^{\mu}$, and $\sigma_i^{v}$ denote its creation, memory agent, and verifier judgments, respectively. 
Replay then determines the current review state as
\begingroup\small
\begin{equation}
 \sigma_i=\xi\bigl(\sigma_i^{v},\,\sigma_i^{\mu},\,\sigma_i^0\bigr).
 \label{eq:precedence}
\end{equation}
\endgroup
The operator $\xi$ selects the first available judgment from the verifier, memory agent, or creation state, in that order.
Disputed or rejected judgments are not skipped, and observation content and provenance remain unchanged.
Admitting evidence to memory does not imply accepting a candidate answer.

\subsection{Role-Conditioned Delivery}
\label{sec:delivery}

At each designated memory read, a serializer selects content from the updated memory $M^+$ relevant to role $r$, forming a read-only view $V^{(r)}$. The role reads this view alongside its original task inputs $x^{(r)}$ and produces an output, which is then added to the record for subsequent memory updates:
\begingroup\small
\begin{equation}
 V^{(r)}=\mathcal P_r(M^+),\quad
 d^{(r)}=F_0\bigl(x^{(r)},V^{(r)}\bigr),\quad
 R_{\mathrm{next}}=R^+\Vert\operatorname{record}\bigl(d^{(r)}\bigr).
\label{eq:delivery}
\end{equation}
\endgroup
Here $\mathcal P_r$ is a deterministic projection for role $r$. 
The planner view $V^P$ contains the current frontier, uncovered task targets, source-linked observations, and repeated attempts. 
The executor view $V^E$ contains the current action's dependencies, task associations, and available visual assets. 
The verifier view $V^V$ adds observation sources, task associations, and effective review states without candidate preferences or answer recommendations. 
The answerer state view $V^{A,s}$ collects the current state and accepted observations with their sources and task associations for answer generation. 
New role outputs enter the same event-mapping and replay process, updating the shared task state.

\subsection{Source-Aware Terminal Answering}
\label{sec:terminal}

ESTA-Mem preserves the original controller's answer-return rules. 
If the candidate $y_t$ at step $t$ passes verification, the system returns it directly. 
If no candidate is accepted within the step budget $T$, the answerer performs terminal answering.
The system constructs a terminal view $V_T^A$ from the compiled memory, retaining currently available observations, their visual sources and task associations, and the evolution of candidate answers across memory states. 
The answerer then produces the final answer
\begingroup\small
\begin{equation}
 \widehat y_T=\pi_A\bigl(q,I,\Omega,V_T^A\bigr).
\label{eq:terminal}
\end{equation}
\endgroup
Here $\pi_A$ is the frozen answerer and $V_T^A$ its read-only terminal view.
The view treats historical candidates as observations tied to their production states and sources, not as votes accumulated by frequency. 
The answerer reassesses the question from the current, traceable memory state rather than reusing the last candidate.
If the terminal output cannot be parsed, the system falls back to the original answerer interface. 
Algorithm~\ref{alg:esta_episode} in the appendix details view serialization and execution.

\section{Experiments}
\label{sec:experiments}
\raggedbottom


\subsection{Experimental Setup}
\label{sec:experimental_setup}

To assess the effectiveness of our method, we conduct experiments across the general high-resolution benchmarks V$^\star$Bench~\citep{wu2024v}, TreeBench~\citep{wang2026traceable}, HRBench-4K, and HRBench-8K~\citep{wang2025divide}, as well as the ultra-high-resolution remote-sensing benchmark XLRS-Bench Lite~\citep{wang2025xlrs}. 
By default, all VLM-based roles use the same frozen Qwen3-VL-8B backbone~\citep{bai2025qwen3}.
The additional backbone setting in Table~\ref{tab:main_results} uses Qwen2.5-VL-7B.
The mixed-size systems in Section~\ref{sec:maxstep} assign Qwen3-VL-2B, 4B, 8B, or 32B to different roles. 
The main experiments use at most $T=8$ reasoning steps. Full details are provided in Appendix~\ref{app:benchmark_details}.

\subsection{RQ1: Does \method Improve the Multi-Agent System?}
\label{sec:main_results}

{\textbf{\method consistently improves the multi-agent system.} In Table~\ref{tab:main_results}, we compare our method with general-purpose MLLMs,
training-free visual-search systems, and trained visual reasoning and tool-use agents. 
\method achieves the highest four-benchmark macro average of 73.37 among all the reported methods. 
Then, we compare it with the full-history multi-agent baseline, as shown in the bottom block of Table~\ref{tab:main_results}. 
The gains are 2.6 points on V$^\star$, 4.2 on TreeBench, and 1.1 on each HRBench resolution. 
The larger gains on V$^\star$ and TreeBench are consistent with their greater need to integrate evidence acquired from different image regions across multiple reasoning steps, while the positive HRBench results show that the benefit persists across image resolutions. 
These competitive results show that \method can strengthen the underlying visual-reasoning system without parameter updates.
Appendix~\ref{app:xlrs_breakdown} reports the same positive trend on XLRS-Bench Lite.}

\begin{table*}[!htbp]
\centering
\caption{Main benchmark accuracy. Avg is the macro average over V$^\star$, TreeBench, HRBench-4K, and HRBench-8K. Green number boxes denote gains, with deeper shades marking larger gains.}
\label{tab:main_results}
\begingroup
\begin{adjustbox}{max width=\textwidth}
\begin{tabular}{llr|rrr|rrr|rrr|rrr|r}
\toprule
\multirow{2}{*}{\textbf{Method}}
& \multirow{2}{*}{\textbf{Backbone}}
& \multirow{2}{*}{\textbf{Params}}
& \multicolumn{3}{c}{\cellcolor{SearchBg}\textbf{V$^\star$}}
& \multicolumn{3}{c}{\cellcolor{AgenticBg}\textbf{TreeBench}}
& \multicolumn{3}{c}{\cellcolor{MathBg}\textbf{HRBench-4K}}
& \multicolumn{3}{c}{\cellcolor{ScienceBg}\textbf{HRBench-8K}}
& \multirow{2}{*}{\textbf{Avg}} \\
\cmidrule(lr){4-6}\cmidrule(lr){7-9}\cmidrule(lr){10-12}\cmidrule(lr){13-15}
& & & \textbf{Attr.} & \textbf{Rel.} & \textbf{All}
& \textbf{Perc.} & \textbf{Reas.} & \textbf{All}
& \textbf{FSP} & \textbf{FCP} & \textbf{All}
& \textbf{FSP} & \textbf{FCP} & \textbf{All} & \\
\midrule
\rowcolor{auditgray}
\multicolumn{16}{l}{\emph{General-purpose MLLMs}} \\
GPT-4o~\citep{hurst2024gpt} & Proprietary & -- & 72.2 & 60.5 & 67.5 & 61.7 & 38.3 & 46.9 & 66.8 & 63.3 & 65.0 & 60.8 & 58.5 & 59.6 & 59.8 \\
LLaVA-OneVision~\citep{li2024llava} & Qwen2 & 7B & 75.7 & 75.0 & 75.4 & 44.3 & 33.2 & 37.3 & 72.0 & 54.0 & 63.0 & 67.3 & 52.3 & 59.8 & 58.9 \\
InternVL3~\citep{zhu2025internvl3} & InternVL & 8B & 67.8 & 73.7 & 70.2 & 46.3 & 34.4 & 38.8 & 78.8 & 61.3 & 70.0 & 78.8 & 59.8 & 69.3 & 62.1 \\
\midrule
\rowcolor{auditgray}
\multicolumn{16}{l}{\emph{Training-free visual search and test-time reasoning}} \\
ZoomRefine~\citep{yu2025zoom} & Qwen2.5-VL & 7B & 85.3 & 77.6 & 82.2 & 48.3 & 32.0 & 38.0 & 88.5 & 55.3 & 71.9 & 83.9 & 54.0 & 69.0 & 65.3 \\
DyFo~\citep{li2025dyfo} & Qwen2.5-VL & 7B & 82.6 & 86.8 & 84.3 & 49.0 & 33.6 & 39.3 & 89.2 & 53.5 & 71.3 & 86.5 & 53.2 & 69.8 & 66.2 \\
LazyMCoT~\citep{wang2026focus} & Qwen3-VL & 8B & 92.2 & 89.5 & 91.1 & 55.0 & 36.7 & 43.5 & 94.3 & 66.5 & 80.4 & 90.8 & 64.0 & 77.4 & 73.1 \\
\midrule
\rowcolor{auditgray}
\multicolumn{16}{l}{\emph{Trained visual reasoning and tool-use models}} \\
PixelReasoner~\citep{su2026pixel} & Qwen2.5-VL & 7B & 83.5 & 76.3 & 80.6 & 54.3 & 30.1 & 39.0 & 86.0 & 60.3 & 73.2 & 80.0 & 54.3 & 67.2 & 65.0 \\
DeepEyes~\citep{zheng2026deepeyes} & Qwen2.5-VL & 7B & 84.3 & 88.2 & 85.9 & 57.7 & 29.3 & 39.8 & 90.5 & 55.2 & 72.9 & 84.3 & 54.7 & 69.5 & 67.0 \\
Mini-o3~\citep{lai2026mini} & Qwen2.5-VL & 7B & 87.8 & 88.2 & 88.0 & -- & -- & 40.3 & 84.0 & 54.0 & 69.0 & 82.0 & 49.2 & 65.6 & 65.7 \\
Chain-of-Focus~\citep{zhang2025chain} & Qwen2.5-VL & 7B & 90.4 & 85.5 & 88.5 & -- & -- & 39.8 & 92.2 & 53.7 & 73.0 & 87.7 & 51.0 & 69.4 & 67.7 \\
TreeVGR~\citep{wang2026traceable} & Qwen2.5-VL & 7B & 86.1 & 85.5 & 85.9 & 59.7 & 30.1 & 41.0 & -- & -- & 72.7 & -- & -- & 69.8 & 67.4 \\
Thyme~\citep{zhang2025thymethinkimages} & Qwen2.5-VL & 7B & 83.5 & 80.3 & 82.2 & 57.0 & 28.9 & 39.3 & 91.0 & 63.0 & 77.0 & 86.5 & 57.5 & 72.0 & 67.6 \\
\midrule
\rowcolor{auditgray}
\multicolumn{16}{l}{\emph{Our Method}} \\
Direct & Qwen2.5-VL & 7B & 73.9 & 67.1 & 71.2 & 43.6 & 33.2 & 37.0 & 85.2 & 52.2 & 68.8 & 78.8 & 51.8 & 65.3 & 60.6 \\
\rowcolor{resultgreen}
Multi-Agent Baseline & Qwen2.5-VL & 7B & 81.7 & 78.9 & 80.6 & 57.0 & 30.5 & 40.2 & 88.5 & 58.8 & 73.6 & 80.5 & 55.0 & 67.8 & 65.6 \\
\tablebestrow
\textbf{\textcolor{resultbesttext}{ESTA-Mem (Ours)}} & \textbf{Qwen2.5-VL} & \textbf{7B} & \textbf{86.1} & \textbf{84.2} & \textbf{85.3} & \textbf{59.7} & \textbf{32.8} & \textbf{42.7} & \textbf{89.0} & \textbf{60.8} & \textbf{74.9} & \textbf{81.5} & \textbf{56.8} & \textbf{69.1} & \textbf{68.0} \\
\midrule
Direct & Qwen3-VL & 8B & 82.6 & 80.3 & 81.7 & 64.4 & 34.0 & 45.2 & 89.5 & 61.0 & 75.3 & 80.8 & 55.5 & 68.1 & 67.6 \\
Multi-Agent Baseline & Qwen3-VL & 8B & 87.8 & 86.8 & 87.4 & 65.8 & 42.6 & 51.1 & 90.5 & 62.3 & 76.4 & 80.5 & 58.5 & 69.5 & 71.1 \\
\tablebestrow
\textbf{\textcolor{resultbesttext}{ESTA-Mem (Ours)}} & \textbf{Qwen3-VL} & \textbf{8B} & \textbf{88.7} & \textbf{92.1} & \textbf{90.1} & \textbf{68.5} & \textbf{47.7} & \textbf{55.3} & \textbf{90.8} & \textbf{64.3} & \textbf{77.5} & \textbf{81.5} & \textbf{59.8} & \textbf{70.6} & \textbf{73.4} \\[-1.5pt]
\renewcommand{\resultbox}[2]{{\setlength{\fboxsep}{0pt}\smash{\colorbox{#1}{\fontsize{5.0pt}{5.0pt}\selectfont\textbf{#2}}}}}
\emph{\smash{$\Delta$} vs. Direct} & Qwen3-VL & 8B & \gaincellstrong{6.1} & \gaincellstrong{11.8} & \gaincellstrong{8.4} & \gaincellstrong{4.0} & \gaincellstrong{13.7} & \gaincellstrong{10.1} & \gaincell{1.3} & \gaincellmid{3.3} & \gaincellmid{2.3} & \gaincell{0.8} & \gaincellstrong{4.3} & \gaincellmid{2.5} & \gaincellstrong{5.8} \\[-2.5pt]
\emph{\smash{$\Delta$} vs. Multi-Agent} & Qwen3-VL & 8B & \gaincell{0.9} & \gaincellstrong{5.3} & \gaincellmid{2.6} & \gaincellmid{2.7} & \gaincellstrong{5.1} & \gaincellstrong{4.2} & \gaincell{0.3} & \gaincellmid{2.0} & \gaincell{1.1} & \gaincell{1.0} & \gaincell{1.3} & \gaincell{1.1} & \gaincellmid{2.3} \\
\bottomrule
\end{tabular}
\end{adjustbox}
\endgroup
\end{table*}

\subsection{RQ2: How Do Model Scale and Max Steps Affect Performance?}
\label{sec:maxstep}

{\textbf{Model scale is most effective when allocated according to role responsibility.} 
To investigate whether all VLM-based roles should use the same backbone size, we test multiple mixed-size configurations on V$^{\star}$, with different agent roles using Qwen3-VL-2B, 4B, 8B, or 32B models. 
In the left panels of Figure~\ref{fig:max_steps}, the blue line represents mixed-size systems, whereas the orange line represents uniform systems in which every role uses the same model size. 
The upper-left panel shows that the blue frontier reaches and slightly exceeds the uniform-8B accuracy with less compute and overall outperforms all uniform systems.
The lower-left panel shows that uniform systems can incur many more calls with small models or substantially more compute with large models, whereas mixed-size systems reduce both compute and the number of calls. 
In particular, assigning 4B models to the manager and memory agent reduces the parameter-call budget by 15.8\% relative to uniform-8B while improving V$^{\star}$ accuracy by 0.52\%.
The middle panels replace one role at a time in the uniform 8B system and show that sensitivity to backbone scale differs substantially across roles. 
This shows that different roles benefit from different model sizes rather than a single model size for all roles. 
Full configurations and TreeBench results showing the same trend are reported in Appendices~\ref{app:lightweight_memoryagent}--\ref{app:heterogeneous_capacity}.

\textbf{Structured reasoning states keep additional steps useful.} On the full TreeBench test set, we compare the multi-agent baseline and the complete system at maximum reasoning budgets $T\in\{4,8,12,16\}$. 
The upper-right panel of Figure~\ref{fig:max_steps} reports the full-system gains of 3.46--4.20\% over the multi-agent baseline at every budget. 
Here, late recovery captures cases whose earliest prediction is incorrect but whose final answer is correct, whereas retention measures whether an initially correct prediction remains correct.
The lower-right panel shows that this advantage is driven mainly by stronger late recovery, which remains 6.9--7.9 points above the baseline.
Memory supports these revisions by retaining the connection between newly acquired visual evidence and the unresolved state. Metric definitions and complete paired statistics are provided in Appendix~\ref{app:experimental_metrics} and Table~\ref{tab:treebench_paired}.}

\begingroup
\setlength{\intextsep}{2pt}
\begin{figure}[!htbp]
\centering
\includegraphics[width=\linewidth,trim=0 6bp 0 0,clip]{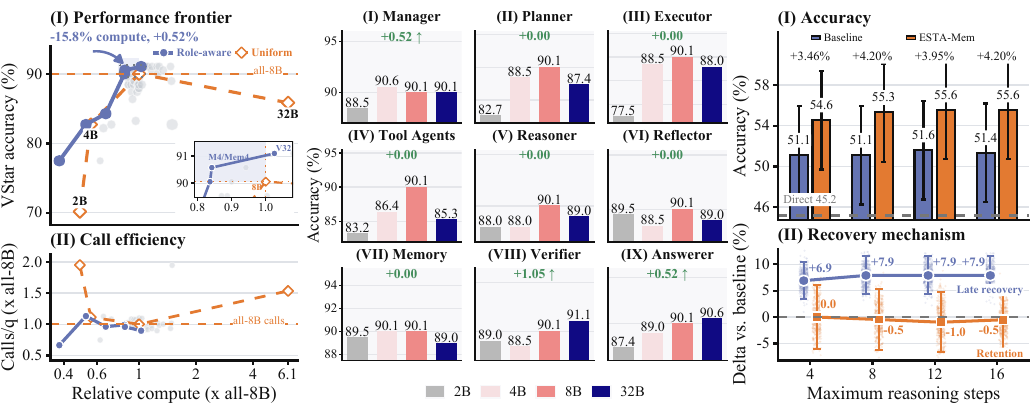}
\caption{Model scaling and maximum-step analysis. Left: model-allocation efficiency. Middle: role-wise scale sensitivity. Right: step-budget accuracy
and recovery.}
\label{fig:max_steps}
\end{figure}
\endgroup

\subsection{RQ3: Does \method Outperform Other Memory Systems?}
\label{sec:memory_controls}

{\textbf{\method outperforms the alternative memory systems.}
Table~\ref{tab:memory_controls} compares our method with four strategies for organizing context and three structured memory methods: A-MEM, Online AMA-Agent, and Mem0-Graph. 
All memory systems are integrated into our multi-agent baseline, with the same role architecture and base prompts. 
For the structured memory methods, update schedules and computation remain method-specific.
The Representation column in Table~\ref{tab:memory_controls} highlights how these methods organize past information. 
Context organization strategies retain raw trajectories, add reflections, or compress history into summaries.
Rolling Summary performs best within this group, but remains below \method on both benchmarks. 
The three structured memory methods instead use linked notes, adaptive memory aggregation, or entity-relation graphs. Each improves on at most one benchmark over the full-context baseline.
In contrast, \method explicitly links evidence to candidate answers and delivers role-conditioned views of the resulting state. 
This allows an agent to access the evidence relevant to its current decision without processing the entire history. 
The results suggest that effective memory requires not only organizing information, but also making its relevance to current decisions explicit.
Appendix~\ref{app:modern_memory_adaptations} gives the budget-matching rules and adaptation details.}

\begingroup
\setlength{\intextsep}{8pt}
\begin{table}[H]
\centering
\caption{Comparison with context organization strategies and structured memory methods.}
\label{tab:memory_controls}
\tablebodyfont
\fontsize{7.3pt}{8.6pt}\selectfont
\setlength{\tabcolsep}{3.0pt}
\renewcommand{\arraystretch}{0.96}
\begin{adjustbox}{max width=\textwidth}
\begin{tabular}{lll|rrr}
\toprule
\multicolumn{3}{c}{\cellcolor{SourceBg}\textbf{Memory organization}}
& \multicolumn{3}{c}{\cellcolor{DeltaBg}\textbf{Matched accuracy}} \\
\cmidrule(lr){1-3}\cmidrule(lr){4-6}
\textbf{Category} & \textbf{Method} & \textbf{Representation}
& \textbf{V$^\star$ ($\Delta$)} & \textbf{TreeBench ($\Delta$)}
& \textbf{Average ($\Delta$)} \\
\midrule
\rowcolor{auditstripe}
Baseline & Full Context & Raw complete trajectory
& 87.43 ($+0.00$) & 51.11 ($+0.00$) & 69.27 ($+0.00$) \\
\midrule
Context organization & Generic Reflection & Raw trajectory with generic reflection
& \cellcolor{darkred!16}85.86 ($-1.57$) & 51.36 ($+0.25$) & \cellcolor{darkred!16}68.61 ($-0.66$) \\
\rowcolor{auditstripe}
Context organization & Delta Summary & Summary with state deltas
& \cellcolor{darkred!16}86.39 ($-1.05$) & \cellcolor{darkred!16}50.86 ($-0.25$) & \cellcolor{darkred!16}68.63 ($-0.65$) \\
Context organization & Flat History & Token-budgeted flat history
& 87.43 ($+0.00$) & 51.85 ($+0.74$) & 69.64 ($+0.37$) \\
\rowcolor{auditstripe}
Context organization & Rolling Summary & Incremental natural-language summary
& 88.48 ($+1.05$) & 53.58 ($+2.47$) & 71.03 ($+1.76$) \\
\midrule
Structured memory & A-MEM & Atomic notes with dynamic links
& \cellcolor{darkred!16}86.39 ($-1.05$) & 52.84 ($+1.73$) & 69.61 ($+0.34$) \\
\rowcolor{auditstripe}
Structured memory & Online AMA-Agent & Adaptive memory aggregation
& 87.43 ($+0.00$) & \cellcolor{darkred!16}50.37 ($-0.74$) & \cellcolor{darkred!16}68.90 ($-0.37$) \\
Structured memory & Mem0-Graph & Graph-structured entity relations
& \cellcolor{darkred!16}85.86 ($-1.57$) & 54.32 ($+3.21$) & 70.09 ($+0.82$) \\
\midrule
Task-state memory & \textbf{ESTA-Mem} & \textbf{Typed, role-conditioned state views}
& \bestcell{90.05 ($+2.62$)} & \keycell{55.31 ($+4.20$)}
& \bestcell{72.68 ($+3.41$)} \\
\bottomrule
\end{tabular}
\end{adjustbox}
\normalsize
\end{table}

\endgroup

\subsection{RQ4: How Do the Memory Components Work Together?}
\label{sec:ablations}

\begingroup
\setlength{\columnsep}{4pt}
\setlength{\intextsep}{2pt}
\begin{wraptable}[9]{r}{0.54\textwidth}
\centering
\caption{Component ablation results.}
\label{tab:system_ablation}
\fontsize{6.5pt}{7.3pt}\selectfont
\setlength{\tabcolsep}{1.2pt}
\renewcommand{\arraystretch}{0.94}
\newcommand{\abdelta}[1]{\,(#1)}
\begin{tabular}{@{}l|rrr@{}}
\toprule
\multicolumn{1}{c|}{\cellcolor{SourceBg}\textbf{Component setting}} &
\multicolumn{3}{c}{\cellcolor{DeltaBg}\textbf{Matched accuracy}} \\
\cmidrule(lr){1-1}\cmidrule(lr){2-4}
\textbf{Variant} & \textbf{V$^\star$ ($\Delta$)} &
\textbf{TreeBench ($\Delta$)} & \textbf{Average ($\Delta$)} \\
\midrule
\textbf{Full ESTA-Mem} & \bestcell{90.05\abdelta{$+0.00$}} &
\bestcell{55.31\abdelta{$+0.00$}} & \bestcell{72.68\abdelta{$+0.00$}} \\
\midrule
w/o Online Audit & \cellcolor{darkred!16}89.53\abdelta{$-0.52$} &
\cellcolor{darkred!16}53.09\abdelta{$-2.22$} &
\cellcolor{darkred!16}71.31\abdelta{$-1.37$} \\
w/o State Tree & \cellcolor{darkred!16}87.96\abdelta{$-2.09$} &
55.31\abdelta{$+0.00$} &
\cellcolor{darkred!16}71.63\abdelta{$-1.05$} \\
w/o Provenance Graph & \cellcolor{darkred!16}87.43\abdelta{$-2.62$} &
\cellcolor{darkred!16}52.35\abdelta{$-2.96$} &
\cellcolor{darkred!16}69.89\abdelta{$-2.79$} \\
w/o Role-conditioned Views & \cellcolor{darkred!16}87.96\abdelta{$-2.09$} &
\cellcolor{darkred!16}50.86\abdelta{$-4.44$} &
\cellcolor{darkred!16}69.41\abdelta{$-3.27$} \\
w/o Candidate Ledger & 90.05\abdelta{$+0.00$} &
\cellcolor{darkred!16}53.09\abdelta{$-2.22$} &
\cellcolor{darkred!16}71.57\abdelta{$-1.11$} \\
\bottomrule
\end{tabular}
\end{wraptable}

{\textbf{Every component makes a measurable contribution to the complete system.} We ablate each component, removing online audit, the state tree, the provenance graph, role-conditioned views, or the candidate ledger once at a time.
Table~\ref{tab:system_ablation} shows that every removal lowers the mean accuracy across V$^{\star}$ and TreeBench by 1.05--3.27\%. 
The state tree contributes most clearly on V$^{\star}$ by separating recurring observations according to their evidence configurations, while online audit and the candidate ledger contribute most on TreeBench by keeping candidates revisable as new evidence arrives. 
The provenance graph and role-conditioned views support both benchmarks by preserving evidence identity and delivering the appropriate compiled state to each receiving role. 
Together, these components maintain what is known, where it came from, and how the answer has evolved, while supporting online updates and selective delivery. 
Details are in Appendix~\ref{app:provenance_graph_statistics} and Table~\ref{tab:provenance_graph_paired}.\par}
\endgroup

\subsection{RQ5: Which Tasks and Reasoning Conditions Benefit Most from \method?}
\label{sec:mechanism_localization}

{\textbf{ESTA-Mem helps most when decisions require evidence integration across long trajectories.} To identify when and how the gain emerges, we conduct three matched analyses. 
First, we divide all 596 V$^\star$ and TreeBench samples into direct readout (answerable from one observation) and evidence integration (which requires multiple steps or image regions). 
The left panel of Figure~\ref{fig:mechanism_localization} shows gains of 5.12\% on the 332 evidence-integration samples and 1.89\% on direct readout. 
Second, we use baseline reasoning steps, model calls, and input tokens to measure each sample's trajectory-state pressure. 
The center panel shows a 9.82\% gain under high pressure and a positive continuous association of $\beta=+11.9\%$ per unit with $p=0.006$. 
Third, on the same 332 evidence-integration samples, the right panel compares corrections and regressions across memory representations. 
Our method makes 28 corrections and gains 5.12\%, while Reflection, Summary, and Flat History remain near zero. 
Together, these analyses show that ESTA-Mem helps most when demanding trajectories require multiple pieces of evidence. 
Online audit, state tree, provenance graph, candidate ledger, and role-conditioned views route new evidence to the affected candidate. 
Appendices~\ref{app:experimental_metrics} and~\ref{app:modern_memory_adaptations} provide more details.}

\begingroup
\setlength{\intextsep}{2pt}
\begin{figure}[H]
\centering
\includegraphics[width=\linewidth]{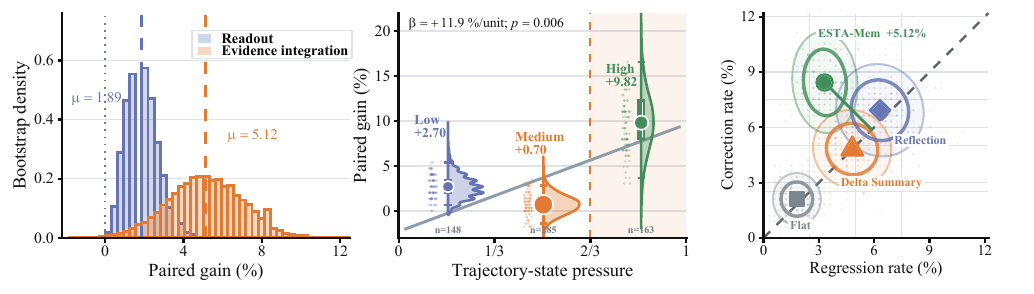}
\caption{Mechanism localization. Gains are largest on evidence-integration and high-pressure trajectories, while basic memory methods remain near zero. Analyses are post-hoc and non-causal.}
\label{fig:mechanism_localization}
\end{figure}
\endgroup

\subsection{RQ6: How Does Compilation Improve Delivery, Utility, and Timeliness?}
\label{sec:efficiency}

\begingroup
\setlength{\columnsep}{4pt}
\setlength{\intextsep}{2pt}
\begin{wrapfigure}{r}{0.342\textwidth}
\color{black}
\centering
\raisebox{2pt}[\height][\depth]{\includegraphics[width=\linewidth]{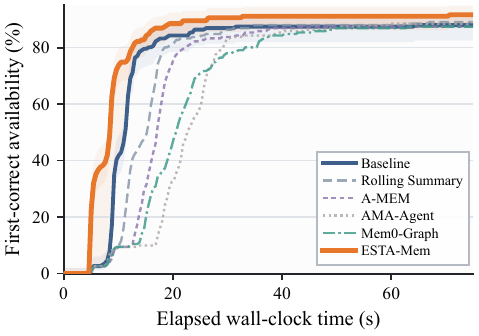}}
\par\vspace{-4pt}
\hspace*{4pt}\begin{minipage}{\dimexpr\linewidth-4pt\relax}
\makeatletter
\let\figurefivecaption\@makecaption
\long\def\@makecaption#1#2{{\fontsize{9pt}{11pt}\selectfont\figurefivecaption{#1}{#2}}}
\makeatother
\caption{\protect\raggedright First-correct availability on V$^\star$. Our method rises earlier and attains the highest coverage.}
\label{fig:anytime_vstar}
\end{minipage}
\end{wrapfigure}

{\textbf{Compilation reduces the delivered context while preserving decision-relevant structure.} On V$^\star$ and TreeBench, we compare the full compiled memory text with the text delivered to agents and compare the number of states before and after merging redundant states. 
We also compare accuracy according to whether explicit support, accepted observations, and verified candidates are present. 
Tables~\ref{tab:memory_compactness_main} and~\ref{tab:terminal_reliability} show that role-conditioned views expose only 7.12\% of the compiled text and state folding reduces the state count by 43.71\%, while the three retained signals are associated with accuracy gains of 11.00--15.75 points. 
Compilation therefore reduces redundant delivery while preserving the evidence relations needed for grounded and reliable decisions.

\textbf{The compiled state also leads to the earlier appearance of correct answers.} On V$^\star$, we reconstruct the sequence of candidate answers and their wall-clock timestamps from trajectories for the Multi-Agent Baseline, Rolling Summary, A-MEM, AMA-Agent, Mem0-Graph, and \method.
Figure~\ref{fig:anytime_vstar} shows that \method produces an earlier rise in first-correct availability and reaches the highest coverage. 
The corresponding TreeBench analysis shows the same trend.
Together, these compelling results show that compilation delivers less text, retains informative evidence structure, and forms a correct state earlier.
More details and further experiments are reported in Appendices~\ref{app:anytime_candidate_states},
\ref{app:faithfulness_efficiency}, and~\ref{app:runtime_profile}.\par}
\endgroup

\begingroup
\setlength{\intextsep}{8pt}
\begin{table}[H]
\begin{minipage}[t]{0.60\linewidth}
\vspace{0pt}
\centering
\caption{Compiled-memory compression and state folding.}
\label{tab:memory_compactness_main}
\tablebodyfont
\fontsize{7pt}{8.2pt}\selectfont
\renewcommand{\arraystretch}{0.96}
\setlength{\tabcolsep}{1.8pt}
\begin{adjustbox}{max width=\linewidth}
\begin{tabular}{@{}l|rrr|rrr@{}}
\toprule
\multicolumn{1}{c|}{\cellcolor{ControlBg}\textbf{Dataset}} &
\multicolumn{3}{c|}{\cellcolor{SearchBg}\textbf{Delivered text}} &
\multicolumn{3}{c}{\cellcolor{AgenticBg}\textbf{Folded state}} \\
\cmidrule(lr){1-1}\cmidrule(lr){2-4}\cmidrule(lr){5-7}
\textbf{Dataset} & \textbf{Full tok.} & \textbf{View tok.} &
\textbf{Tok. red.} & \textbf{State pre} & \textbf{State post} &
\textbf{State red.} \\
\midrule
V$^\star$ & 6,226.0 & 372.6 & \bestcell{94.02\%}
& 772 & 485 & \bestcell{37.18\%} \\
\rowcolor{auditstripe}
TreeBench & 8,237.0 & 621.0 & \bestcell{92.46\%}
& 1,914 & 1,027 & \bestcell{46.34\%} \\
\tablebestrow
\textbf{Overall} & \textbf{7,575.0} & \textbf{539.2} & \bestcell{92.88\%}
& \textbf{2,686} & \textbf{1,512} & \bestcell{43.71\%} \\
\bottomrule
\end{tabular}
\end{adjustbox}
\normalsize
\end{minipage}\hfill%
\begin{minipage}[t]{0.39\linewidth}
\vspace{0pt}
\centering
\caption{Terminal-signal reliability.}
\label{tab:terminal_reliability}
\tablebodyfont
\fontsize{7pt}{8.2pt}\selectfont
\renewcommand{\arraystretch}{0.96}
\setlength{\tabcolsep}{1.8pt}
\begin{adjustbox}{max width=\linewidth}
\begin{tabular}{@{}lrr|rrr@{}}
\toprule
\multicolumn{3}{c|}{\cellcolor{ControlBg}\textbf{Terminal signal}} &
\multicolumn{3}{c}{\cellcolor{DeltaBg}\textbf{Conditional accuracy}} \\
\cmidrule(lr){1-3}\cmidrule(lr){4-6}
\textbf{Signal} & \textbf{$n_+$} & \textbf{$n_-$} &
\textbf{Acc.$+$} & \textbf{Acc.$-$} & \textbf{Gap} \\
\midrule
Supports & 339 & 257 & 72.86 & 57.98 & \bestcell{+14.88} \\
\rowcolor{auditstripe}
Accepted evidence & 368 & 228 & 70.65 & 59.65 & \bestcell{+11.00} \\
Verified candidate & 419 & 177 & 71.12 & 55.37 & \bestcell{+15.75} \\
\bottomrule
\end{tabular}
\end{adjustbox}
\normalsize
\end{minipage}
\end{table}
\endgroup
\FloatBarrier
\flushbottom

\section{Conclusion}
\label{sec:conclusion}

We introduced \method, an \emph{\textbf{E}vent-\textbf{S}ourced, \textbf{T}yped, and \textbf{A}uditable} memory system for multi-agent visual reasoning.
It reframes agent memory from storing past interactions to maintaining the evolving state of a shared decision process.
By preserving how observations, candidate answers, and reviews relate across agents and reasoning steps, \method offers a general way for memory to guide later reasoning.
The results in various high-resolution tasks demonstrate the practical value of this direction.
More broadly, our work establishes task-state compilation as a new design principle and provides a foundation for building more reliable, interpretable, and scalable multimodal agent systems.

\subsection*{Reproducibility statement}

Our experiments use publicly available pretrained models with frozen parameters. 
We will soon release our code with implementation details, including agent prompts and inference settings.
Appendix~\ref{app:system_details} describes the implementation and inference settings. 
Appendix~\ref{app:benchmarks} details the benchmark
protocols and memory comparisons, while Appendix~\ref{app:experimental_metrics} defines the evaluation metrics and statistical procedures.


\subsection*{AI use statement}

Generative AI tools were used to assist with manuscript organization, English
translation and rewriting of author-provided technical drafts, LaTeX equation
and table formatting, figure-layout code, and consistency checks across the
paper. They were not used to generate experimental measurements or replace the
authors' execution and verification of the reported experiments. The authors
reviewed all AI-assisted text, mathematical notation, tables, figures, and
claims against the frozen implementation and result files, and take
responsibility for the complete content of the submission.

\bibliography{iclr2027_conference}
\bibliographystyle{iclr2027_conference}

\appendix

\raggedbottom
\renewcommand*\footnoterule{}
\setlength{\emergencystretch}{1.5em}
\clubpenalty=10000
\widowpenalty=10000
\displaywidowpenalty=10000
\newcolumntype{P}[1]{>{\raggedright\arraybackslash}p{#1}}
\renewcommand{\tablebodyfont}{\fontsize{8pt}{9.6pt}\selectfont}
\newcommand{\appendixsection}[1]{\FloatBarrier\section{#1}}
\newcommand{\appendixsubsection}[1]{\Needspace{5\baselineskip}\subsection{#1}}

\clearpage
\section*{Appendix}
\setcounter{tocdepth}{2}
\renewcommand{\contentsname}{Appendix Contents}
\startcontents[appendix]
\begingroup
\fontsize{9pt}{10.5pt}\selectfont
\printcontents[appendix]{}{1}{}
\endgroup
\clearpage
\appendixsection{System Implementation}
\label{app:system_details}
\appendixsubsection{Agent Roles and Response Formats}
\label{app:prompts}
Table~\ref{tab:prompt_contracts} summarizes the responsibilities and required
outputs that define each agent's interface. Each role follows a fixed
instruction and response schema, while each call provides the information
needed for the role's current task. This information may include the question,
a visual target, the relevant image or crop, a requested operation, a proposed
answer, and associated record identifiers. These formats allow outputs to be
checked and passed directly between roles in the
multi-agent system.

\begin{table}[!htbp]
\centering
\caption{Agent responsibilities and required outputs within a visual reasoning step.}
\label{tab:prompt_contracts}
\tablebodyfont
\setlength{\tabcolsep}{3pt}
\renewcommand{\arraystretch}{1.18}
\begin{tabularx}{\linewidth}{@{}P{0.15\linewidth}|>{\raggedright\arraybackslash}X>{\raggedright\arraybackslash}X@{}}
\toprule
\multicolumn{1}{@{}>{\columncolor{ControlBg}[0pt][3pt]}l|}{\textbf{Role}} &
\cellcolor{SearchBg}\textbf{Responsibility} &
\multicolumn{1}{>{\columncolor{SearchBg}[3pt][0pt]}l@{}}{\textbf{Required output}} \\
\midrule
\textit{Manager} & Identify task-relevant visual targets
& Ordered target-instance list. \\
\textit{Planner} & Choose an inquiry or propose an answer
& Action request or candidate for verification. \\
\textit{Executor} & Translate the inquiry into executable calls
& Tool arguments or a focused \textit{reasoner} call. \\
\textit{Tool agents} & Execute requested evidence operations
& Visual assets, observations, or derived results. \\
\textit{Reasoner} & Infer a claim from the specified evidence
& Claim and supporting evidence IDs. \\
\textit{Verifier} & Check evidence and candidate consistency
& Evidence and candidate decisions, with feedback. \\
\textit{Visual reflector} & Assess low-confidence crop proposals
& Crop assessment and next inspection region. \\
\textit{Memory agent} & Propose updates from observations and feedback
& Admit, dispute, link, supersede, or compress. \\
\textit{Answerer} & Answer the question from the available information
& Answer option or free-form response. \\
\bottomrule
\end{tabularx}
\end{table}

The following subsections connect these interfaces to execution. They describe
the available tool calls and crop checks, the default
inference settings, the conversion of agent outputs into typed events, replay
into compiled memory, and its delivery to each role in the multi-agent system.

\appendixsubsection{Tool Calls and Crop Checks}
\label{app:control_plane}
Table~\ref{tab:action_interfaces} lists the tool calls available to the
Executor. The Planner states what information is needed, and the Executor turns
that request into one of these calls. Each call has a fixed set of inputs and
returns a record linked to the source image, crop, or earlier observations it
uses. The system checks the required identifiers and source assets before the
result is added to the execution record.

\begin{table}[!htbp]
\centering
\caption{Inputs and recorded outputs of the available tool calls. Parenthesized inputs are optional.}
\label{tab:action_interfaces}
\tablebodyfont
\setlength{\tabcolsep}{3pt}
\renewcommand{\arraystretch}{1.18}
\begin{tabularx}{\linewidth}{@{}P{0.25\linewidth}|>{\raggedright\arraybackslash}X>{\raggedright\arraybackslash}X@{}}
\toprule
\multicolumn{1}{@{}>{\columncolor{ControlBg}[0pt][3pt]}l|}{\textbf{Tool call}} &
\cellcolor{SearchBg}\textbf{Required input} &
\multicolumn{1}{>{\columncolor{SearchBg}[3pt][0pt]}l@{}}{\textbf{Returned record}} \\
\midrule
\textit{zoom\_in} & Image ID, entity, target ID, (location hint)
& Source-linked crop IDs and pixel boxes. \\
\textit{inspector} & Entity-patch ID, subject, attribute query
& Patch-local attribute observation. \\
\textit{geometry\_relation} & Reference-patch ID, target-patch ID
& Target direction in the image plane. \\
\textit{spatial\_perspective} & Subject/object patch IDs, (subject prior)
& Subject-centered direction of the object. \\
\textit{depth\_relation} & Two patch IDs
& Camera-relative depth relation. \\
\textit{count\_instances} & Image ID, set query
& Count and localized instance boxes. \\
\adjustbox{max width=\linewidth}{\textit{cross\_image\_correspondence}} & Source-patch ID, target-image ID, (query)
& Matched target-image patches and scores. \\
\textit{calculator} & Expression and observation IDs
& Derived value linked to parent records. \\
\bottomrule
\end{tabularx}
\end{table}

The zoom model returns boxes in normalized $[0,1000]$ coordinates. Each box is
clipped to this range, mapped to source-image pixels, and checked for nonzero
area. Stored crops keep the source image identifier and pixel box, linking
later observations to the original image region.

Thresholds route \textit{geometry\_relation}. It uses a marked visual comparison
if the intersection covers at least $0.80$ of the smaller box, or if one region
spans over $0.25$ of the image width or height while the box-area ratio exceeds
$9$ and overlap along the queried axis exceeds $0.25$.
Other pairs use box-center direction. The marked crop uses $0.12$ relative
context padding with a minimum pixel margin.

\appendixsubsection{Inference Settings and Hardware}
\label{app:implementation}
Unless a model-allocation experiment specifies otherwise, every VLM-based role
uses \mbox{Qwen3-VL-8B}. Experiments run on eight NVIDIA RTX A6000 GPUs with 48 GB of
memory each. Table~\ref{tab:inference_settings} summarizes the default inference
and image-processing settings used throughout our experiments.

\begin{table}[!htbp]
\centering
\caption{Default inference and image-processing configuration.}
\label{tab:inference_settings}
\tablebodyfont
\setlength{\tabcolsep}{3pt}
\renewcommand{\arraystretch}{1.18}
\begin{tabularx}{\linewidth}{@{}P{0.30\linewidth}|>{\raggedright\arraybackslash}X@{}}
\toprule
\multicolumn{1}{@{}>{\columncolor{ControlBg}[0pt][3pt]}l|}{\textbf{Setting}} &
\multicolumn{1}{>{\columncolor{SearchBg}[3pt][0pt]}l@{}}{\textbf{Value}} \\
\midrule
Backbone & Qwen3-VL-8B \\
Precision and attention & bfloat16 with SDPA \\
Decoding & Greedy decoding with KV caching \\
Role response limits & Role-specific fixed caps, including Manager 128, Planner 256, Executor and MemoryAgent 768, Reasoner 512, and ordinary answer response 32 tokens \\
Episode and seed & $T=8$ control steps, random seed 42 \\
Visual reflector & Confidence threshold 0.9 \\
Image processing & Aspect-ratio-preserving Lanczos resize, maximum dimension 4096 pixels \\
Worker cache & Up to 64 resized images per worker \\
\bottomrule
\end{tabularx}
\end{table}

We resize images whose longest side exceeds 4096 pixels to provide an overview.
Regions selected in this overview are mapped back to the original image and cropped at full resolution for details.

\appendixsubsection{Event Recording and Memory Updates}
\label{app:event_mapping}
The system converts each record directly into one event. Every event retains
its identifier, producing role, step, creation status, content, and explicit
parent or image references. Table~\ref{tab:event_mapping} gives the mapping.

\begin{table}[!htbp]
\centering
\caption{Deterministic bridge from chronological records to event types.}
\label{tab:event_mapping}
\tablebodyfont
\setlength{\tabcolsep}{3pt}
\renewcommand{\arraystretch}{1.18}
\begin{tabularx}{\linewidth}{@{}P{0.36\linewidth}|P{0.14\linewidth}|>{\raggedright\arraybackslash}X@{}}
\toprule
\multicolumn{1}{@{}>{\columncolor{ControlBg}[0pt][3pt]}l|}{\textbf{Raw record kind}} &
\cellcolor{AgenticBg}\textbf{Event type} &
\multicolumn{1}{>{\columncolor{SearchBg}[3pt][0pt]}l@{}}{\textbf{Preserved content}} \\
\midrule
plan & Plan & Selected action or terminal proposal. \\
candidate & Candidate & Task answer and production step. \\
crop & Asset & Source image, box, target, acceptance state. \\
Successful tool or Reasoner observation & Evidence
& Subject, predicate, value, confidence, source IDs. \\
Other action results & Result & Output, error status, parent action. \\
Candidate verification & Review
& Evidence and candidate decisions, with feedback. \\
Multi-agent system and audit records & Control & Original payload and parent references. \\
\bottomrule
\end{tabularx}
\end{table}

Then, the event types in Table~\ref{tab:event_mapping} form a chronological
log that is replayed to build the state tree, provenance graph, and candidate
ledger. Management, reflection, feedback, protocol, and audit records enter
this log as Control events, while task observations remain a separate event
type. When an audit is triggered, the memory agent proposes one transaction
drawn from five update types: 
\textit{Admit} and \textit{Dispute} mark an existing observation as accepted or disputed; \textit{Link} adds a typed
relation between existing items. \textit{Supersede} identifies the currently
preferred observation for the same object and property and \textit{Compress}
groups repeated attempts under an existing state. The available links are
\textit{AddressesTask}, \textit{BindsTaskReferent}, \textit{GroundedIn},
\textit{Supports}, and \textit{ConflictsWith}, representing task relevance,
object identity, visual source, support, and disagreement. Before these updates
enter the compiled memory, every reference and item type is checked against the
current state, and the transaction is applied atomically. The audit event keeps
the transaction and its triggering range, and replay applies the validated
updates to all three memory structures while retaining the original
observations and source links. The task roles and Verifier continue to check
visual correctness.

\appendixsubsection{Memory Views and Delivery Conditions}
\label{app:views}
When requested, the multi-agent system adds a read-only view of the latest
compiled state to a role's ordinary task input. Each view selects the records
needed by that role while preserving its original actions and output format.
Table~\ref{tab:role_views} lists these records and how the role uses them.

All four views come from the same compiled memory, keeping task, source, and
review references consistent across roles. The ordinary input provides the
question, images, current request, or submitted candidate, which the receiving
role combines with its memory view for the current call.

\begin{table}[!htbp]
\centering
\caption{Role-specific memory views used by the multi-agent system.}
\label{tab:role_views}
\tablebodyfont
\setlength{\tabcolsep}{3pt}
\renewcommand{\arraystretch}{1.18}
\begin{tabularx}{\linewidth}{@{}P{0.15\linewidth}|P{0.48\linewidth}>{\raggedright\arraybackslash}X@{}}
\toprule
\multicolumn{1}{@{}>{\columncolor{ControlBg}[0pt][3pt]}l|}{\textbf{Role}} &
\cellcolor{SearchBg}\textbf{Memory records shown} &
\multicolumn{1}{>{\columncolor{SearchBg}[3pt][0pt]}l@{}}{\textbf{How the role uses them}} \\
\midrule
Planner & Current state, task and source bindings, unresolved conflicts,
reviewed counter-observations, and repeated attempts
& Use current progress to choose the next inquiry or submit a candidate for review. \\
Executor & Latest plan, referenced task and source bindings, accepted
image-region identifiers, and related revision links
& Resolve the objects, sources, and image regions required by the selected action. \\
Verifier & Observation identifiers, source and task bindings, effective review states, and support or conflict relations
& Compare the submitted candidate with linked observations and recorded conflicts. \\
Answerer & Accepted source-linked observations, unresolved conflicts, reviewed
counter-observations, and typed option relations
& Use the compiled task state and ordinary input to return the requested answer. \\
\bottomrule
\end{tabularx}
\end{table}

\appendixsubsection{Execution Order}
\label{app:execution_order}

Algorithm~\ref{alg:refresh_memory} describes one memory refresh. A record
signature skips repeated calls when the task state has not changed. Otherwise,
the current record is converted into typed events and replayed to rebuild the
compiled memory. When an audit is needed, the MemoryAgent receives one packet,
and its validated transaction is recorded and replayed without another audit.

\begin{algorithm}[!htbp]
\caption{Memory refresh by deterministic replay after new agent outputs}
\label{alg:refresh_memory}
\begingroup
\fontsize{8.1pt}{9.4pt}\selectfont
\begin{algorithmic}[1]
\Function{Refresh-Memory}{$R,M,h,Q_{\star},t$}
    \State $h'\gets\Call{MemorySignature}{R}$
    \If{$h'=h$} \State \Return $(M,h)$ \EndIf
    \State $\tau\gets\Phi(R)$; $M\gets\mathcal C_\Gamma(\tau,Q_{\star})$
    \If{$B\gets\Call{AuditPacket}{R,M,Q_{\star}}$ is non-empty}
        \State $a\gets V_M(B,\pi_\mu(B))$
        \State append audit record $a$ to $R$
        \State $\tau\gets\tau\Vert\phi(a,Q_{\star})$; $M\gets\mathcal C_\Gamma(\tau,Q_{\star})$
    \EndIf
    \State \Return $(M,h')$
\EndFunction
\end{algorithmic}
\endgroup
\end{algorithm}

Algorithm~\ref{alg:esta_episode} places this refresh routine inside a complete
multi-agent episode. Each task step begins by incorporating records produced in
the preceding step. A submitted candidate is incorporated before verification,
so the Verifier receives the corresponding memory view. Accepted candidates
follow the original return path, while rejected candidates add feedback for the
next refresh or the original fallback path.

\section{Benchmark Protocols and Memory Comparisons}
\label{app:benchmarks}

\subsection{Benchmarks and Evaluation Metrics}
\label{app:benchmark_details}

We evaluate on four benchmark families that emphasize complementary sources of
difficulty in high-resolution visual reasoning. All controlled comparisons use
the same sample IDs within each benchmark. Unless specified otherwise, a
prediction is correct when its normalized answer matches the benchmark label,
and accuracy is the percentage of correctly answered questions. Subgroup
accuracies are computed on the questions assigned to that subgroup. The
four-benchmark average in Table~\ref{tab:main_results} gives equal weight to
the overall accuracies on V$^\star$Bench, TreeBench, HRBench-4K, and HRBench-8K.
Each benchmark therefore contributes equally to the reported average.

\begin{algorithm}[!tbp]
\caption{ESTA-Mem within one frozen multi-agent episode}
\label{alg:esta_episode}
\begingroup
\fontsize{8.1pt}{9.4pt}\selectfont
\begin{algorithmic}[1]
\Require Instance $x=(q,I,\Omega)$, maximum budget $T$, and frozen task roles
\Ensure Prediction $\widehat y$
\State $R\gets\Call{InitializeRecord}{x}$
\State run the one-shot Manager and append its task targets to $R$
\State construct $Q_{\star}$ from the question stem and copied Manager targets
\State $M\gets\psi(Q_{\star})$ and $h\gets\varnothing$ \Comment{no record state refreshed yet}

\For{$t=1,\ldots,T$}
    \State $(M,h)\gets\Call{Refresh-Memory}{R,M,h,Q_{\star},t}$
    \State obtain decision $d_t$ from the frozen task loop, using any scheduled role view
    \State append the plan record for $d_t$ to $R$
    \If{$d_t$ requests an inquiry action}
        \State Executor instantiates $d_t$ as a Reasoner call or validated tool-call batch
        \State execute the call(s) and append their typed outputs to $R$
        \State \textbf{continue}
    \EndIf
    \State append the submitted candidate $y_t$ to $R$
    \State $(M,h)\gets\Call{Refresh-Memory}{R,M,h,Q_{\star},t}$
    \State $V_t^V\gets\mathcal P_V(M)$; obtain and append $v_t\gets\pi_V(q,I,y_t,\Omega,V_t^V)$
    \If{$v_t$ accepts $y_t$}
        \State \Return $y_t$ \Comment{unchanged verified early return}
    \EndIf
    \State append the rejection feedback to $R$
    \If{the rejected state still contains an unaccepted crop}
        \State $(M,h)\gets\Call{Refresh-Memory}{R,M,h,Q_{\star},t}$
        \State \Return the original Answerer fallback from the current memory
    \EndIf
\EndFor
\State $(M,h)\gets\Call{Refresh-Memory}{R,M,h,Q_{\star},T}$
\State \Return the prediction under the native terminal protocol with $V_T^A\gets\mathcal P_A(M)$
\end{algorithmic}
\endgroup
\end{algorithm}

\paragraph{V$^\star$Bench.}
V$^\star$Bench~\citep{wu2024v} evaluates whether a model can
locate and inspect small relevant targets in visually crowded, high-resolution
natural images. It contains 191 human-curated questions based on 191 images
from SA-1B, with an average image resolution of $2246\times1582$. The benchmark
contains two subsets. Attribute Recognition has 115 questions about properties
such as an object's color or material. Spatial Relationship Reasoning has 76
questions about the relative position of two objects. The released evaluation
uses manually reviewed multiple-choice answers, with four choices for converted
open-ended questions and two choices for binary questions. We evaluate all 191
questions and report Attribute, Relation, and overall accuracy. The overall
score pools the two subsets in their released 115-to-76 proportion for the
benchmark-level result.

\paragraph{TreeBench.}
TreeBench~\citep{wang2026traceable} evaluates visual
grounded reasoning in dense real-world scenes where the queried targets may be
small, visually similar, or involved in second-order spatial relations. Its 405
human-verified question-answer pairs are constructed from high-density SA-1B
images and include annotated target regions associated with each question. The
benchmark organizes ten competencies into two
protocols. The 149 Perception questions cover Attributes, Material, Physical
State, Object Retrieval, and OCR-Integrated Question Answering. The 256
Reasoning questions cover Perspective Transform, Ordering, Contact and
Occlusion, Spatial Containment, and Comparison. We report Perception,
Reasoning, and overall accuracy. The overall score pools all 405 questions
across the released 149-to-256 protocol split.

\paragraph{HRBench-4K and HRBench-8K.}
HRBench~\citep{wang2025divide} is designed to test
fine-grained perception at resolutions beyond those of conventional
multimodal benchmarks. It contains 200 manually selected 8K images from DIV8K
and the Internet. Crops centered on the question-relevant content form the
corresponding 4K version, allowing the same capabilities to be evaluated at two
resolutions. Each resolution contains 100 Fine-grained Single-instance
Perception questions and 100 Fine-grained Cross-instance Perception questions.
FSP asks for properties of a specific object, including fine visual attributes
such as color and material. FCP requires comparison of multiple objects, with a
focus on their relative spatial positions. Questions are multiple choice. The
official cyclic-permutation protocol rotates the option order and averages
correctness over the resulting presentations to reduce option-position bias.
The four rotations yield 800 option-order presentations per resolution from
the same 200 questions. We report FSP, FCP, and overall accuracy under the same
protocol at both 4K and 8K resolution.

\paragraph{XLRS-Bench Lite.}
XLRS-Bench~\citep{wang2025xlrs} evaluates
multimodal models on real ultra-high-resolution remote-sensing imagery. The
full benchmark contains 1,400 images with an average resolution of
$8500\times8500$, together with 45,942 human-verified annotations spanning
VQA, visual grounding, and detailed captioning. Following the official Lite
multiple-choice protocol, we evaluate all 13 VQA subtasks: eight perception
tasks and five reasoning tasks. The benchmark reports detailed captioning and
visual grounding as separate generative and localization tracks. The eight
perception tasks are Overall Counting
abbreviated as OC, Regional Counting as RC, Overall Land Use Classification as
OLUC, Regional Land Use Classification as RLUC, Object Classification as OCC,
Object Color as OCL, Object Motion State as OMS, and Object Spatial
Relationship as OSR. The five reasoning tasks are Anomaly Detection and
Interpretation abbreviated as AD, Environmental Condition Reasoning as ECR,
Counting with Complex Reasoning as CCR, Route Planning as RP, and Regional
Counting with Change Detection as RCCD. We report accuracy for every task.
Table~\ref{tab:xlrs_results} reports all 13 task scores and their equally
weighted macro average.

\subsection{XLRS-Bench Lite Task Breakdown}
\label{app:xlrs_breakdown}
Table~\ref{tab:xlrs_results} reports accuracy for every task in the official
XLRS-Bench Lite multiple-choice VQA protocol and their macro average. The 13
columns cover all eight perception tasks and all five reasoning tasks in this
track. Published results provide external references, while Direct, the
Multi-Agent Baseline, and \method are evaluated with the same 
configuration used in Table~\ref{tab:main_results}.

\begin{table}[!htbp]
\centering
\caption{XLRS-Bench Lite accuracy on all 13 tasks in its multiple-choice VQA protocol and their macro average. Green boxes indicate improvements over the Multi-Agent Baseline.}
\label{tab:xlrs_results}
\tablebodyfont
\setlength{\tabcolsep}{1.25pt}
\renewcommand{\arraystretch}{1.08}
\begin{adjustbox}{max width=\textwidth}
\begin{tabular}{l|rrrrrrrr|rrrrr|r}
\toprule
\textbf{Method} & \multicolumn{8}{c}{\cellcolor{SearchBg}\textbf{Perception}} & \multicolumn{5}{c}{\cellcolor{AgenticBg}\textbf{Reasoning}}
& \cellcolor{DeltaBg}\textbf{Macro} \\
\cmidrule(lr){2-9}\cmidrule(lr){10-14}
& \textbf{OC} & \textbf{RC} & \textbf{OLUC} & \textbf{RLUC} & \textbf{OCC} & \textbf{OCL} & \textbf{OMS} & \textbf{OSR}
& \textbf{AD} & \textbf{ECR} & \textbf{CCR} & \textbf{RP} & \textbf{RCCD} & \\
\midrule
\multicolumn{15}{l}{\emph{Published task-level results}} \\
GPT-4o~\citep{hurst2024gpt} & 25.0 & 32.0 & 15.0 & 66.0 & 9.5 & 11.3 & 11.7 & 24.6 & 73.0 & 73.0 & 25.0 & 35.0 & 20.0 & 32.4 \\
LLaVA-OneVision-7B~\citep{li2024llava} & 25.0 & 38.0 & 2.0 & 69.5 & 35.9 & 35.3 & 65.0 & 25.2 & 76.0 & 83.0 & 36.0 & 24.0 & 43.3 & 42.9 \\
InternVL3-8B~\citep{zhu2025internvl3} & 40.0 & 39.0 & 10.0 & 71.5 & 44.5 & 30.8 & 65.0 & 25.2 & 77.0 & 82.0 & 50.0 & 36.0 & 21.7 & 45.6 \\
GeoChat~\citep{kuckreja2024geochat} & 16.7 & 29.0 & 2.0 & 23.0 & 21.1 & 16.8 & 35.0 & 24.2 & 33.0 & 43.0 & 21.0 & 10.0 & 24.0 & 23.0 \\
EarthDial~\citep{soni2025earthdial} & 18.3 & 42.0 & 1.0 & 36.0 & 31.3 & 31.0 & 65.0 & 24.8 & 62.0 & 71.0 & 50.0 & 43.0 & 48.3 & 40.3 \\
ZoomEarth~\citep{liu2026zoomearth} & 30.0 & 38.0 & 8.0 & 63.0 & 35.1 & 33.9 & 65.0 & 31.4 & 66.0 & 73.0 & 40.0 & 22.0 & 28.3 & 41.1 \\
GeoLLaVA-8K~\citep{wang2026geollava} & 26.7 & 38.0 & 49.0 & 69.0 & 41.6 & 31.6 & 65.0 & 35.0 & 67.0 & 78.0 & 52.0 & 66.0 & 50.0 & 51.5 \\
DeepEyes~\citep{zheng2026deepeyes} & 31.7 & 41.0 & 33.0 & 75.0 & 41.6 & 38.1 & 68.3 & 31.4 & 70.0 & 78.0 & 46.0 & 46.0 & 50.0 & 50.0 \\
GeoEyes~\citep{wang2026geoeyes} & 38.3 & 40.0 & 24.0 & 73.5 & 59.5 & 66.1 & 68.3 & 32.2 & 77.0 & 80.0 & 50.0 & 56.0 & 40.0 & 54.2 \\
\midrule
\multicolumn{15}{l}{\emph{Our evaluations (Qwen3-VL-8B)}} \\
Direct & 23.33 & 49.00 & 2.00 & 67.00 & 38.12 & 35.38 & 66.67 & 25.60 & 65.00 & 80.00 & 47.00 & 47.00 & 50.00 & 45.85 \\
Multi-Agent Baseline & 13.33 & 44.00 & 25.00 & 76.00 & 44.88 & 41.25 & 66.67 & 30.60 & 76.00 & 79.00 & 49.00 & 39.00 & 45.00 & 48.44 \\
\tablebestrow
\textbf{ESTA-Mem (Ours)} & \resultbox{GainBgLight}{20.00} & \resultbox{GainBgLight}{47.00} & 25.00 & \resultbox{GainBgLight}{80.50} & \resultbox{GainBgLight}{46.50} & \resultbox{GainBgLight}{42.38} & 63.33 & 30.40 & 75.00 & 79.00 & \resultbox{GainBgLight}{50.00} & 35.00 & 45.00 & \resultbox{GainBgLight}{49.16} \\
\bottomrule
\end{tabular}
\end{adjustbox}

\end{table}

The task breakdown shows whether the aggregate XLRS result is concentrated in
one category or shared across different capabilities. The matched rows in
Table~\ref{tab:xlrs_results} show improvements on six tasks and ties on three,
with gains spanning both perception and reasoning. The positive macro average
therefore reflects changes across the task taxonomy and extends the memory
effect beyond the benchmarks used for detailed trajectory analysis.

\subsection{Memory Reproduction and Adaptation Protocols}
\label{app:modern_memory_adaptations}

We compare all memory alternatives within the same multi-agent system. Each method receives agent records and visual assets from its own run on the current question, while the task roles, visual operations, reasoning budget, stopping rule, decoding, and answer selection remain fixed. 
Memory starts fresh for every question. 
Reflection and Delta Summary run at the same decision points with the same generation limit, and Flat History matches the length of the delivered role view. 
Rolling Summary and the adapted memory systems retain their own update and retrieval procedures. 
Table~\ref{tab:modern_memory_adaptations} organizes the comparison by retained state, online update, retrieval rule, and readout. 
It shows how context controls, adapted structured-memory systems, and \method turn execution records into task-role inputs through their respective memory organizations. 
Table~\ref{tab:implementation_profile} reports a separate comparison with a controlled memory-call budget, including accuracy and runtime in that setting.

\begin{table}[!htbp]
\centering
\caption{Memory mechanisms retained in the within-episode comparisons.
Each method uses the same task agents but keeps its own update and retrieval procedure.}
\label{tab:modern_memory_adaptations}
\tablebodyfont
\fontsize{8.4pt}{9.6pt}\selectfont
\setlength{\tabcolsep}{2.3pt}
\renewcommand{\arraystretch}{1.04}
\begin{tabularx}{\dimexpr\linewidth-6pt\relax}{@{}P{0.19\linewidth}|P{0.197\linewidth}P{0.19\linewidth}P{0.19\linewidth}|>{\raggedright\arraybackslash}X@{}}
\toprule
\multicolumn{1}{@{}>{\columncolor{ControlBg}[0pt][2.3pt]}l|}{\textbf{Method}} &
\cellcolor{SearchBg}\textbf{Retained state} &
\cellcolor{SearchBg}\textbf{Online update} &
\cellcolor{SearchBg}\textbf{Retrieval rule} &
\multicolumn{1}{>{\columncolor{ScienceBg}[2.3pt][0pt]}l@{}}{\textbf{Delivered readout}} \\
\midrule
\rowcolor{ControlBg!55}
\multicolumn{5}{@{}l}{\textit{Context organization}} \\
\rowcolor{black!3}
\makecell[l]{Reflection\\generic audit\\trigger-matched}
& \makecell[l]{Raw event prefix\\plus one generic\\reflection record}
& \makecell[l]{Frozen audit trigger\\over current-sample\\event packets}
& \makecell[l]{Read complete prefix\\without constructing\\persistent state}
& \makecell[l]{Native task context\\plus the generic\\reflection readout} \\[3.5pt]
\rowcolor{auditstripe}
\makecell[l]{Delta Summary\\textual state\\trigger-matched}
& \makecell[l]{Recursive summary\\plus the latest\\recorded state delta}
& \makecell[l]{Same trigger and\\generation cap as\\the Reflection control}
& \makecell[l]{Select the latest\\rewritten summary\\and current delta}
& \makecell[l]{Native task context\\plus summary and\\latest state delta} \\[3.5pt]
\rowcolor{black!3}
\makecell[l]{Flat History\\ordered context\\token-matched}
& \makecell[l]{Chronological events\\in an ordered flat\\history serialization}
& \makecell[l]{Append each event,\\preserve its order,\\and skip compression}
& \makecell[l]{Truncate ordered\\events to the same\\role-view budget}
& \makecell[l]{Token-matched flat\\history at the same\\memory-read point} \\[3.5pt]
\makecell[l]{Rolling Summary\\recursive textual\\memory control}
& \makecell[l]{One sample-local\\natural-language\\recursive summary}
& \makecell[l]{Update the summary\\after each immutable\\event is appended}
& \makecell[l]{Replace the prior\\summary and read\\the latest version}
& \makecell[l]{Latest recursive\\natural-language\\shared summary} \\[4.2pt]
\rowcolor{MathBg!45}
\multicolumn{5}{@{}l}{\textit{Structured memory}} \\
\rowcolor{black!3}
\makecell[l]{A-MEM\\linked-note memory\\system~\citeyearpar{xu2026mem}}
& \makecell[l]{Atomic memory notes,\\semantic neighbors,\\and dynamic links}
& \makecell[l]{Adapt each event\\into note creation\\or note evolution}
& \makecell[l]{Find MiniLM\\semantic neighbors,\\then expand links}
& \makecell[l]{Retrieved notes\\together with their\\linked neighbors} \\[3.5pt]
\makecell[l]{Online AMA-Agent\\adaptive aggregation\\system~\citeyearpar{zhao2026ama}}
& \makecell[l]{State/causal graph\\online memory\\sufficiency checks}
& \makecell[l]{Build online graphs\\from temporally\\adjacent events}
& \makecell[l]{Retrieve semantic\\graph neighbors and\\keyword matches}
& \makecell[l]{Seed events with\\graph and keyword\\retrieved neighbors} \\[3.5pt]
\rowcolor{black!3}
\makecell[l]{Mem0-Graph\\entity-relation graph\\system~\citeyearpar{chhikara2025mem0}}
& \makecell[l]{Extracted facts,\\entity relations, and\\conflict records}
& \makecell[l]{Apply \textit{Add}/\textit{Update},\\\textit{Delete}/\textit{None}\\within each trajectory}
& \makecell[l]{Retrieve semantic\\facts, then expand\\the entity graph}
& \makecell[l]{Retrieved facts\\together with their\\incident relations} \\[4.2pt]
\rowcolor{StateBg!65}
\multicolumn{5}{@{}l}{\textit{Task-state memory}} \\
\rowcolor{StateBg!28}
\makecell[l]{\textbf{ESTA-Mem}\\typed relational\\state memory (ours)}
& \makecell[l]{Typed event log,\\source--state graph,\\tree, and ledger}
& \makecell[l]{Replay new events,\\then audit newly\\recorded observations}
& \makecell[l]{Replay synchronized\\state and project\\by receiving role}
& \makecell[l]{Read-only view of\\task-relevant source\\and state relations} \\
\bottomrule
\end{tabularx}
\normalsize
\end{table}

\FloatBarrier

\appendixsection{Metrics and Statistical Comparisons}
\label{app:experimental_metrics}

Each question trajectory is the independent unit, and all comparisons pair
predictions for the same question. Prefixes, events, graph edges, model calls,
and audit operations are within-trajectory measurements, not independent
replicates. Fix/Reg counts corrections and regressions on paired questions.
Within each benchmark, their difference divided by the number of questions gives the accuracy gain, and paired differences are assessed with a two-sided exact McNemar test. For component ablations, the cross-benchmark gain is the unweighted mean
of the two benchmark-level gains, with stratified paired intervals and tests. 
We apply Holm correction within the reasoning-budget and component-ablation comparisons. TSPI $p$ values come from
within-dataset permutations that preserve workload distributions; reported
regression estimates use sample-clustered standard errors.

\paragraph{Outcome-independent mechanism groups.}
The mechanism view covers all 596 V$^\star$ and TreeBench examples. Direct readout
combines V$^\star$ direct-attribute questions with TreeBench Perception categories,
whereas evidence integration combines V$^\star$ relative-position questions with
TreeBench Reasoning categories. This outcome-independent mapping is fixed from
benchmark taxonomy before method outputs are loaded and is used only to localize
gains post hoc. Because the interaction interval crosses zero, the subgroup
contrast is reported descriptively rather than interpreted causally.

\paragraph{Trajectory dynamics.}
Let $z_{i,0}^{(m)}$ denote correctness at the first answer-bearing state and
$z_{i,T}^{(m)}$ denote terminal correctness under method $m$. We measure recovery
and retention as
\begin{equation}
R_T^{(m)}=\frac{1}{N}\sum_{i=1}^{N}
\left(1-z_{i,0}^{(m)}\right)z_{i,T}^{(m)},
\qquad
K_T^{(m)}=
\frac{\sum_{i=1}^{N}z_{i,0}^{(m)}z_{i,T}^{(m)}}
{\sum_{i=1}^{N}z_{i,0}^{(m)}}.
\label{eq:trajectory_dynamics}
\end{equation}
Recovery averages over all $N$ questions, whereas retention conditions on
initially correct cases; the two rates are therefore neither additive nor
complementary. Since methods may emit their first answer at different steps, they
summarize method-specific trajectories rather than a shared initial state.

\paragraph{Trajectory-state pressure.}
For sample $i$ in dataset $d_i$, let $s_i$, $n_i^{\mathrm{call}}$, and $\ell_i$ denote the
baseline trajectory's reasoning steps, VLM calls, and input tokens. Their
within-dataset empirical CDFs define
\begin{equation}
\mathrm{TSPI}_i
=\frac{1}{3}\left[
\widehat F^{(d_i)}_{\mathrm{step}}(s_i)
+\widehat F^{(d_i)}_{\mathrm{call}}(n_i^{\mathrm{call}})
+\widehat F^{(d_i)}_{\mathrm{tok}}(\ell_i)
\right]\in[0,1].
\label{eq:tspi}
\end{equation}
Each empirical CDF maps a raw count to its within-dataset rank. Their mean is
high when the baseline already requires many steps, calls, and tokens. TSPI uses
neither \method outputs nor answer correctness, and therefore indexes baseline
trajectory pressure rather than a memory failure.

\paragraph{Continuous TSPI association.}
Let $b_i,m_i\in\{0,1\}$ indicate matched baseline and \method correctness. Their
paired change $g_i=m_i-b_i\in\{-1,0,1\}$ follows the dataset-specific model
\begin{equation}
g_i=\alpha_{d_i}+\beta\,\mathrm{TSPI}_i+\varepsilon_i.
\label{eq:tspi_association}
\end{equation}
We report $100\beta$ in points per TSPI unit and assess it by within-dataset
permutation. Because TSPI spans $[0,1]$, $100\beta$ is the fitted change across
its full range, not the gain from one extra reasoning step. It describes an
association with baseline workload rather than a causal effect of added computation.

\paragraph{Auditor activity and latency.}
Let $C$ count MemoryAgent calls, $W$ calls committing a non-empty write, $Q$
questions, and $Q_W$ questions containing at least one write. For dataset $d$,
$\bar t_{\mathrm{mem}}^{(d)}$ and $\bar t_{\mathrm{e2e}}^{(d)}$ denote mean total
MemoryAgent and end-to-end time per question. We report
\begin{equation}
r_{\mathrm{call}}=\frac{W}{C},
\qquad
r_{\mathrm{sample}}=\frac{Q_W}{Q},
\qquad
s_{\mathrm{lat}}^{(d)}=
\frac{\bar t_{\mathrm{mem}}^{(d)}}{\bar t_{\mathrm{e2e}}^{(d)}}.
\label{eq:audit_rates}
\end{equation}
Failed calls count toward $C$ but not $W$. A valid call returning an empty
operation list is a no-op, not a failure. The latency numerator sums all
MemoryAgent time within each question before averaging; mean per-call latency
cannot replace it.

\appendixsection{When Correct Candidates Become Available}
\label{app:anytime_candidate_states}

\paragraph{Saved-run reconstruction.}
We reconstruct each method's answer-state sequence from its saved execution
record. Whenever the system records a concrete option for the current question,
that state enters the sequence, and every method also contributes its final
returned answer. Each timestamp includes all earlier model calls, so the curves
show when the complete system first makes a usable answer available under its
own execution protocol for every evaluated question. This preserves the native
order of answer formation while keeping timing comparisons at the complete
system level from the initial search to the returned prediction within one
end-to-end reasoning process.

\paragraph{Anytime accuracy and event times.}
Let $\widehat y_i^{(m)}(t)$ be the latest candidate available for sample $i$
under method $m$ by elapsed time $t$, and set $\widehat y_i^{(m)}(t)=\bot$
until its first candidate appears. We evaluate the latest recorded state at
time $t$ over the complete set of $N$ questions:
\begin{equation}
A_m(t)=\frac{1}{N}\sum_{i=1}^{N}
\indicator\!\left[\widehat y_i^{(m)}(t)=y_i\right].
\label{eq:anytime_accuracy}
\end{equation}
For candidate timestamps $\mathcal T_i^{(m)}$, we define when a correct state
first appears and when it remains correct through termination as the two
answer-availability events used in the analysis below:
\begin{align}
T_{i,m}^{\mathrm{first}}
&=\inf\left\{t\in\mathcal T_i^{(m)}\mid
\widehat y_i^{(m)}(t)=y_i\right\},\\
T_{i,m}^{\mathrm{stable}}
&=\inf\left\{t\in\mathcal T_i^{(m)}\mid
\widehat y_i^{(m)}(u)=y_i,
\ \forall u\in\mathcal T_i^{(m)},\ u\ge t\right\}.
\label{eq:anytime_event_times}
\end{align}
First-correct time marks the first correct answer state. Stable-correct time
marks the point after which all later recorded answers remain correct. Both
values are reconstructed after execution from the predictions and timestamps
stored in each frozen execution record for every compared method. The two
events distinguish transient correct states from answers that survive all
later updates and remain valid through the final system decision for every
evaluated question and method under the same reconstruction protocol used
consistently across all candidate-state timing analyses reported here.

\paragraph{Restricted and fixed-quality time.}
For event type $x\in\{\mathrm{first},\mathrm{stable}\}$, we set
$T_{i,m}^{x}=+\infty$ when the event is not reached. Let
$T_{i,m}^{\mathrm{end}}$ be the complete running time for question $i$ and let
$Q_{0.95}$ denote the empirical 95th percentile. The pooled completion times
define the horizon for a restricted-time measurement shared by all methods and
evaluated questions:
\begin{equation}
\tau_d=Q_{0.95}\!\left(
\left\{T_{i,m}^{\mathrm{end}}\right\}_{i,m}
\right),
\qquad
R_{m,d}^{x}(\tau_d)=\frac{1}{N_d}\sum_{i=1}^{N_d}
\min\!\left(T_{i,m}^{x},\tau_d\right).
\label{eq:restricted_anytime_time}
\end{equation}
The shared horizon is $40.56$ seconds for V$^\star$ and $171.37$ seconds for
TreeBench. For fixed-quality latency, we use 95\% of the Baseline's terminal
accuracy and find the earliest time from which the anytime curve remains at or
above that common quality target throughout the remaining evaluation period,
which gives the following fixed-quality latency for each method:
\begin{equation}
q_d=0.95\,A_{\mathrm{base},d}(\infty),
\qquad
L_{m,d}(q_d)=\inf\left\{t\mid A_{m,d}(u)\ge q_d,
\ \forall u\ge t\right\}.
\label{eq:fixed_quality_latency}
\end{equation}
The targets are $83.06\%$ for V$^\star$ and $48.56\%$ for TreeBench. With
terminal reasoning step $s_i^{(m)}$ and final correctness $z_{i,T}^{(m)}$, we
also measure how often an incorrect answer is committed before the shared
eight-step reasoning budget is exhausted for each evaluated method:
\begin{equation}
E_m=\frac{1}{N}\sum_{i=1}^{N}
\indicator\!\left[s_i^{(m)}<8\right]
\left(1-z_{i,T}^{(m)}\right).
\label{eq:incorrect_early_commit}
\end{equation}

\begin{figure}[!htbp]
\centering
\includegraphics[width=\textwidth]{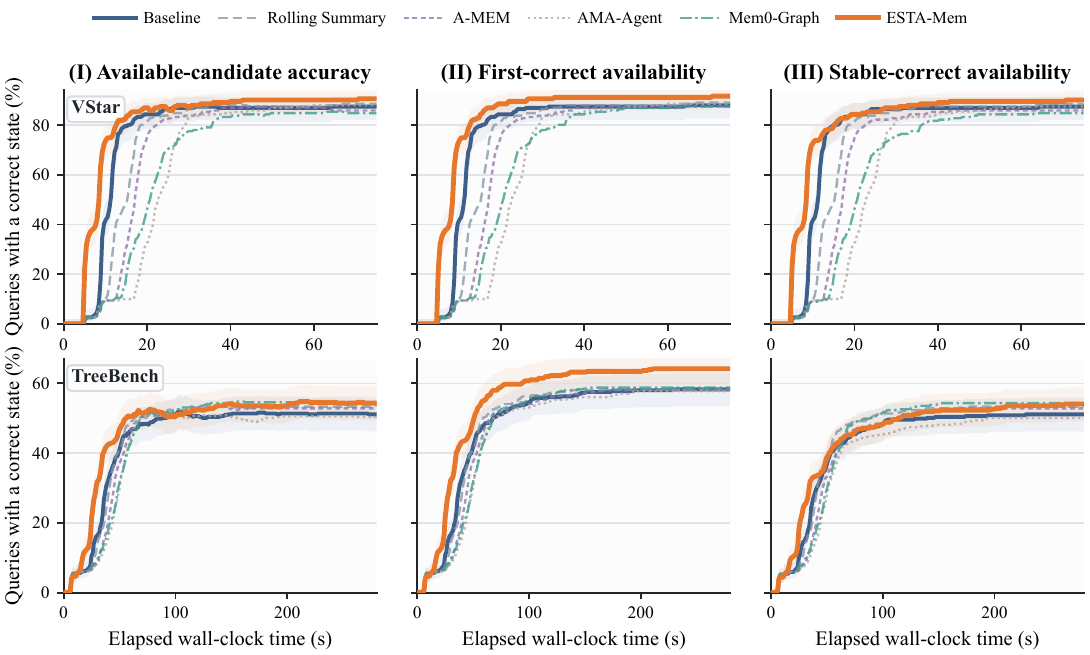}
\caption{Anytime formation of answer-bearing states. Curves are reconstructed
from timestamped states in the frozen traces. Current-candidate accuracy uses
the latest answer state recorded for each question by a given time point.
First-correct availability is the cumulative fraction that have produced a
correct state. Stable-correct availability is the fraction that have reached a
correct answer state whose later recorded answers remain correct. Shading shows pointwise 95\% Wilson intervals for the Baseline and ESTA-Mem curves.}
\label{fig:anytime_candidate_dynamics}
\end{figure}

Figure~\ref{fig:anytime_candidate_dynamics} traces answer quality over
wall-clock time. The left column reports latest-answer accuracy, the middle
column the first appearance of a correct answer, and the right column the point
at which it remains correct through termination. The rows correspond to
V$^\star$ and TreeBench. Across both benchmarks, \method rises earlier and
reaches higher coverage, showing that compiled memory helps the multi-agent
system find correct answers sooner and retain them through the final prediction.

\FloatBarrier

Table~\ref{tab:anytime_state_summary} summarizes how broadly and how quickly
the two correct-answer events in Figure~\ref{fig:anytime_candidate_dynamics}
are reached. First-correct coverage measures how many questions produce a
correct answer at least once, while stable-correct coverage measures how many
retain a correct answer through termination. The median reports the typical
time among reached events, and restricted time combines event coverage and
latency under the shared horizon. \method improves every first-correct measure
on both benchmarks and also raises stable-correct coverage, showing that its
advantage begins with earlier discovery and continues as those answers remain
stable throughout later reasoning and final answer selection across both
benchmarks over the complete evaluation horizon of each recorded trajectory.

\begin{table}[!htbp]
\centering
\caption{Correct-state availability and latency.}
\label{tab:anytime_state_summary}
\tablebodyfont
\fontsize{8.1pt}{9.3pt}\selectfont
\setlength{\tabcolsep}{4.0pt}
\renewcommand{\arraystretch}{1.08}
\begin{adjustbox}{max width=\textwidth}
\rowcolors{2}{auditstripe}{white}
\begin{tabular}{ll|rrr|rr}
\toprule
\multicolumn{2}{c|}{\cellcolor{ControlBg}\textbf{Configuration}} &
\multicolumn{3}{c|}{\cellcolor{SearchBg}\textbf{First-correct state}} &
\multicolumn{2}{c}{\cellcolor{AgenticBg}\textbf{Stable-correct state}} \\
\cmidrule(lr){1-2}\cmidrule(lr){3-5}\cmidrule(lr){6-7}
\tableheadrow
\textbf{Dataset} & \textbf{Method} & \textbf{Coverage (\%)} &
\textbf{Median (s)} & \textbf{Restricted (s)} &
\textbf{Coverage (\%)} & \textbf{Restricted (s)} \\
\midrule
V$^\star$ & Multi-Agent Baseline & 87.96 & 10.79 & 14.80 & 87.43 & 14.87 \\
\tablebestrow
V$^\star$ & \textbf{ESTA-Mem} & \bestcell{91.62} & \bestcell{8.34} & \bestcell{11.36} & \bestcell{90.05} & \bestcell{12.42} \\
\midrule
TreeBench & Multi-Agent Baseline & 58.27 & 36.84 & 97.68 & 51.11 & 106.20 \\
\tablebestrow
TreeBench & \textbf{ESTA-Mem} & \bestcell{64.44} & \bestcell{29.98} & \bestcell{86.36} & \bestcell{55.31} & \bestcell{103.04} \\
\bottomrule
\end{tabular}
\end{adjustbox}
\normalsize
\end{table}

\FloatBarrier

Table~\ref{tab:anytime_coverage_terminal} connects this earlier discovery to
the answer ultimately returned by the system. Ever-correct coverage records
whether a correct option appears anywhere in the trajectory, and terminal
accuracy records whether the final output is correct. \method achieves the
highest value for both measures on V$^\star$ and TreeBench. The joint increase
shows that compiled memory creates more correct answer opportunities and helps
the multi-agent system preserve more of them in its final returned predictions.

\begin{table}[!htbp]
\centering
\caption{Correct-candidate coverage and terminal accuracy on matched trajectories.}
\label{tab:anytime_coverage_terminal}
\tablebodyfont
\setlength{\tabcolsep}{4.5pt}
\rowcolors{2}{auditstripe}{white}
\begin{tabular}{l|rrr|rrr}
\toprule
& \multicolumn{3}{c|}{\cellcolor{SearchBg}\textbf{Ever-correct coverage (\%)}}
& \multicolumn{3}{c}{\cellcolor{AgenticBg}\textbf{Terminal accuracy (\%)}} \\
\cmidrule(lr){2-4}\cmidrule(lr){5-7}
\tableheadrow
\textbf{Dataset} & \textbf{ESTA-Mem} & \textbf{Baseline} &
\textbf{Best other memory} & \textbf{ESTA-Mem} & \textbf{Baseline} &
\textbf{Gain} \\
\midrule
V$^\star$ & \bestcell{91.62} & 87.96 & 89.01 & \bestcell{90.05} & 87.43 & \bestcell{+2.62} \\
TreeBench & \bestcell{64.44} & 58.27 & 58.77 & \bestcell{55.31} & 51.11 & \bestcell{+4.20} \\
\bottomrule
\end{tabular}
\normalsize
\end{table}

Table~\ref{tab:anytime_paired_timing} compares \method and the Multi-Agent
Baseline on the same questions, isolating when the correct state becomes
available. First-correct time falls by 23.22\% on V$^\star$ and 11.59\% on
TreeBench, with both paired intervals entirely below zero. Stable-correct time
also arrives earlier, including a supported 16.47\% reduction on V$^\star$.
These paired results confirm that the earlier rise in Figure~\ref{fig:anytime_candidate_dynamics}
comes from question-level timing improvements under the same matched evaluation.

\begin{table}[!htbp]
\centering
\caption{Paired candidate-state timing on matched trajectories. Highlighted
reductions mark earlier availability, with paired intervals below zero for the
same questions under the shared definition.}
\label{tab:anytime_paired_timing}
\tablebodyfont
\setlength{\tabcolsep}{5pt}
\renewcommand{\arraystretch}{1.10}
\begin{tabular}{ll|rrr}
\toprule
\multicolumn{2}{c|}{\cellcolor{ControlBg}\textbf{Event cohort}} &
\multicolumn{3}{c}{\cellcolor{DeltaBg}\textbf{Paired timing improvement}} \\
\cmidrule(lr){1-2}\cmidrule(lr){3-5}
\tableheadrow
\textbf{Event} & \textbf{Dataset} & \textbf{Paired change (s)} &
\textbf{95\% CI (s)} & \textbf{Reduction} \\
\midrule
\multirow{2}{*}{Restricted TTFC} & V$^\star$ & $-3.44$ & $[-4.19,-2.74]$ & \bestcell{23.22\%} \\
 & TreeBench & $-11.32$ & $[-14.99,-7.86]$ & \bestcell{11.59\%} \\
\addlinespace[1.5pt]
\multirow{2}{*}{Restricted stable time} & V$^\star$ & $-2.45$ & $[-3.02,-1.87]$ & \bestcell{16.47\%} \\
 & TreeBench & $-3.16$ & $[-6.20,-0.12]$ & \bestcell{2.97\%} \\
\bottomrule
\end{tabular}
\normalsize
\end{table}

Table~\ref{tab:anytime_stable_comparisons} extends the stable-answer analysis
from the baseline to alternative memory organizations. On V$^\star$, \method
reaches a stable correct answer earlier than every reference method. On
TreeBench, it also improves over A-MEM, AMA-Agent, and Mem0-Graph. The largest
reductions appear against adaptive and graph-based memories, indicating that a
task-aligned compiled state organizes the current trajectory into a usable
answer more quickly than general-purpose memory updates operating over the
same question trajectory from initial search through the final prediction
under the shared evaluation protocol used for every candidate-state timing
comparison reported in this section.

\begin{table}[H]
\centering
\caption{Paired stable-correct timing relative to every reference method.
Highlighted reductions use the same questions and have paired intervals below
zero under the shared event-time definition.}
\label{tab:anytime_stable_comparisons}
\tablebodyfont
\setlength{\tabcolsep}{7pt}
\renewcommand{\arraystretch}{1.10}
\begin{tabular}{ll|rr}
\toprule
\multicolumn{2}{c|}{\cellcolor{ControlBg}\textbf{Reference}} &
\multicolumn{2}{c}{\cellcolor{DeltaBg}\textbf{Stable-time improvement}} \\
\cmidrule(lr){1-2}\cmidrule(lr){3-4}
\tableheadrow
\textbf{Dataset} & \textbf{Reference method} & \textbf{Reduction} &
\textbf{Paired 95\% interval (s)} \\
\midrule
\multirow{5}{*}{V$^\star$}
& Multi-Agent Baseline & \bestcell{16.47\%} & $[-3.02,-1.87]$ \\
& Rolling Summary     & \bestcell{29.23\%} & $[-5.74,-4.52]$ \\
& A-MEM               & \bestcell{37.58\%} & $[-8.22,-6.75]$ \\
& AMA-Agent           & \bestcell{48.55\%} & $[-12.75,-10.64]$ \\
& Mem0-Graph          & \bestcell{46.49\%} & $[-11.96,-9.66]$ \\
\midrule
\multirow{5}{*}{TreeBench}
& Multi-Agent Baseline & \bestcell{2.97\%} & $[-6.20,-0.12]$ \\
& Rolling Summary     & 0.15\%           & $[-3.61,3.48]$ \\
& A-MEM               & \bestcell{3.56\%} & $[-6.91,-0.80]$ \\
& AMA-Agent           & \bestcell{8.11\%} & $[-12.10,-6.03]$ \\
& Mem0-Graph          & 2.20\%           & $[-5.55,0.85]$ \\
\bottomrule
\end{tabular}
\normalsize
\end{table}

Table~\ref{tab:anytime_fixed_quality} compares the time needed to reach and sustain the same candidate-accuracy target on each dataset. \method reaches the target before every listed
reference and records the lowest incorrect early-commit rate on both benchmarks.
Together with the preceding tables, this links earlier correct-state formation to sustained candidate accuracy under matched target definitions.

\begin{table}[H]
\centering
\caption{Fixed-quality latency and incorrect early commits.}
\label{tab:anytime_fixed_quality}
\tablebodyfont
\fontsize{8.4pt}{9.6pt}\selectfont
\setlength{\tabcolsep}{6.0pt}
\renewcommand{\arraystretch}{1.00}
\begin{tabular}{lrl|rr}
\toprule
\multicolumn{3}{c|}{\cellcolor{ControlBg}\textbf{Configuration}} &
\multicolumn{2}{c}{\cellcolor{DeltaBg}\textbf{Availability and commitment}} \\
\cmidrule(lr){1-3}\cmidrule(lr){4-5}
\tableheadrow
\textbf{Dataset} & \textbf{Target (\%)} & \textbf{Method} &
\textbf{Latency (s)} & \textbf{Incorrect early commit (\%)} \\
\midrule
\multirow{6}{*}{V$^\star$} & \multirow{6}{*}{83.06} & Multi-Agent Baseline & 17.33 & 11.52 \\
& & Rolling Summary & 21.41 & 10.99 \\
& & A-MEM & 25.80 & 13.09 \\
& & AMA-Agent & 29.88 & 10.99 \\
& & Mem0-Graph & 37.85 & 13.61 \\
\tablebestrow
& & \textbf{ESTA-Mem} & \bestcell{15.11} & \bestcell{8.90} \\
\midrule
\multirow{6}{*}{TreeBench} & \multirow{6}{*}{48.56} & Multi-Agent Baseline & 76.61 & 38.27 \\
& & Rolling Summary & 58.38 & 41.23 \\
& & A-MEM & 63.32 & 40.25 \\
& & AMA-Agent & 65.08 & 40.74 \\
& & Mem0-Graph & 66.93 & 41.73 \\
\tablebestrow
& & \textbf{ESTA-Mem} & \bestcell{53.14} & \bestcell{37.78} \\
\bottomrule
\end{tabular}
\normalsize
\end{table}

\appendixsection{Paired Accuracy and Component Analyses}
\label{app:treebench_statistics}
\appendixsubsection{Reasoning Budgets on TreeBench}
We test reasoning budgets of 4, 8, 12, and 16 steps on the same TreeBench
questions. Table~\ref{tab:treebench_paired} pairs each \method run with its
baseline and reports accuracy, fixes and regressions, confidence intervals, and
Holm-adjusted McNemar tests. At every budget, fixes outnumber regressions and the
paired interval stays above zero, showing that compiled memory remains useful
across both short and long reasoning trajectories under the same TreeBench
evaluation protocol used throughout.

\begin{table}[H]
\centering
\caption{Paired TreeBench accuracy across four reasoning budgets.}
\label{tab:treebench_paired}
\tablebodyfont
\setlength{\tabcolsep}{3pt}
\rowcolors{2}{auditstripe}{white}
\begin{adjustbox}{max width=\linewidth}
\begin{tabular}{r|rrr|rrrr}
\toprule
\multicolumn{1}{c|}{\cellcolor{ControlBg}\textbf{Budget}} &
\multicolumn{3}{c|}{\cellcolor{SearchBg}\textbf{Accuracy}} &
\multicolumn{4}{c}{\cellcolor{DeltaBg}\textbf{Paired inference}} \\
\cmidrule(lr){1-1}\cmidrule(lr){2-4}\cmidrule(lr){5-8}
\tableheadrow
\textbf{$T$} & \textbf{Baseline} & \textbf{ESTA-Mem} & \textbf{$\Delta$} &
\textbf{Fix/Reg.} & \textbf{95\% CI} & \textbf{Exact $p$} & \textbf{Holm $p$} \\
\midrule
4  & 51.11 & \bestcell{54.57} & \bestcell{+3.46} & 29/15 & [0.25, 6.67] & .0488 & .0488 \\
8  & 51.11 & \bestcell{55.31} & \bestcell{+4.20} & 27/10 & [1.48, 7.16] & .0076 & .0305 \\
12 & 51.60 & \bestcell{55.56} & \bestcell{+3.95} & 26/10 & [1.23, 6.91] & .0113 & .0305 \\
16 & 51.36 & \bestcell{55.56} & \bestcell{+4.20} & 27/10 & [1.23, 7.16] & .0076 & .0305 \\
\bottomrule
\end{tabular}
\end{adjustbox}
\normalsize
\end{table}

\FloatBarrier

\appendixsubsection{Component Ablations}
\label{app:provenance_graph_statistics}

Table~\ref{tab:provenance_graph_paired} expands the five component ablations
from Table~\ref{tab:system_ablation} into same-question pairs. Each row restores
one component while the other four stay fixed, revealing how that component
strengthens the complete design. We report the two benchmarks separately
and use their unweighted mean as the cross-benchmark average. Confidence
intervals resample paired questions within each benchmark before the two gains
are averaged, and exact tests use the same benchmark-stratified comparison.

\begin{table}[!htbp]
\centering
\caption{Same-question component analysis. Average is the unweighted mean of
V$^\star$ and TreeBench. Intervals and tests use benchmark-stratified paired
questions for every component.}
\label{tab:provenance_graph_paired}
\tablebodyfont
\fontsize{6.8pt}{8.0pt}\selectfont
\setlength{\tabcolsep}{2.0pt}
\renewcommand{\arraystretch}{1.04}
\begin{adjustbox}{max width=\textwidth}
\rowcolors{2}{auditstripe}{white}
\begin{tabular}{l|rrrr|rrrr}
\toprule
\multicolumn{1}{c|}{\cellcolor{ControlBg}\textbf{Component}} &
\multicolumn{4}{c|}{\cellcolor{SearchBg}\textbf{Performance}} &
\multicolumn{4}{c}{\cellcolor{DeltaBg}\textbf{Stratified paired inference}} \\
\cmidrule(lr){1-1}\cmidrule(lr){2-5}\cmidrule(lr){6-9}
\tableheadrow
\textbf{Component restored} & \textbf{V$^\star$ gain} & \textbf{TreeBench gain} &
\textbf{Avg. acc.} & \textbf{Avg. gain} & \textbf{Fix/Reg.} &
\textbf{95\% CI} & \textbf{Exact $p$} & \textbf{Holm $p$} \\
\midrule
online audit & \bestcell{+0.52} & \bestcell{+2.22} & $71.31\rightarrow72.68$ & \bestcell{+1.37}
& 22/12 & $[-0.37,3.13]$ & 0.1480 & 0.2695 \\
state tree & \bestcell{+2.09} & 0.00 & $71.63\rightarrow72.68$ & \bestcell{+1.05}
& 7/3 & $[0.00,2.33]$ & 0.0898 & 0.2695 \\
provenance graph & \bestcell{+2.62} & \bestcell{+2.96} & $69.89\rightarrow72.68$ & \bestcell{+2.79}
& 30/13 & $[0.86,4.81]$ & 0.0062 & \textbf{0.0248} \\
role-conditioned views & \bestcell{+2.09} & \bestcell{+4.44} & $69.41\rightarrow72.68$ & \bestcell{+3.27}
& 35/13 & $[1.29,5.32]$ & \textbf{0.0015} & \textbf{0.0075} \\
candidate ledger & 0.00 & \bestcell{+2.22} & $71.57\rightarrow72.68$ & \bestcell{+1.11}
& 15/6 & $[-0.15,2.38]$ & 0.1218 & 0.2695 \\
\bottomrule
\end{tabular}
\end{adjustbox}
\normalsize
\end{table}

Table~\ref{tab:provenance_graph_paired} shows positive average accuracy gains from all five components within the complete system. 
Online audit, the provenance graph, and role-conditioned views improve accuracy on both benchmarks. 
The state tree strengthens performance on V$^\star$, while the candidate ledger brings additional gains on TreeBench.
These results highlight the value of maintaining a clear current state and preserving candidate history, helping agents use accumulated observations to make better decisions as reasoning progresses.

The two provenance analyses further connect stored relations to final task
decisions. Table~\ref{tab:terminal_binding_stress} measures how controlled
changes to source and review bindings affect relation recovery, while
Table~\ref{tab:provenance_graph_paired} measures the online graph's contribution
to answer accuracy. Together, these results show that preserving source-aware
relations supports reliable memory readout and stronger end-to-end predictions
across the complete trajectories of both benchmarks under the same task
protocol.

\appendixsection{Structural Reliability of Compiled Memory}
\label{app:audit_analysis}

Compiled memory carries task, source, and review relations from the online
trajectory into every later role-specific read. Table~\ref{tab:integrity_audit}
replays every saved prefix and checks six properties of this process. Visual
grounding verifies that each observation remains connected to its source image
and region, while accepted-review lineage follows each active support relation
back to the reviews that established it. Prefix compilation rebuilds the memory
state after every recorded step, and typed-edge replay verifies that the same
relation types remain available after reconstruction. Occurrence identity
applies whitespace, capitalization, and wrapper changes to the observation text
and checks that the corresponding memory objects keep the same identity.
Sample and asset isolation then traces every record and generated image region
to the question that created it. Together, the audit covers 610 visual observations, 5,614 trajectory prefixes, 34,945 typed-edge checks, 1,788 surface-form trace pairs, and 921 generated assets across 596 complete traces drawn from both evaluated benchmarks.

\begin{table}[!htbp]
\centering
\caption{Structural reliability of compiled memory. Pass rates and one-sided
exact 95\% lower bounds use traces as independent units; scale reports the
internal records examined by the deterministic audit.}
\label{tab:integrity_audit}
\tablebodyfont
\setlength{\tabcolsep}{4pt}
\rowcolors{2}{auditstripe}{white}
\begin{tabularx}{\textwidth}{
>{\raggedright\arraybackslash}p{0.24\textwidth}
>{\raggedright\arraybackslash}p{0.18\textwidth}
>{\raggedright\arraybackslash}X|rrr}
\toprule
\multicolumn{3}{c|}{\cellcolor{ControlBg}\textbf{Invariant and audit unit}}
& \multicolumn{3}{c}{\cellcolor{DeltaBg}\textbf{Validated result}} \\
\cmidrule(lr){1-3}\cmidrule(lr){4-6}
\tableheadrow
\textbf{Invariant} & \textbf{Independent unit} & \textbf{Scale}
& \textbf{Pass} & \textbf{Rate} & \textbf{95\% LB} \\
\midrule
Visual grounding
& 508 traces & 610 observations
& \bestcell{508/508} & \bestcell{100\%} & 99.41\% \\
Accepted-review lineage
& 339 traces & 345 supporting observations
& \bestcell{339/339} & \bestcell{100\%} & 99.12\% \\
Prefix compilation
& 596 traces & 5,614 prefixes
& \bestcell{596/596} & \bestcell{100\%} & 99.50\% \\
Typed-edge replay
& 596 traces & 34,945 edge checks
& \bestcell{596/596} & \bestcell{100\%} & 99.50\% \\
Occurrence identity
& 596 traces & 1,788 trace pairs
& \bestcell{596/596} & \bestcell{100\%} & 99.50\% \\
Sample and asset isolation
& 596 traces & 921 generated assets
& \bestcell{596/596} & \bestcell{100\%} & 99.50\% \\
\bottomrule
\end{tabularx}
\normalsize
\end{table}

Each trace is one independent audit unit and passes when all applicable checks
within that trace succeed. The scale column summarizes the internal records
examined for each property. For $s$ passing traces among $n$
eligible traces, the final column reports the one-sided exact 95\% lower bound
$\operatorname{Beta}^{-1}(0.05;s,n-s+1)$ on the trace-level pass rate. The
observed 100\% pass rates therefore retain exact lower bounds of 99.12--99.50\%
across all six properties and both evaluated benchmarks.

\begin{table}[!htbp]
\centering
\caption{Controlled reference checks. One relation is changed per eligible trace,
and the structural checks detect changes in source identity, sample scope,
visual binding, and accepted-review lineage.}
\label{tab:corruption_stress}
\tablebodyfont
\setlength{\tabcolsep}{3.5pt}
\rowcolors{2}{auditstripe}{white}
\begin{tabularx}{\textwidth}{>{\raggedright\arraybackslash}p{0.34\textwidth}|rrr|>{\raggedright\arraybackslash}X}
\toprule
\multicolumn{1}{c|}{\cellcolor{ControlBg}\textbf{Reference intervention}} &
\multicolumn{3}{c|}{\cellcolor{DeltaBg}\textbf{Identified cases}} &
\multicolumn{1}{c}{\cellcolor{SearchBg}\textbf{Validated capability}} \\
\cmidrule(lr){1-1}\cmidrule(lr){2-4}\cmidrule(lr){5-5}
\tableheadrow
\textbf{Change applied} & \textbf{V$^\star$} & \textbf{TreeBench} &
\textbf{Pooled} & \textbf{Relation checked} \\
\midrule
Remove the referenced source event
& 159/159 & 349/349 & \bestcell{508/508} & Source-event integrity \\
Use a source ID from another sample
& 159/159 & 349/349 & \bestcell{508/508} & Within-sample source boundary \\
Remove the \textit{GroundedIn} relation
& 159/159 & 349/349 & \bestcell{508/508} & Visual-binding integrity \\
Remove the accepted Review lineage
& 127/127 & 212/212 & \bestcell{339/339} & Accepted-review lineage \\
\bottomrule
\end{tabularx}
\normalsize
\end{table}

\FloatBarrier

The two tables evaluate complementary sides of structural reliability.
Table~\ref{tab:integrity_audit} shows that all six invariants remain intact
through prefix replay across grounding, review lineage, typed relations,
occurrence identity, and sample scope. Table~\ref{tab:corruption_stress} then
changes one recorded reference at a time, and the structural checks detect every
applicable source, scope, grounding, and lineage change. Together, these results
show that compiled memory keeps its relationships valid and its source and
review links intact throughout online updates and all later role-specific reads
across both evaluated benchmarks.

\appendixsection{Model Allocation and Computational Cost}
\label{app:runtime_profile}
\label{app:memoryagent_audit}

\appendixsubsection{Memory-Call-Controlled Comparison}

We compare memory organizations under a shared online-update budget on the full
V$^\star$ evaluation set. Generic Reflection, Delta Summary, Rolling Summary,
A-MEM, AMA-Agent, and Mem0-Graph each make exactly two memory-model calls before
the final decision. \method keeps its native event-driven schedule and averages
2.01 calls per question. All runs use the same questions, backbone, task agents,
step budget, and decoding settings. The V$^\star$ runtimes in Table~\ref{tab:implementation_profile} and Tables~\ref{tab:audit_latency}--\ref{tab:role_latency} come from separate runs of the same frozen configuration.

\begin{table}[!htbp]
\centering
\caption{Memory-call-controlled comparison on V$^\star$. Memory-module and end-to-end latency are reported as median/P90 seconds per question, and memory output tokens count only responses produced by the online memory module during online memory updates.}
\label{tab:implementation_profile}
\tablebodyfont
\setlength{\tabcolsep}{2.1pt}
\renewcommand{\arraystretch}{1.04}
\begin{adjustbox}{max width=\textwidth}
\rowcolors{2}{auditstripe}{white}
\begin{tabular}{ll|r|rrrr}
\toprule
\multicolumn{2}{c|}{\cellcolor{ControlBg}\textbf{Comparison}} &
\multicolumn{1}{c|}{\cellcolor{DeltaBg}\textbf{Quality}} &
\multicolumn{4}{c}{\cellcolor{ScienceBg}\textbf{Memory-controlled profile}} \\
\cmidrule(lr){1-2}\cmidrule(lr){3-3}\cmidrule(lr){4-7}
\tableheadrow
\textbf{Group} & \textbf{Method} & \textbf{Acc.} & \textbf{Memory calls/q} &
\textbf{Memory output tok/q} & \textbf{Memory s/q} & \textbf{E2E s/q} \\
\midrule
Generic & Generic Reflection & 86.91 & 2.00 & 119 & 5.63 / 9.92 & 29.47 / 44.16 \\
Generic & Delta Summary & 86.39 & 2.00 & 119 & 5.80 / 10.40 & 28.71 / 42.31 \\
Online & Rolling Summary & 86.39 & 2.00 & 169 & 8.17 / 15.21 & 28.86 / 49.39 \\
Modern & A-MEM & 86.91 & 2.00 & 686 & 25.44 / 46.43 & 41.69 / 78.62 \\
Modern & AMA-Agent & 86.91 & 2.00 & 564 & 19.90 / 37.01 & 37.35 / 62.37 \\
Modern & Mem0-Graph & 87.43 & 2.00 & 885 & 32.86 / 66.51 & 49.26 / 97.39 \\
\tablebestrow
Ours & \textbf{ESTA-Mem} & \bestcell{90.05} & 2.01 & \bestcell{49} &
\bestcell{5.79 / 7.39} & \bestcell{22.60 / 35.31} \\
\bottomrule
\end{tabular}
\end{adjustbox}
\normalsize
\end{table}

Table~\ref{tab:implementation_profile} shows that ESTA-Mem achieves 90.05\% accuracy under the approximately matched memory-call budget, exceeding the next-best method, Mem0-Graph, by 2.62 percentage points.
Its memory module produces 49 output tokens per question and has a P90 latency of 7.39 seconds. 
End-to-end median and P90 runtimes are 22.60 and 35.31 seconds, respectively, representing reductions of 21.28\% and 16.54\% over Delta Summary, the fastest competing method on both measures. 
ESTA-Mem thus combines the highest accuracy with the lowest end-to-end latency in this comparison.

\appendixsubsection{Using a Smaller MemoryAgent}
\label{app:lightweight_memoryagent}

We test whether online memory maintenance needs the same capacity as the
task-facing roles. On TreeBench, we change only the MemoryAgent from
Qwen3-VL-8B to Qwen3-VL-4B. The task agents, prompts, image settings, decoding,
final-answer pipeline, and $T=8$ budget remain fixed. Table~\ref{tab:treebench_lightweight_memoryagent}
compares the two settings, with gains measured against the all-8B Multi-Agent
Baseline.

\begin{table}[!htbp]
\centering
\caption{TreeBench accuracy and runtime with an 8B or 4B MemoryAgent. The
lightweight auditor preserves task accuracy while reducing median and tail
latency and capacity-weighted model calls.}
\label{tab:treebench_lightweight_memoryagent}
\tablebodyfont
\setlength{\tabcolsep}{2.5pt}
\renewcommand{\arraystretch}{1.04}
\begin{adjustbox}{max width=\textwidth}
\rowcolors{2}{auditstripe}{white}
\begin{tabular}{l|rr|rrrr}
\toprule
\multicolumn{1}{c|}{\cellcolor{ControlBg}\textbf{Configuration}} &
\multicolumn{2}{c|}{\cellcolor{DeltaBg}\textbf{Quality}} &
\multicolumn{4}{c}{\cellcolor{ScienceBg}\textbf{Runtime profile}} \\
\cmidrule(lr){1-1}\cmidrule(lr){2-3}\cmidrule(lr){4-7}
\tableheadrow
\textbf{Method} & \textbf{Acc.} & \textbf{Gain vs. baseline} &
\textbf{Median/P90 s/q} & \textbf{VLM calls/q} & \textbf{Input tok/q} &
\textbf{B-param calls/q} \\
\midrule
ESTA-Mem, MemoryAgent-8B & \bestcell{55.31} & \bestcell{+4.20} & 82.71 / 186.98
& 16.61 & 146,201 & 132.88 \\
\tablebestrow
ESTA-Mem, MemoryAgent-4B & \bestcell{55.31} & \bestcell{+4.20}
& \bestcell{73.30 / 149.17} & 16.40 & 142,930 & \bestcell{120.17} \\
\bottomrule
\end{tabular}
\end{adjustbox}
\normalsize
\end{table}

Both MemoryAgent sizes reach 55.31\% accuracy and improve the matched baseline
by 4.20 points. With the 4B auditor, median latency falls from 82.71 to 73.30
seconds, P90 latency falls from 186.98 to 149.17 seconds, and parameter-weighted
calls fall from 132.88B to 120.17B per question. B-param calls are obtained by
summing model sizes across all invocations. The maintained accuracy and lower
runtime show that local memory auditing can use a compact backbone, leaving
task-facing capacity for visual reasoning and final decisions throughout the
complete task trajectory.

\appendixsubsection{Role-Wise Model Allocation}
\label{app:heterogeneous_capacity}

Table~\ref{tab:heterogeneous_capacity} studies how model capacity can be
distributed across the responsibilities of the multi-agent system. We evaluate
51 complete configurations on the full V$^\star$ test set using the same A6000
setup and frozen control protocol. Four uniform allocations establish the
global scaling trend, 27 single-role substitutions isolate each responsibility,
and 20 heterogeneous allocations test coordinated choices across several roles
while changing only the backbone assigned to each role.

\begingroup
\fontsize{7.2pt}{8.6pt}\selectfont
\setlength{\LTcapwidth}{\textwidth}
\makeatletter
\let\capacityLTcaption\LT@makecaption
\long\def\LT@makecaption#1#2#3{%
  \capacityLTcaption{#1}{\normalsize #2}{\normalsize #3}}
\makeatother
\setlength{\tabcolsep}{1.5pt}
\setlength{\LTpre}{7pt}
\setlength{\LTpost}{0pt}
\renewcommand{\arraystretch}{1.06}
\begin{longtable}{l|*{9}{c}|rrr}
\caption{Role-wise backbone allocation on V$^\star$ under one frozen control
protocol, covering uniform, single-role, and heterogeneous configurations
across all nine agent responsibilities.}
\label{tab:heterogeneous_capacity}\\
\toprule
\multicolumn{1}{c|}{\cellcolor{ControlBg}\textbf{Configuration}} &
\multicolumn{9}{c|}{\cellcolor{SearchBg}\textbf{Role-wise backbone allocation}} &
\multicolumn{3}{c}{\cellcolor{DeltaBg}\textbf{Outcome}} \\
\cmidrule(lr){1-1}\cmidrule(lr){2-10}\cmidrule(lr){11-13}
\tableheadrow
Configuration & Mgr. & Plan. & Exec. & Tools & Reas. & Refl.
& \shortstack{Memory\\Agent} & Verifier & Answerer
& \shortstack{Correct\\count} & \shortstack{Accuracy\\(\%)}
& \shortstack{Change vs.\\uniform 8B} \\
\midrule
\endfirsthead
\multicolumn{13}{c}{\normalsize\tablename\ \thetable\ (continued)}\\[3pt]
\toprule
\multicolumn{1}{c|}{\cellcolor{ControlBg}\textbf{Configuration}} &
\multicolumn{9}{c|}{\cellcolor{SearchBg}\textbf{Role-wise backbone allocation}} &
\multicolumn{3}{c}{\cellcolor{DeltaBg}\textbf{Outcome}} \\
\cmidrule(lr){1-1}\cmidrule(lr){2-10}\cmidrule(lr){11-13}
\tableheadrow
Configuration & Mgr. & Plan. & Exec. & Tools & Reas. & Refl.
& \shortstack{Memory\\Agent} & Verifier & Answerer
& \shortstack{Correct\\count} & \shortstack{Accuracy\\(\%)}
& \shortstack{Change vs.\\uniform 8B} \\
\midrule
\endhead
\midrule
\multicolumn{13}{r}{Continued on next page}\\
\endfoot
\bottomrule
\endlastfoot

\rowcolor{auditgray}
\multicolumn{13}{l}{\emph{Uniform model scaling (4 configurations)}}\\
Uniform 2B & 2B & 2B & 2B & 2B & 2B & 2B & 2B & 2B & 2B
& 134/191 & 70.16 & $-19.90$ \\
Uniform 4B & 4B & 4B & 4B & 4B & 4B & 4B & 4B & 4B & 4B
& 158/191 & 82.72 & $-7.33$ \\
\tablebestrow
Uniform 8B (reference) & 8B & 8B & 8B & 8B & 8B & 8B & 8B & 8B & 8B
& 172/191 & 90.05 & 0.00 \\
Uniform 32B & 32B & 32B & 32B & 32B & 32B & 32B & 32B & 32B & 32B
& 164/191 & 85.86 & $-4.19$ \\

\midrule
\rowcolor{auditgray}
\multicolumn{13}{l}{\emph{Single-role substitutions, with all unlisted roles kept at 8B (27 configurations)}}\\
Manager 2B & 2B & 8B & 8B & 8B & 8B & 8B & 8B & 8B & 8B
& 169/191 & 88.48 & $-1.57$ \\
Manager 4B & 4B & 8B & 8B & 8B & 8B & 8B & 8B & 8B & 8B
& 173/191 & \bestcell{90.58} & \bestcell{$+0.52$} \\
Manager 32B & 32B & 8B & 8B & 8B & 8B & 8B & 8B & 8B & 8B
& 172/191 & 90.05 & 0.00 \\
Planner 2B & 8B & 2B & 8B & 8B & 8B & 8B & 8B & 8B & 8B
& 158/191 & 82.72 & $-7.33$ \\
Planner 4B & 8B & 4B & 8B & 8B & 8B & 8B & 8B & 8B & 8B
& 169/191 & 88.48 & $-1.57$ \\
Planner 32B & 8B & 32B & 8B & 8B & 8B & 8B & 8B & 8B & 8B
& 167/191 & 87.43 & $-2.62$ \\
Executor 2B & 8B & 8B & 2B & 8B & 8B & 8B & 8B & 8B & 8B
& 148/191 & 77.49 & $-12.57$ \\
Executor 4B & 8B & 8B & 4B & 8B & 8B & 8B & 8B & 8B & 8B
& 169/191 & 88.48 & $-1.57$ \\
Executor 32B & 8B & 8B & 32B & 8B & 8B & 8B & 8B & 8B & 8B
& 168/191 & 87.96 & $-2.09$ \\
Tools 2B & 8B & 8B & 8B & 2B & 8B & 8B & 8B & 8B & 8B
& 159/191 & 83.25 & $-6.81$ \\
Tools 4B & 8B & 8B & 8B & 4B & 8B & 8B & 8B & 8B & 8B
& 165/191 & 86.39 & $-3.66$ \\
Tools 32B & 8B & 8B & 8B & 32B & 8B & 8B & 8B & 8B & 8B
& 163/191 & 85.34 & $-4.71$ \\
Reasoner 2B & 8B & 8B & 8B & 8B & 2B & 8B & 8B & 8B & 8B
& 168/191 & 87.96 & $-2.09$ \\
Reasoner 4B & 8B & 8B & 8B & 8B & 4B & 8B & 8B & 8B & 8B
& 168/191 & 87.96 & $-2.09$ \\
Reasoner 32B & 8B & 8B & 8B & 8B & 32B & 8B & 8B & 8B & 8B
& 170/191 & 89.01 & $-1.05$ \\
Reflection 2B & 8B & 8B & 8B & 8B & 8B & 2B & 8B & 8B & 8B
& 171/191 & 89.53 & $-0.52$ \\
Reflection 4B & 8B & 8B & 8B & 8B & 8B & 4B & 8B & 8B & 8B
& 169/191 & 88.48 & $-1.57$ \\
Reflection 32B & 8B & 8B & 8B & 8B & 8B & 32B & 8B & 8B & 8B
& 170/191 & 89.01 & $-1.05$ \\
MemoryAgent 2B & 8B & 8B & 8B & 8B & 8B & 8B & 2B & 8B & 8B
& 171/191 & 89.53 & $-0.52$ \\
MemoryAgent 4B & 8B & 8B & 8B & 8B & 8B & 8B & 4B & 8B & 8B
& 172/191 & 90.05 & 0.00 \\
MemoryAgent 32B & 8B & 8B & 8B & 8B & 8B & 8B & 32B & 8B & 8B
& 170/191 & 89.01 & $-1.05$ \\
Verifier 2B & 8B & 8B & 8B & 8B & 8B & 8B & 8B & 2B & 8B
& 170/191 & 89.01 & $-1.05$ \\
Verifier 4B & 8B & 8B & 8B & 8B & 8B & 8B & 8B & 4B & 8B
& 169/191 & 88.48 & $-1.57$ \\
Verifier 32B & 8B & 8B & 8B & 8B & 8B & 8B & 8B & 32B & 8B
& 174/191 & \bestcell{91.10} & \bestcell{$+1.05$} \\
Answerer 2B & 8B & 8B & 8B & 8B & 8B & 8B & 8B & 8B & 2B
& 167/191 & 87.43 & $-2.62$ \\
Answerer 4B & 8B & 8B & 8B & 8B & 8B & 8B & 8B & 8B & 4B
& 170/191 & 89.01 & $-1.05$ \\
Answerer 32B & 8B & 8B & 8B & 8B & 8B & 8B & 8B & 8B & 32B
& 173/191 & \bestcell{90.58} & \bestcell{$+0.52$} \\

\midrule
\rowcolor{auditgray}
\multicolumn{13}{l}{\emph{Multi-role heterogeneous allocations (20 configurations)}}\\
Heterogeneous 1 & 4B & 8B & 8B & 8B & 8B & 8B & 4B & 8B & 32B
& 174/191 & \bestcell{91.10} & \bestcell{$+1.05$} \\
Heterogeneous 2 & 4B & 8B & 8B & 8B & 8B & 8B & 8B & 8B & 32B
& 174/191 & \bestcell{91.10} & \bestcell{$+1.05$} \\
Heterogeneous 3 & 4B & 8B & 8B & 8B & 8B & 8B & 4B & 32B & 32B
& 174/191 & \bestcell{91.10} & \bestcell{$+1.05$} \\
Heterogeneous 4 & 8B & 8B & 8B & 8B & 8B & 8B & 8B & 32B & 32B
& 174/191 & \bestcell{91.10} & \bestcell{$+1.05$} \\
\tablebestrow
Heterogeneous 5 & 4B & 8B & 8B & 8B & 8B & 8B & 4B & 32B & 8B
& 174/191 & \bestcell{91.10} & \bestcell{$+1.05$} \\
Heterogeneous 6 & 4B & 8B & 8B & 8B & 8B & 8B & 8B & 32B & 8B
& 174/191 & \bestcell{91.10} & \bestcell{$+1.05$} \\
Heterogeneous 7 & 8B & 8B & 8B & 8B & 8B & 8B & 4B & 32B & 8B
& 174/191 & \bestcell{91.10} & \bestcell{$+1.05$} \\
Heterogeneous 8 & 8B & 8B & 8B & 8B & 8B & 8B & 4B & 8B & 32B
& 173/191 & \bestcell{90.58} & \bestcell{$+0.52$} \\
\tablebestrow
Heterogeneous 9 & 4B & 8B & 8B & 8B & 8B & 8B & 4B & 8B & 8B
& 173/191 & \bestcell{90.58} & \bestcell{$+0.52$} \\
Heterogeneous 10 & 4B & 8B & 8B & 8B & 8B & 8B & 2B & 8B & 8B
& 172/191 & 90.05 & 0.00 \\
Heterogeneous 11 & 8B & 8B & 8B & 8B & 8B & 4B & 4B & 4B & 8B
& 171/191 & 89.53 & $-0.52$ \\
Heterogeneous 12 & 8B & 8B & 8B & 8B & 8B & 8B & 4B & 4B & 8B
& 169/191 & 88.48 & $-1.57$ \\
Heterogeneous 13 & 2B & 8B & 8B & 8B & 8B & 8B & 2B & 8B & 8B
& 169/191 & 88.48 & $-1.57$ \\
Heterogeneous 14 & 2B & 8B & 8B & 8B & 8B & 8B & 4B & 8B & 8B
& 169/191 & 88.48 & $-1.57$ \\
Heterogeneous 15 & 8B & 8B & 8B & 8B & 4B & 8B & 8B & 4B & 8B
& 167/191 & 87.43 & $-2.62$ \\
Heterogeneous 16 & 4B & 8B & 4B & 4B & 8B & 4B & 4B & 8B & 8B
& 161/191 & 84.29 & $-5.76$ \\
Heterogeneous 17 & 4B & 4B & 4B & 4B & 4B & 8B & 8B & 8B & 4B
& 158/191 & 82.72 & $-7.33$ \\
Heterogeneous 18 & 4B & 4B & 4B & 4B & 4B & 4B & 2B & 4B & 4B
& 158/191 & 82.72 & $-7.33$ \\
Heterogeneous 19 & 4B & 4B & 4B & 4B & 4B & 4B & 8B & 4B & 4B
& 157/191 & 82.20 & $-7.85$ \\
Heterogeneous 20 & 2B & 8B & 2B & 2B & 8B & 2B & 2B & 8B & 8B
& 148/191 & 77.49 & $-12.57$ \\
\end{longtable}
\endgroup

The allocation results reveal a clear role-specific capacity pattern. The
Planner, Executor, and tool agents benefit from retaining the visual and action
capacity of the 8B backbone. A 4B MemoryAgent preserves the 90.05\% accuracy of
the uniform 8B system, while a 32B Verifier reaches 91.10\%. Several mixed
allocations also reach 91.10\% by combining compact Manager or MemoryAgent roles
with added capacity in the Verifier or Answerer. Model capacity is therefore
most effective when assigned according to role responsibility. In the table,
Mgr., Plan., Exec., Reas., and Refl. abbreviate Manager, Planner, Executor,
Reasoner, and the reflection roles used throughout the study.

\appendixsubsection{MemoryAgent Activity and Role-Level Efficiency}

We characterize the MemoryAgent through three complementary measurements.
Table~\ref{tab:audit_funnel_full} measures invocation scale and transaction
validity, Table~\ref{tab:audit_latency} locates memory maintenance within the
complete episode, and Table~\ref{tab:role_latency} attributes runtime across
agent roles. Together, they connect reliable execution with an actionable
capacity-allocation strategy for the full multi-agent system at evaluation scale.

\begin{table}[H]
\centering
\caption{MemoryAgent invocation and transaction validation.}
\label{tab:audit_funnel_full}
\tablebodyfont
\setlength{\tabcolsep}{7pt}
\begin{adjustbox}{max width=\textwidth}
\rowcolors{2}{auditstripe}{white}
\begin{tabular}{l|rrr}
\toprule
\multicolumn{1}{c|}{\cellcolor{ControlBg}\textbf{Dataset}} &
\multicolumn{3}{c}{\cellcolor{SearchBg}\textbf{Invocation and validation}} \\
\cmidrule(lr){1-1}\cmidrule(lr){2-4}
\tableheadrow
\textbf{Dataset} & \textbf{Calls} & \textbf{Calls/q} & \textbf{Valid/failed} \\
\midrule
V$^\star$ & 384 & 2.01 & 382/2 \\
TreeBench & 1123 & 2.77 & 1049/74 \\
HRBench-4K & 1720 & 2.15 & 1700/20 \\
HRBench-8K & 1763 & 2.20 & 1718/45 \\
XLRS-Bench & 7496 & 2.43 & 7440/56 \\
\midrule
\tablebestrow
All & 12486 & 2.37 & 12289/197 \\
\bottomrule
\end{tabular}%
\end{adjustbox}
\normalsize
\end{table}

Across 12,486 invocations, 12,289 transactions pass validation, yielding a 98.42\% rate. 
Calls remain within 2.01--2.77 per question across all five benchmarks. 
This consistency supplies deterministic replay with reliable typed updates throughout complete multi-agent reasoning trajectories.

Table~\ref{tab:audit_latency} measures MemoryAgent latency at both the call and question levels.
Memory maintenance occupies a consistent 18.43--23.19\% of episode time across the five benchmarks. 
Its bounded and measurable share makes MemoryAgent capacity a direct lever for improving system-level latency.

\begin{table}[H]
\centering
\caption{Episode-level and MemoryAgent runtime across five benchmarks.}
\label{tab:audit_latency}
\tablebodyfont
\setlength{\tabcolsep}{5pt}
\renewcommand{\arraystretch}{1.08}
\rowcolors{2}{auditstripe}{white}
\begin{tabular}{lrrrrr}
\toprule
\tableheadrow
\cellcolor{ControlBg}\textbf{Metric} & \cellcolor{SearchBg}\textbf{V$^\star$} & \cellcolor{SearchBg}\textbf{TreeBench} &
\cellcolor{SearchBg}\textbf{HRBench-4K} & \cellcolor{SearchBg}\textbf{HRBench-8K} & \cellcolor{SearchBg}\textbf{XLRS-Bench} \\
\midrule
\multicolumn{6}{l}{\cellcolor{ScienceBg}\textbf{Per question}} \\
End-to-end mean & 24.77 & 106.04 & 104.80 & 73.28 & 158.62 \\
End-to-end P50 & 22.10 & 82.71 & 102.35 & 60.34 & 125.22 \\
End-to-end P95 & 43.30 & 265.40 & 192.67 & 149.81 & 403.36 \\
Mean model time & 24.20 & 105.35 & 102.34 & 66.35 & 146.49 \\
Mean MemoryAgent calls & 2.01 & 2.77 & 2.15 & 2.20 & 2.43 \\
Mean MemoryAgent time & 5.43 & 21.67 & 24.30 & 14.51 & 29.24 \\
MemoryAgent time share & 21.93\% & 20.43\% & 23.19\% & 19.81\% & 18.43\% \\
\midrule
\multicolumn{6}{l}{\cellcolor{AgenticBg}\textbf{Per MemoryAgent call}} \\
Mean & 2.70 & 7.81 & 11.30 & 6.59 & 12.01 \\
P50 & 2.07 & 7.50 & 12.40 & 5.54 & 12.92 \\
P95 & 4.97 & 14.65 & 17.78 & 12.74 & 18.85 \\
\midrule
\multicolumn{6}{l}{\cellcolor{ScienceBg}\textbf{Cumulative time (hours)}} \\
End-to-end & 1.31 & 11.93 & 23.29 & 16.29 & 135.71 \\
MemoryAgent & 0.29 & 2.44 & 5.40 & 3.23 & 25.02 \\
\bottomrule
\end{tabular}
\normalsize
\end{table}

Table~\ref{tab:role_latency} attributes runtime to each agent role. MemoryAgent
has the largest accumulated role time on V$^\star$ and the two HRBench
settings, while Planner time is largest on TreeBench and XLRS-Bench. This
profile directly guides model allocation. Table~\ref{tab:treebench_lightweight_memoryagent}
shows that replacing only the MemoryAgent with a 4B model preserves the
55.31\% TreeBench accuracy of the all-8B system and lowers both median and tail
latency, while the Planner, Executor, Verifier, and Answerer retain their full
task-facing capacity.

\begin{table}[H]
\centering
\caption{Mean per-question latency by agent role across five benchmarks (seconds).}
\label{tab:role_latency}
\tablebodyfont
\setlength{\tabcolsep}{6pt}
\renewcommand{\arraystretch}{1.08}
\rowcolors{2}{auditstripe}{white}
\begin{tabular}{lrrrrr}
\toprule
\tableheadrow
\cellcolor{ControlBg}\textbf{Role} & \cellcolor{ScienceBg}\textbf{V$^\star$} & \cellcolor{ScienceBg}\textbf{TreeBench} &
\cellcolor{ScienceBg}\textbf{HRBench-4K} & \cellcolor{ScienceBg}\textbf{HRBench-8K} & \cellcolor{ScienceBg}\textbf{XLRS-Bench} \\
\midrule
Manager & 0.27 & 0.61 & 0.31 & 0.25 & 0.55 \\
Planner & 3.88 & 23.63 & 21.70 & 12.16 & 33.21 \\
Executor & 2.50 & 5.26 & 2.43 & 2.07 & 3.98 \\
Tool & 4.23 & 14.11 & 14.98 & 12.48 & 19.31 \\
Answerer & 2.47 & 13.94 & 15.92 & 9.57 & 19.14 \\
Verifier & 4.28 & 18.81 & 17.30 & 10.82 & 27.14 \\
\cellcolor{AgenticBg}\textbf{MemoryAgent} & \textbf{5.43} & \textbf{21.67} & \textbf{24.30} & \textbf{14.51} & \textbf{29.24} \\
Reflector & 0.90 & 2.40 & 1.97 & 2.38 & 4.74 \\
Reasoner & 0.24 & 4.92 & 3.43 & 2.11 & 9.19 \\
\bottomrule
\end{tabular}
\normalsize
\end{table}

\appendixsection{Compact Delivery and Recoverable Memory Relations}
\label{app:faithfulness_efficiency}
Compiled memory should remain concise for each receiving role while preserving
the relations used by later decisions. We evaluate these properties in
sequence. Table~\ref{tab:memory_compactness} measures compact delivery and state
folding, while Table~\ref{tab:faithfulness} connects the resulting terminal
signals to answer quality.

\FloatBarrier
Table~\ref{tab:memory_compactness} shows how compilation concentrates the event log before delivery. 
Token statistics use 486 trajectories with saved memory views for answer generation, comprising 160 V$^\star$ and 326 TreeBench examples.
Across both benchmarks, role-conditioned views retain
7.12\% of the full compiled text, while deterministic folding consolidates
43.71\% of repeated state occurrences. Projection selects the information
needed by the receiving role, and state folding merges recurring configurations
inside the compiled memory. Together, they keep role inputs compact while
retaining event addresses and typed relations for deterministic replay.

\begin{table}[!htbp]
\centering
\caption{Compact role delivery and deterministic state folding.}
\label{tab:memory_compactness}
\tablebodyfont
\setlength{\tabcolsep}{5pt}
\rowcolors{2}{auditstripe}{white}
\begin{tabular}{l|rrr|rrr}
\toprule
\multicolumn{1}{c|}{\cellcolor{ControlBg}\textbf{Dataset}} &
\multicolumn{3}{c|}{\cellcolor{SearchBg}\textbf{Delivered text}} &
\multicolumn{3}{c}{\cellcolor{AgenticBg}\textbf{Folded state}} \\
\cmidrule(lr){1-1}\cmidrule(lr){2-4}\cmidrule(lr){5-7}
\tableheadrow
\textbf{Dataset} & \textbf{Full tokens} & \textbf{View tokens} &
\textbf{Reduction} & \textbf{States before} & \textbf{States after} &
\textbf{Reduction} \\
\midrule
V$^\star$ & 6,226.0 & 372.6 & \bestcell{94.02\%}
& 772 & 485 & \bestcell{37.18\%} \\
TreeBench & 8,237.0 & 621.0 & \bestcell{92.46\%}
& 1,914 & 1,027 & \bestcell{46.34\%} \\
\tablebestrow
\textbf{Overall} & \textbf{7,575.0} & \textbf{539.2} & \bestcell{92.88\%}
& \textbf{2,686} & \textbf{1,512} & \bestcell{43.71\%} \\
\bottomrule
\end{tabular}
\normalsize
\end{table}

\FloatBarrier
Table~\ref{tab:faithfulness} connects the compact terminal state to answer
quality. An explicit support link, an accepted observation, and a verified ledger candidate each mark higher conditional accuracy on both benchmarks. Their
pooled gaps reach 14.88, 11.00, and 15.75 points, respectively, with significant
Fisher tests. The same direction within each dataset shows that the compiled
signals remain informative across distinct visual reasoning settings with different search,
comparison, and information-integration demands.

\begin{table}[!htbp]
\centering
\caption{Terminal memory signals and conditional accuracy.}
\label{tab:faithfulness}
\tablebodyfont
\setlength{\tabcolsep}{4pt}
\renewcommand{\arraystretch}{1.08}
\begin{tabular}{P{0.23\textwidth}ll|rrr|r}
\toprule
\multicolumn{3}{c|}{\cellcolor{ControlBg}\textbf{Terminal signal}} &
\multicolumn{3}{c|}{\cellcolor{DeltaBg}\textbf{Conditional accuracy}} &
\multicolumn{1}{c}{\cellcolor{ScienceBg}\textbf{Test}} \\
\cmidrule(lr){1-3}\cmidrule(lr){4-6}\cmidrule(lr){7-7}
\tableheadrow
\textbf{Signal} & \textbf{Dataset} & \textbf{$n_+/n_-$} & \textbf{Present} &
\textbf{Absent} & \textbf{Gap} & \textbf{Fisher $p$} \\
\midrule
\multirow{3}{*}{Explicit support link}
& V$^\star$ & 127/64 & 98.43 & 73.44 & \bestcell{+24.99} & -- \\
& TreeBench & 212/193 & 57.55 & 52.85 & \bestcell{+4.70} & -- \\
\tablebestrow
& Pooled & 339/257 & 72.86 & 57.98 & \bestcell{+14.88} & $1.63{\times}10^{-4}$ \\
\midrule
\multirow{3}{*}{Accepted observation}
& V$^\star$ & 130/61 & 98.46 & 72.13 & \bestcell{+26.33} & -- \\
& TreeBench & 238/167 & 55.46 & 55.09 & \bestcell{+0.37} & -- \\
\tablebestrow
& Pooled & 368/228 & 70.65 & 59.65 & \bestcell{+11.00} & $7.33{\times}10^{-3}$ \\
\midrule
\multirow{3}{*}{Verified ledger candidate}
& V$^\star$ & 154/37 & 92.86 & 78.38 & \bestcell{+14.48} & -- \\
& TreeBench & 265/140 & 58.49 & 49.29 & \bestcell{+9.20} & -- \\
\tablebestrow
& Pooled & 419/177 & 71.12 & 55.37 & \bestcell{+15.75} & $2.94{\times}10^{-4}$ \\
\bottomrule
\end{tabular}
\normalsize
\end{table}

\appendixsubsection{Source-State Binding Recovery}

We select 162 completed trajectories whose final Planner memory view contains an observation. A fixed Qwen3-VL-8B reader identifies the observation's visual source and current review state. Joint recovery requires both to match the saved record. The intact typed condition recovers 161 of the 162 pairs, yielding 99.38\% joint recovery.

We examine three perturbations of the saved memory: permuting visual sources, permuting review states, and removing the added memory packet.
The permutations preserve the marginal source and state distributions, while packet removal retains the original history. 
Input token counts are matched across conditions. 
Table~\ref{tab:terminal_binding_stress} compares each perturbation with intact memory to assess how source and review bindings support accurate readout.

\begin{table}[!htbp]
\centering
\caption{Joint recovery under controlled source-state perturbations.}
\label{tab:terminal_binding_stress}
\tablebodyfont
\setlength{\tabcolsep}{8pt}
\rowcolors{2}{auditstripe}{white}
\begin{tabular}{l|rrr}
\toprule
\multicolumn{1}{c|}{\cellcolor{ControlBg}\textbf{Intervention}} &
\multicolumn{3}{c}{\cellcolor{AgenticBg}\textbf{Paired binding response}} \\
\cmidrule(lr){1-1}\cmidrule(lr){2-4}
\tableheadrow
\textbf{Intervention} & \textbf{Joint change} & \textbf{95\% CI} &
\textbf{McNemar $p$} \\
\midrule
Source permuted & \softloss{$62.35$ pp} & $[-69.75,-54.94]$ & $7.89{\times}10^{-31}$ \\
State permuted & \softloss{$53.09$ pp} & $[-60.49,-45.68]$ & $2.58{\times}10^{-26}$ \\
Audit packet discarded & \softloss{$64.81$ pp} & $[-72.22,-57.41]$ & $4.93{\times}10^{-32}$ \\
\bottomrule
\end{tabular}
\normalsize
\end{table}

\Needspace{4\baselineskip}
Recovery decreases when source or review-state bindings are permuted, and when the added memory packet is removed (Table~\ref{tab:terminal_binding_stress}). 
Preserving these bindings helps the reader identify an observation's visual source and current review state.

\appendixsection{Memory Growth and Observation Identity}
\label{app:structure_behavior}
This section examines how the compiled representation responds to task demand
and how event addresses preserve observation identity when different records
share the same text. Together, the two analyses connect memory growth with the
work performed during reasoning and show how repeated content remains traceable
throughout the multi-agent reasoning process and downstream role use.

\begin{table}[!htbp]
\centering
\caption{Structure growth across benchmark-native task families. Changes compare relation with attribute questions on V$^\star$ and reasoning with perception questions on TreeBench.}
\label{tab:structure_demand}
\tablebodyfont
\setlength{\tabcolsep}{2pt}
\rowcolors{2}{auditstripe}{white}
\begin{tabular}{l|rr|rr|P{0.42\textwidth}}
\toprule
\multicolumn{1}{c|}{\cellcolor{ControlBg}\textbf{Quantity}} &
\multicolumn{2}{c|}{\cellcolor{SearchBg}\textbf{V$^\star$}} &
\multicolumn{2}{c|}{\cellcolor{AgenticBg}\textbf{TreeBench}} &
\multicolumn{1}{c}{\cellcolor{ScienceBg}\textbf{Interpretation}} \\
\cmidrule(lr){1-1}\cmidrule(lr){2-3}\cmidrule(lr){4-5}\cmidrule(lr){6-6}
\tableheadrow
\textbf{Quantity} & \textbf{Change} & \textbf{$p$} & \textbf{Change} &
\textbf{$p$} & \textbf{Interpretation} \\
\midrule
Immutable events & \bestcell{+30.54\%} & $<10^{-4}$ & \bestcell{+45.56\%} & $<10^{-4}$ & More execution and review events \\
Graph nodes & \bestcell{+28.57\%} & $<10^{-4}$ & \bestcell{+34.58\%} & $<10^{-4}$ & More assets, observations, reviews, and candidates \\
Typed edges & \bestcell{+46.56\%} & $<10^{-4}$ & \bestcell{+48.39\%} & $<10^{-4}$ & Greater dependency and provenance demand \\
Visual assets & \bestcell{+53.30\%} & $<10^{-4}$ & \bestcell{+63.28\%} & $<10^{-4}$ & More visual acquisition on complex tasks \\
Observation nodes & \bestcell{+32.18\%} & $<10^{-4}$ & \bestcell{+53.32\%} & $<10^{-4}$ & Observation volume follows task demand \\
Folded states & \bestcell{+11.72\%} & .0113 & \bestcell{+22.38\%} & $<10^{-4}$ & States summarize repeated progress across steps \\
\bottomrule
\end{tabular}
\normalsize
\end{table}

Table~\ref{tab:structure_demand} compares benchmark-native task families using
the saved trajectories: relation versus attribute questions on V$^\star$, and
reasoning versus perception questions on TreeBench. Relative changes are
computed from the group means, with $p$ values from 10,000 two-sided permutation
tests. Both comparisons produce more events, graph nodes, typed relations,
visual assets, observations, and folded states for the task family requiring
richer relational processing. Visual assets and typed relations grow most,
while folded states grow more gradually as replay consolidates repeated progress
into a compact sequence of distinct reasoning configurations for later role use.

\begin{table}[!htbp]
\centering
\caption{Observation identity under repeated content. Event addresses keep observation records distinct, including extra occurrences beyond the first record in each shared-content group.}
\label{tab:occurrence_identity}
\tablebodyfont
\setlength{\tabcolsep}{4pt}
\rowcolors{2}{auditstripe}{white}
\begin{tabular}{l|rrrr|rr}
\toprule
\multicolumn{1}{c|}{\cellcolor{ControlBg}\textbf{Dataset}} &
\multicolumn{4}{c|}{\cellcolor{SearchBg}\textbf{Occurrence audit}} &
\multicolumn{2}{c}{\cellcolor{DeltaBg}\textbf{Identity result}} \\
\cmidrule(lr){1-1}\cmidrule(lr){2-5}\cmidrule(lr){6-7}
\tableheadrow
\textbf{Dataset} & \textbf{Traces} & \shortstack{\textbf{Observation}\\\textbf{occurrences}} &
\shortstack{\textbf{Ambiguous}\\\textbf{content groups}} &
\shortstack{\textbf{Extra shared}\\\textbf{occurrences}} &
\shortstack{\textbf{Identity}\\\textbf{unique}} &
\shortstack{\textbf{Extra shared}\\\textbf{rate}} \\
\midrule
V$^\star$ & 191 & 163 & 1 & 1 & \bestcell{163/163} & 0.61\% \\
TreeBench & 405 & 447 & 6 & 7 & \bestcell{447/447} & 1.57\% \\
\tablebestrow
Pooled & 596 & 610 & 7 & 8 & \bestcell{610/610} & 1.31\% \\
\bottomrule
\end{tabular}
\normalsize
\end{table}

We next identify observations whose normalized text is shared by more than one
occurrence. Table~\ref{tab:occurrence_identity} identifies seven shared-content groups containing 15 observations, including eight occurrences beyond the first in each group. Event addresses keep all 610 observations distinct.
The repeated strings refer to different targets, argument subjects, or terminal
states, so their surrounding task and source relations remain distinct even when
the surface text matches. Occurrence-level addressing therefore lets the
compiler reuse observation content while preserving where each record came from,
which task referent it describes, and where it belongs in the reasoning process.
These identities remain available for later role-specific retrieval and review.

\clearpage
\appendixsection{End-to-End Cases}
\label{app:qualitative}

We present ten same-ID repairs as the original task input, full-history replay,
and source-resolved ESTA-Mem replay.

\newcommand{\caseprompt}[5]{%
\begin{exampleprompt}{Example}
\centering
\includegraphics[width=.62\linewidth,height=.14\textheight,keepaspectratio]{#2}

\smallskip
\raggedright
\textbf{Question}\quad #3

\medskip
\textbf{Options}\quad #4

\medskip
\textbf{Reference answer}\quad #5
\end{exampleprompt}}

\subsection*{Case 1: Reviewing the visual source before accepting an attribute}
\caseprompt{VStar}{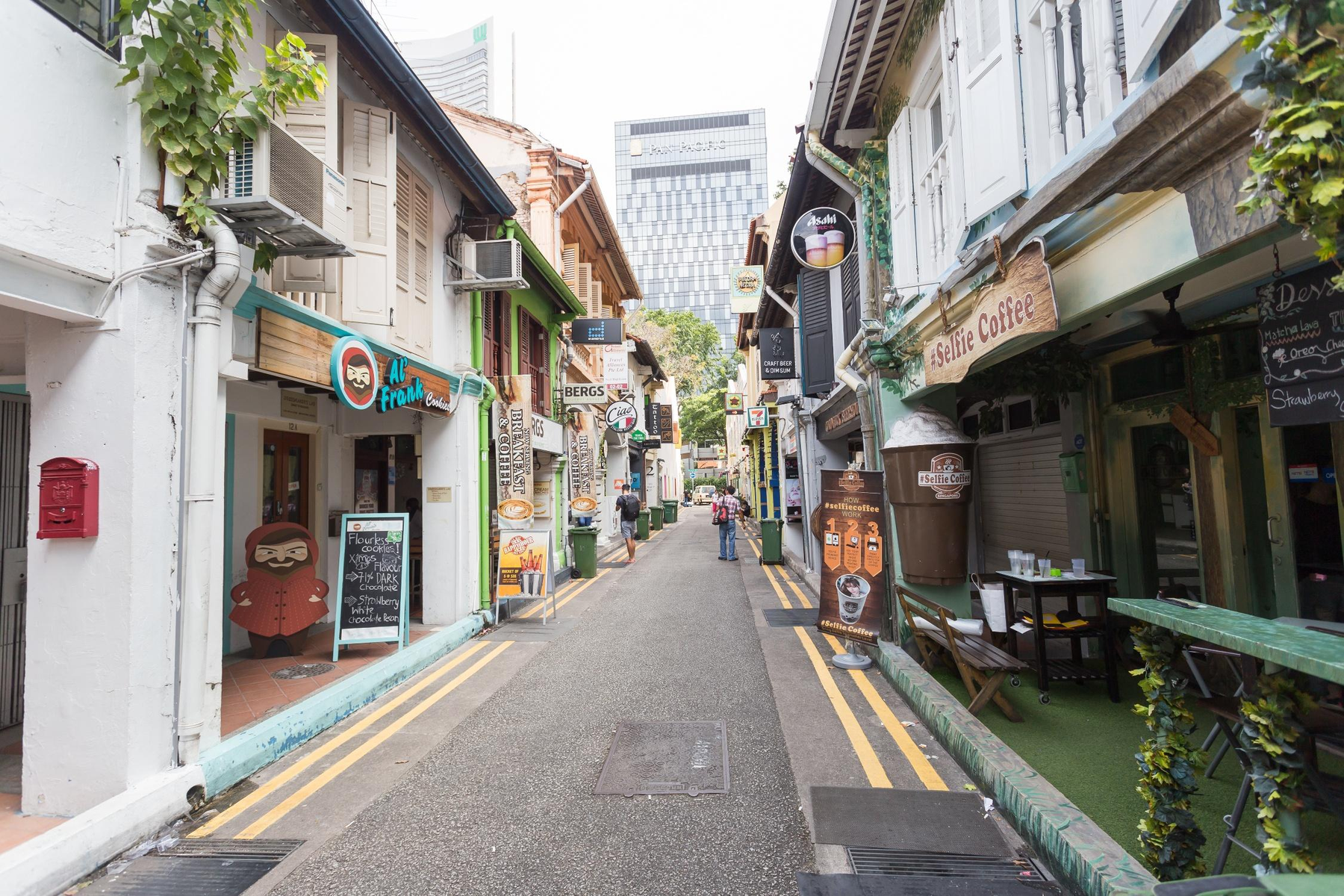}
{What is the color of the straw?}
{A. black \quad B. red \quad C. pink \quad D. white}
{A. black}

\begin{tracebox}{failbg}{failframe}{Full-history replay}
\textbf{Evidence acquisition 1}
\begin{traceitems}
  \item \textbf{Source}\quad A crop localizes the storefront decoration and
  the thin straw.
  \item \textbf{Observation}\quad Green leaves dominate the selected region.
  \item \textbf{Candidate}\quad C. pink.
  \item \textbf{Verification}\quad DISPUTE. The observation mainly describes
  nearby decoration and does not establish the straw color.
\end{traceitems}

\smallskip
\textbf{Candidate review}
\begin{traceitems}
  \item \textbf{Source}\quad The same crop and inspection record remain in
  the running history.
  \item \textbf{Observation}\quad The Verifier reports that the straw itself
  is obscured, so the green region cannot support Candidate C.
  \item \textbf{Candidate}\quad C is resubmitted several times and the raw
  run eventually returns D. white.
\end{traceitems}

\smallskip
\textbf{Terminal context}\quad The raw chronology retains the green-leaf
description, disputed candidate, repeated submissions, and answer mentions in
one sequence without an explicit target--source relation.

\smallskip
\textbf{Model output}\quad
\textcolor{failframe}{\textbf{D. white $\times$}}
\end{tracebox}

\begin{tracebox}{successbg}{successframe}{ESTA-Mem source-resolved replay}
\textbf{Task binding}
\begin{traceitems}
  \item $T_1$ binds the straw and $T_2$ binds its requested color.
  \item Every observation retains its source crop, task target, occurrence ID,
  and audit state.
\end{traceitems}

\smallskip
\textbf{Audited update}
\begin{traceitems}
  \item $E_1$ retains the green-leaf description together with the crop that
  produced it. Candidate C is preserved with state \textit{Disputed}.
  \item The next candidate is written as a separate answer state. The
  Verifier entails A from the available visual context and accepts Candidate A.
\end{traceitems}

\smallskip
\textbf{Compiled terminal view}
\begin{tracecode}{successbg}
State    S1 [crop inspected]\\
Source   P1 -> E1 -> T1,T2\\
Ledger   C [disputed] -> A [verified]
\end{tracecode}

\smallskip
\textbf{Model output}\quad
\textcolor{successframe}{\textbf{A. black $\checkmark$}}
\end{tracebox}

\clearpage
\subsection*{Case 2: Binding both referents in a left--right comparison}
\caseprompt{VStar}{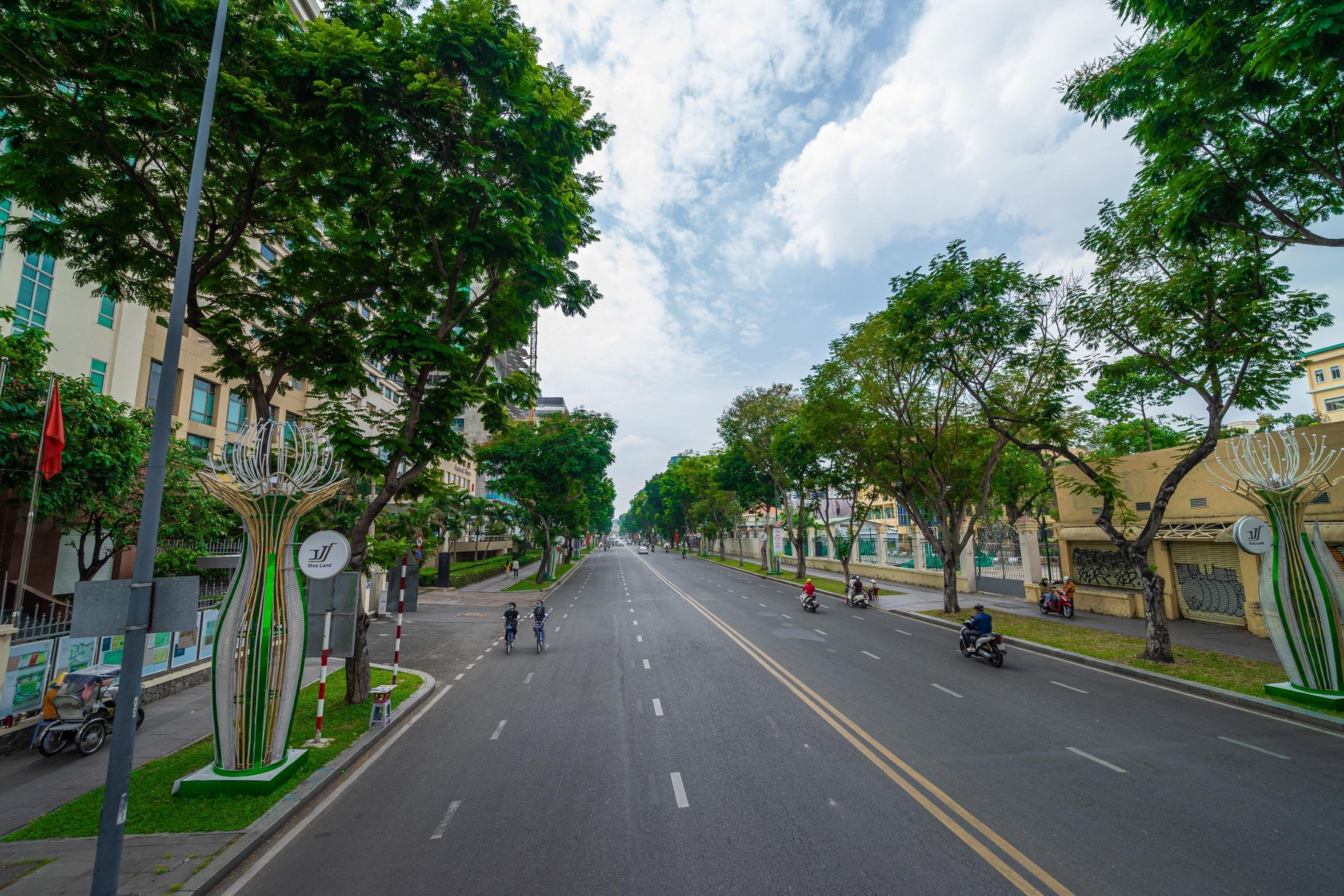}
{Is the red chair on the left or right side of the road?}
{A. left \quad B. right}
{B. right}

\begin{tracebox}{failbg}{failframe}{Full-history replay}
\textbf{Evidence acquisition}
\begin{traceitems}
  \item \textbf{Source}\quad Separate crops localize the red chair and the
  road.
  \item \textbf{Observation}\quad Both visual targets are available, while
  their ordered left--right relation is not recorded explicitly.
  \item \textbf{Candidate}\quad A. left.
  \item \textbf{Verification}\quad The full-history run accepts Candidate A.
\end{traceitems}

\smallskip
\textbf{Relation readout}
\begin{traceitems}
  \item \textbf{Source}\quad The chair and road crops remain two separate
  entries in the chronological context.
  \item \textbf{Observation}\quad No source-bound relation is added before
  the baseline returns its answer.
  \item \textbf{Candidate}\quad A. left remains the terminal candidate.
\end{traceitems}

\smallskip
\textbf{Terminal context}\quad The two visual regions and their left--right
statements appear chronologically, but the target chair and reference road are
not retained as one ordered relation.

\smallskip
\textbf{Model output}\quad
\textcolor{failframe}{\textbf{A. left $\times$}}
\end{tracebox}

\begin{tracebox}{successbg}{successframe}{ESTA-Mem source-resolved replay}
\textbf{Task binding}
\begin{traceitems}
  \item $T_1$ binds the red chair and $T_2$ binds the road used as the reference
  axis.
  \item The requested relation is stored as chair-relative-to-road, preserving
  the order of the two referents.
\end{traceitems}

\smallskip
\textbf{Audited update}
\begin{traceitems}
  \item A reasoning observation states that the red chair is on the right
  sidewalk relative to the road.
  \item $E_1$ is linked to the question, $T_1$, and $T_2$, then admitted.
  Candidate B is recorded under this resolved relation.
\end{traceitems}

\smallskip
\textbf{Compiled terminal view}
\begin{tracecode}{successbg}
State    S1 -> S2\\
Source   Pchair + Proad -> E1 -> T1,T2\\
Ledger   A [unresolved] -> B [supported by E1]
\end{tracecode}

\smallskip
\textbf{Model output}\quad
\textcolor{successframe}{\textbf{B. right $\checkmark$}}
\end{tracebox}

\clearpage
\subsection*{Case 3: Resolving a viewpoint-relative direction}
\caseprompt{TreeBench}{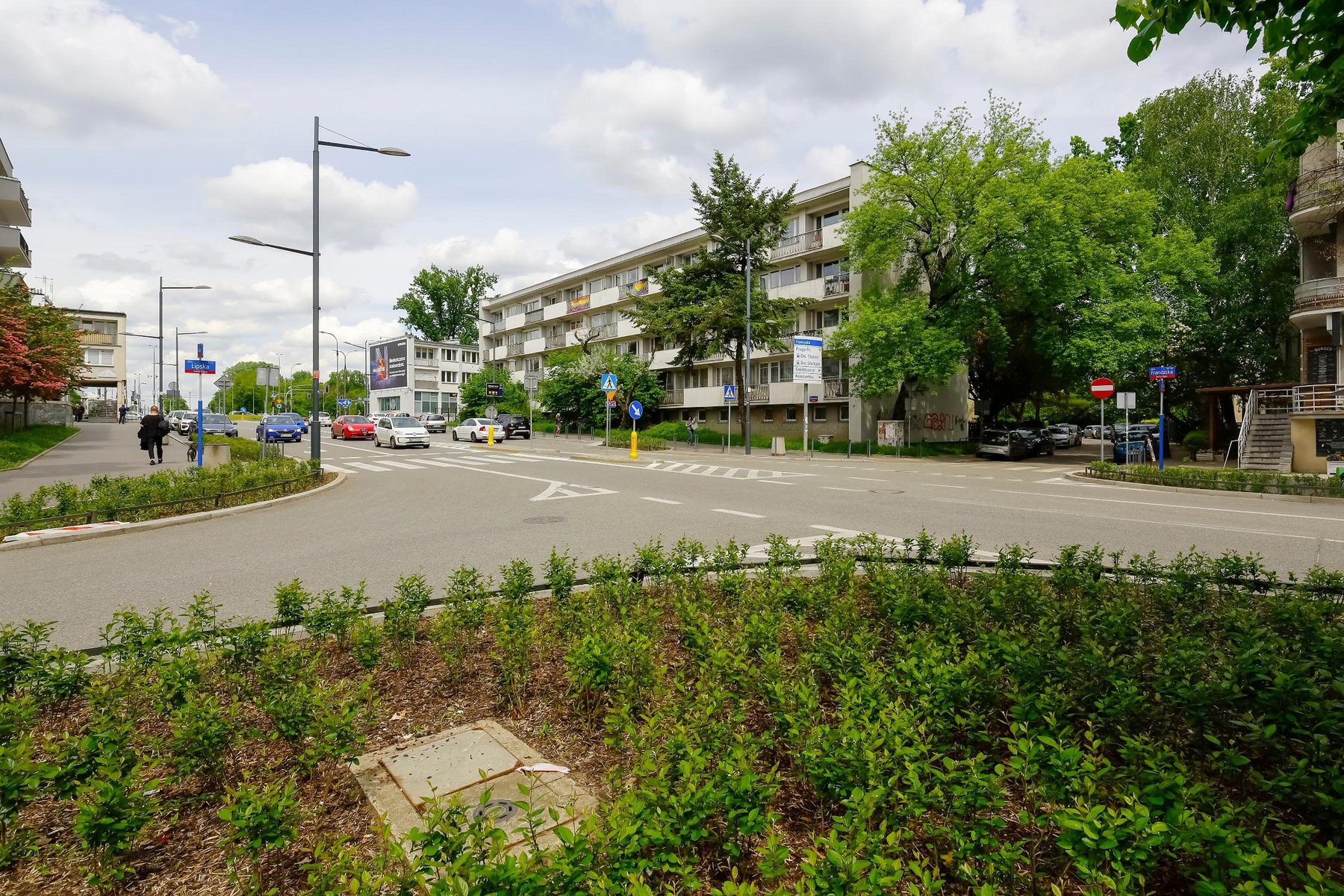}
{From the red car's perspective, where is the man walking a dog?}
{A. front left \quad B. front right \quad C. left rear \quad D. right rear}
{B. front right}

\begin{tracebox}{failbg}{failframe}{Full-history replay}
\textbf{Evidence acquisition 1}
\begin{traceitems}
  \item \textbf{Source}\quad Separate crops localize the red car and the man
  walking the dog.
  \item \textbf{Observation}\quad The perspective tool places the man at the
  car's front right.
  \item \textbf{Candidate}\quad B. front right.
  \item \textbf{Verification}\quad DISPUTE. The review instead interprets the
  man's image-side location as left rear.
\end{traceitems}

\smallskip
\textbf{Repeated search}
\begin{traceitems}
  \item \textbf{Source}\quad The same two object crops are reused by later
  perspective calls.
  \item \textbf{Observation}\quad Repeated calls again return the front-right
  relation, while the earlier review remains in the history.
  \item \textbf{Candidate}\quad The baseline ultimately follows C. left rear.
\end{traceitems}

\smallskip
\textbf{Terminal context}\quad The raw history contains both directional
statements and the later review, while the identities of viewpoint anchor and
target must be reconstructed from nearby text.

\smallskip
\textbf{Model output}\quad
\textcolor{failframe}{\textbf{C. left rear $\times$}}
\end{tracebox}

\begin{tracebox}{successbg}{successframe}{ESTA-Mem source-resolved replay}
\textbf{Task binding}
\begin{traceitems}
  \item $T_1$ binds the red car as viewpoint anchor and $T_2$ binds the man as
  the queried target.
  \item The two occurrence IDs remain fixed across localization, perspective
  calculation, and review.
\end{traceitems}

\smallskip
\textbf{Audited update}
\begin{traceitems}
  \item The front-right tool result is kept with the two source crops and the
  ordered anchor--target binding.
  \item Candidate B is evaluated against that same relation and is accepted by
  the Verifier without another conflicting search branch.
\end{traceitems}

\smallskip
\textbf{Compiled terminal view}
\begin{tracecode}{successbg}
State    S1 [car + man localized]\\
Source   Pcar,Pman -> E1 -> T1,T2\\
Ledger   B [front-right relation] -> B [verified]
\end{tracecode}

\smallskip
\textbf{Model output}\quad
\textcolor{successframe}{\textbf{B. front right $\checkmark$}}
\end{tracebox}

\clearpage
\subsection*{Case 4: Preserving subject identity across a viewpoint transform}
\caseprompt{TreeBench}{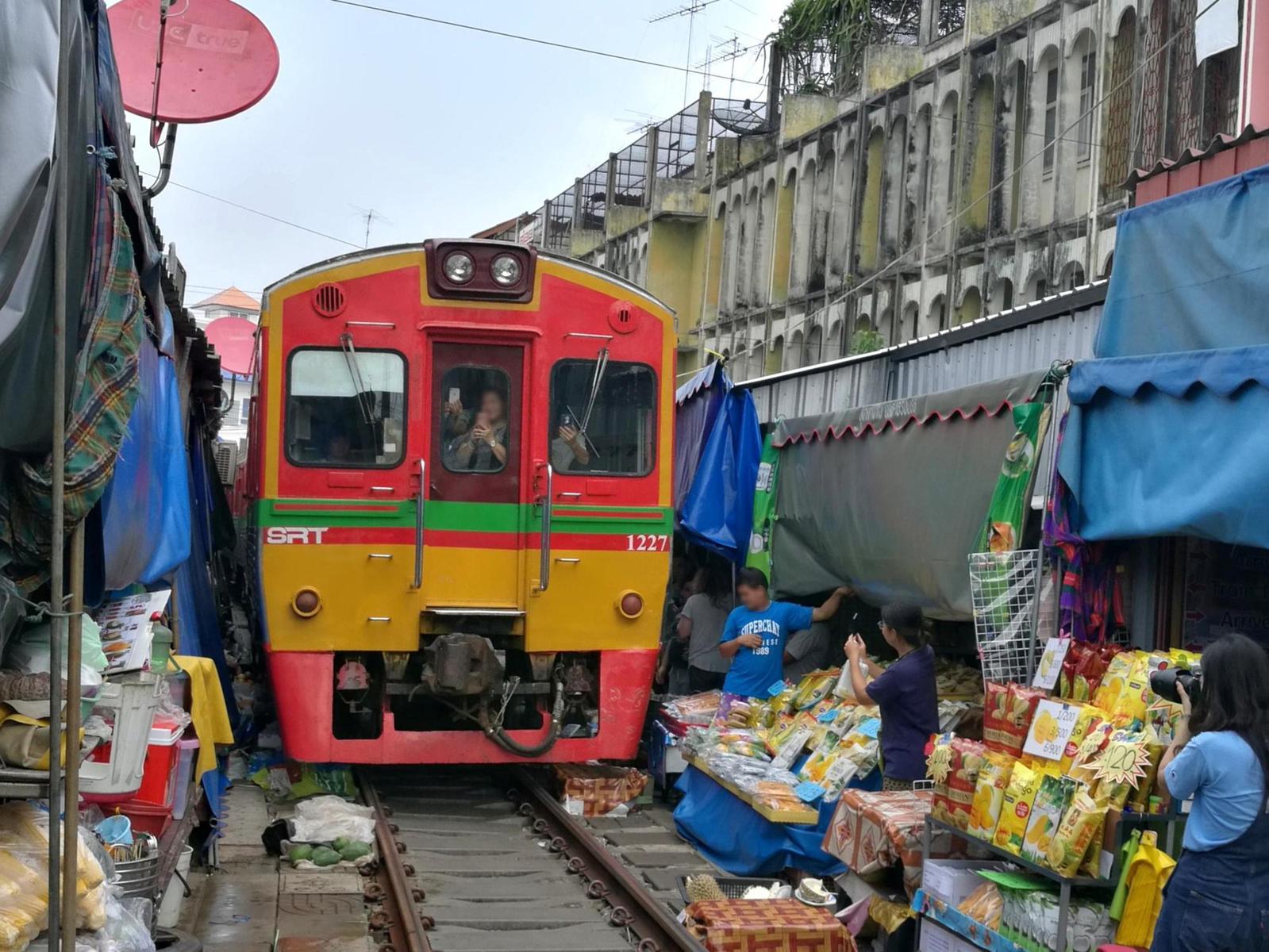}
{From the child in blue's viewpoint, where is the person in gray beneath the
blue shelter?}
{A. front left \quad B. front right \quad C. left rear \quad D. right rear}
{D. right rear}

\begin{tracebox}{failbg}{failframe}{Full-history replay}
\textbf{Evidence acquisition 1}
\begin{traceitems}
  \item \textbf{Source}\quad One crop localizes the child in blue and another
  localizes the gray-clothed person beneath the shelter.
  \item \textbf{Observation}\quad The perspective tool places the gray-clothed
  person behind and to the right of the child.
  \item \textbf{Candidate}\quad D. right rear.
  \item \textbf{Verification}\quad The first review is unavailable, so the
  baseline continues searching instead of returning the candidate.
\end{traceitems}

\smallskip
\textbf{Repeated search}
\begin{traceitems}
  \item \textbf{Source}\quad Later perspective and geometry calls reuse the
  same two subject crops.
  \item \textbf{Observation}\quad The accumulated sequence mixes the original
  right-rear result with image-plane left/right descriptions.
  \item \textbf{Candidate}\quad The baseline eventually returns C. left rear.
\end{traceitems}

\smallskip
\textbf{Terminal context}\quad Clothing descriptions, perspective output, and
geometric feedback remain in one sequence, leaving the final call to recover
which person defines the viewpoint.

\smallskip
\textbf{Model output}\quad
\textcolor{failframe}{\textbf{C. left rear $\times$}}
\end{tracebox}

\begin{tracebox}{successbg}{successframe}{ESTA-Mem source-resolved replay}
\textbf{Task binding}
\begin{traceitems}
  \item $T_1$ binds the child in blue as viewpoint anchor and $T_2$ binds the
  person in gray as the target.
  \item Their occurrence identities remain separate and connected to the
  original image regions.
\end{traceitems}

\smallskip
\textbf{Audited update}
\begin{traceitems}
  \item The right-rear relation remains attached to the child-as-anchor and
  person-as-target ordering.
  \item Candidate D is evaluated under that same task-bound state and accepted
  by the Verifier before unrelated geometry descriptions can replace it.
\end{traceitems}

\smallskip
\textbf{Compiled terminal view}
\begin{tracecode}{successbg}
State    S1 [two subjects localized]\\
Source   Pchild,Pperson -> E1 -> T1,T2\\
Ledger   D [right-rear relation] -> D [verified]
\end{tracecode}

\smallskip
\textbf{Model output}\quad
\textcolor{successframe}{\textbf{D. right rear $\checkmark$}}
\end{tracebox}

\clearpage
\subsection*{Case 5: Replacing an unsupported ordering judgment}
\caseprompt{TreeBench}{}
{Among the trees behind the pink sign, which is the shortest from left to
right?}
{A. first tree \quad B. second tree \quad C. third tree \quad D. fourth tree}
{D. fourth tree}

\begin{tracebox}{failbg}{failframe}{Full-history replay}
\textbf{Evidence acquisition 1}
\begin{traceitems}
  \item \textbf{Source}\quad A crop localizes the pink sign and the tree group.
  \item \textbf{Observation}\quad The trees are positioned above the sign.
  \item \textbf{Candidate}\quad C. third tree.
  \item \textbf{Verification}\quad DISPUTE. The observation identifies the
  group but does not establish relative height.
\end{traceitems}

\smallskip
\textbf{Evidence acquisition 2}
\begin{traceitems}
  \item \textbf{Source}\quad A later whole-image reasoning call revisits the
  tree group.
  \item \textbf{Observation}\quad It identifies the second tree from the left
  as shortest.
  \item \textbf{Candidate}\quad B. second tree.
\end{traceitems}

\smallskip
\textbf{Terminal context}\quad The raw chronology presents observations,
candidate mentions, and audit feedback in one undifferentiated sequence.

\smallskip
\textbf{Model output}\quad
\textcolor{failframe}{\textbf{B. second tree $\times$}}
\end{tracebox}

\begin{tracebox}{successbg}{successframe}{ESTA-Mem source-resolved replay}
\textbf{Task binding}
\begin{traceitems}
  \item $T_1$ binds the pink sign and $T_2$ binds the trees behind it.
  \item Every observation retains its source crop, task target, occurrence ID,
  and audit state.
\end{traceitems}

\smallskip
\textbf{Audited update}
\begin{traceitems}
  \item $E_1$ is linked to $T_2$. Candidate C is preserved with state
  \textit{Disputed}.
  \item A later reasoning observation $E_2$ identifies the rightmost visible
  tree as shortest. It is linked to the question and $T_2$, then admitted.
  Candidate D is evaluated under this updated state.
\end{traceitems}

\smallskip
\textbf{Compiled terminal view}
\begin{tracecode}{successbg}
State    S1 -> S2\\
Source   Ptree -> E2 -> T2\\
Ledger   C [disputed] -> D [verified after E2]
\end{tracecode}

\smallskip
\textbf{Model output}\quad
\textcolor{successframe}{\textbf{D. fourth tree $\checkmark$}}
\end{tracebox}

\clearpage
\subsection*{Case 6: Combining ordinal reference with attribute reading}
\caseprompt{TreeBench}{}
{What color is the basket of the second bicycle from right to left?}
{A. white \quad B. black \quad C. blue \quad D. pink}
{B. black}

\begin{tracebox}{failbg}{failframe}{Full-history replay}
\textbf{Evidence acquisition}
\begin{traceitems}
  \item \textbf{Source}\quad A crop localizes the basket of the second bicycle
  under the requested right-to-left ordering.
  \item \textbf{Observation}\quad The reasoner describes the localized basket
  as white.
  \item \textbf{Candidate}\quad B. black is submitted from the running context.
  \item \textbf{Verification}\quad DISPUTE. The baseline review entails A.
  white and returns that option.
\end{traceitems}

\smallskip
\textbf{Terminal context}
\begin{traceitems}
  \item \textbf{Source}\quad The target crop, ordinal phrase, reasoner text,
  and answer proposal are presented in one chronological sequence.
  \item \textbf{Observation}\quad The selected bicycle occurrence is not
  carried as a separate task-bound record at the final read.
  \item \textbf{Candidate}\quad A. white becomes the terminal answer.
\end{traceitems}

\smallskip
\textbf{Model output}\quad
\textcolor{failframe}{\textbf{A. white $\times$}}
\end{tracebox}

\begin{tracebox}{successbg}{successframe}{ESTA-Mem source-resolved replay}
\textbf{Task binding}
\begin{traceitems}
  \item $T_1$ binds the right-to-left bicycle ordering and $T_2$ binds the
  basket of the selected second bicycle.
  \item Each bicycle and basket retains a distinct occurrence ID and source
  region.
\end{traceitems}

\smallskip
\textbf{Audited update}
\begin{traceitems}
  \item $E_1$ is linked to the question and the selected-bicycle task target,
  so the crop and ordinal referent remain one record.
  \item The Verifier independently checks Candidate B against that localized
  target and accepts B. black as the task answer.
\end{traceitems}

\smallskip
\textbf{Compiled terminal view}
\begin{tracecode}{successbg}
State    S1 -> S2\\
Source   Pbicycle -> E1 -> T1,T2\\
Ledger   B [task-bound candidate] -> B [verified]
\end{tracecode}

\smallskip
\textbf{Model output}\quad
\textcolor{successframe}{\textbf{B. black $\checkmark$}}
\end{tracebox}

\clearpage
\subsection*{Case 7: Keeping a count attached to its ordering scope}
\caseprompt{TreeBench}{}
{From right to left, which is the first flag on the left side of the
streetlight?}
{A. first \quad B. second \quad C. third \quad D. fourth}
{C. third}

\begin{tracebox}{failbg}{failframe}{Full-history replay}
\textbf{Evidence acquisition}
\begin{traceitems}
  \item \textbf{Source}\quad A crop localizes the streetlight and nearby flags.
  \item \textbf{Observation}\quad Four flags are visible in the selected area.
  \item \textbf{Candidate}\quad C. third.
  \item \textbf{Verification}\quad The observation is accepted, while the
  baseline Verifier entails D. fourth.
\end{traceitems}

\smallskip
\textbf{Later reasoning}
\begin{traceitems}
  \item \textbf{Source}\quad The same image is reread after the initial
  candidate is rejected.
  \item \textbf{Observation}\quad A natural-language description identifies
  the flag closest to the streetlight on its left.
  \item \textbf{Candidate}\quad D. fourth is retained as the final answer.
\end{traceitems}

\smallskip
\textbf{Terminal context}\quad Count, spatial scope, and traversal order appear
as separate records, so the count is mapped directly to an answer option.

\smallskip
\textbf{Model output}\quad
\textcolor{failframe}{\textbf{D. fourth $\times$}}
\end{tracebox}

\begin{tracebox}{successbg}{successframe}{ESTA-Mem source-resolved replay}
\textbf{Task binding}
\begin{traceitems}
  \item $T_1$ binds the streetlight, $T_2$ binds the flags on its left, and
  $T_3$ binds the right-to-left ordering rule.
  \item The count remains attached to the region and ordering scope that
  produced it.
\end{traceitems}

\smallskip
\textbf{Audited update}
\begin{traceitems}
  \item The four localized flags, the streetlight crop, and the count remain
  attached to the same scoped state.
  \item Candidate C is read under the right-to-left task binding and is
  accepted by the Verifier in that state.
\end{traceitems}

\smallskip
\textbf{Compiled terminal view}
\begin{tracecode}{successbg}
State    S1 [four scoped flags]\\
Source   Pflags -> E1 -> T1,T2,T3\\
Ledger   C [ordered count] -> C [verified]
\end{tracecode}

\smallskip
\textbf{Model output}\quad
\textcolor{successframe}{\textbf{C. third $\checkmark$}}
\end{tracebox}

\clearpage
\subsection*{Case 8: Revising a location after review}
\caseprompt{TreeBench}{}
{Where are the four potted plants in the foreground?}
{A. patch by the wall \quad B. foreground grass \quad
C. garden bed behind the grass \quad D. patch right of the stairs}
{C. garden bed behind the grass}

\begin{tracebox}{failbg}{failframe}{Full-history replay}
\textbf{Evidence acquisition}
\begin{traceitems}
  \item \textbf{Source}\quad A crop localizes the four potted plants in the
  foreground.
  \item \textbf{Observation}\quad The crop is available to the final decision,
  but the named location alternatives remain to be resolved.
  \item \textbf{Candidate}\quad A. patch by the wall.
  \item \textbf{Verification}\quad The full-history run accepts Candidate A.
\end{traceitems}

\smallskip
\textbf{Terminal context}
\begin{traceitems}
  \item \textbf{Source}\quad The target crop and four textual location options
  remain in the raw chronology.
  \item \textbf{Observation}\quad No explicit record connects the plant group
  to the grass boundary and garden-bed alternative.
  \item \textbf{Candidate}\quad A. patch by the wall remains terminal.
\end{traceitems}

\smallskip
\textbf{Model output}\quad
\textcolor{failframe}{\textbf{A. patch by the wall $\times$}}
\end{tracebox}

\begin{tracebox}{successbg}{successframe}{ESTA-Mem source-resolved replay}
\textbf{Task binding}
\begin{traceitems}
  \item $T_1$ binds the four potted plants and $T_2$ binds their requested
  location among the named regions.
  \item The wall, grass boundary, and garden bed retain separate source-linked
  occurrences.
\end{traceitems}

\smallskip
\textbf{Audited update}
\begin{traceitems}
  \item Candidate A is stored with the localized plant state and then marked
  rejected when the Verifier entails C.
  \item Candidate C is written as a new answer state and accepted on the next
  review, preserving the revision instead of returning to A.
\end{traceitems}

\smallskip
\textbf{Compiled terminal view}
\begin{tracecode}{successbg}
State    S1 [plant crop localized]\\
Source   Pplant -> T1,T2\\
Ledger   A [rejected] -> C [verified]
\end{tracecode}

\smallskip
\textbf{Model output}\quad
\textcolor{successframe}{\textbf{C. garden bed behind the grass $\checkmark$}}
\end{tracebox}

\clearpage
\subsection*{Case 9: Delivering an accepted attribute to the answering role}
\caseprompt{TreeBench}{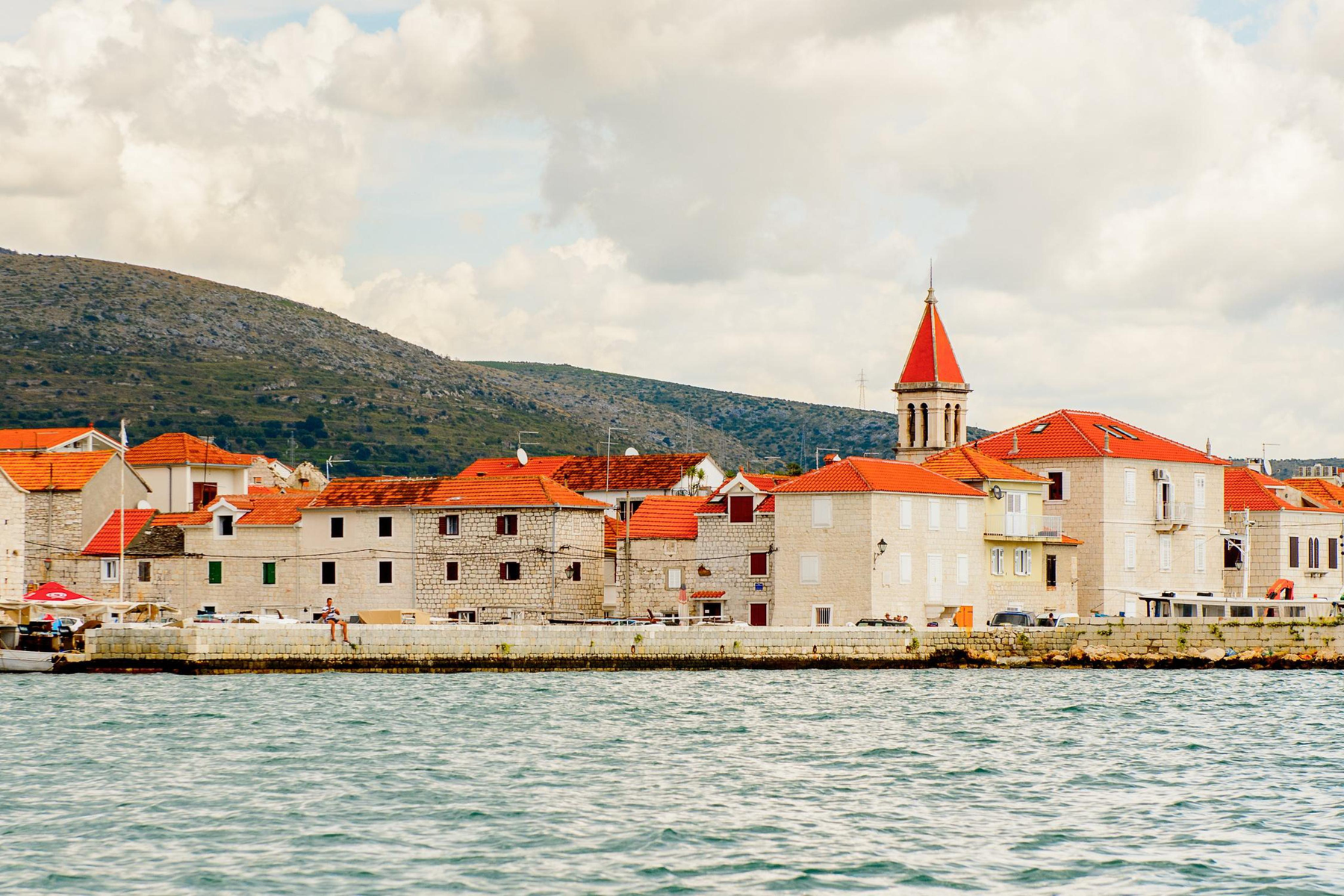}
{What color are the clothes worn by the man sitting on the bricks at the left?}
{A. black/white \quad B. dark blue/white \quad C. light/dark blue \quad
D. light blue/white stripes}
{B. dark blue/white}

\begin{tracebox}{failbg}{failframe}{Full-history replay}
\textbf{Evidence acquisition 1}
\begin{traceitems}
  \item \textbf{Source}\quad One crop localizes the seated man and another
  focuses on his clothing.
  \item \textbf{Observation}\quad The clothes appear dark blue and white.
  \item \textbf{Candidate}\quad B. dark blue/white.
  \item \textbf{Verification}\quad The observation is visually consistent with
  the requested person.
\end{traceitems}

\smallskip
\textbf{Candidate review}
\begin{traceitems}
  \item \textbf{Source}\quad The same clothing observation is reviewed against
  the submitted option.
  \item \textbf{Observation}\quad The baseline review reinterprets the stripes
  as black and white.
  \item \textbf{Candidate}\quad A. black/white becomes terminal.
\end{traceitems}

\smallskip
\textbf{Terminal context}\quad Both attribute statements remain adjacent in
the chronological record without one stable subject--source--review chain.

\smallskip
\textbf{Model output}\quad
\textcolor{failframe}{\textbf{A. black/white $\times$}}
\end{tracebox}

\begin{tracebox}{successbg}{successframe}{ESTA-Mem source-resolved replay}
\textbf{Task binding}
\begin{traceitems}
  \item $T_1$ binds the seated man and $T_2$ binds the clothing color requested
  for that person.
  \item The person crop and clothing crop remain distinct but linked
  occurrences.
\end{traceitems}

\smallskip
\textbf{Audited update}
\begin{traceitems}
  \item $E_1$ links the dark-blue-and-white attribute to $T_1$ and $T_2$ and is
  retained as an accepted observation.
  \item The observation is linked to the question, $T_1$, and $T_2$, then
  admitted. Candidate B is accepted under the same subject-specific record.
\end{traceitems}

\smallskip
\textbf{Compiled terminal view}
\begin{tracecode}{successbg}
State    S1 -> S2\\
Source   Pman -> E1 -> T1,T2\\
Ledger   B [supported by E1] -> B [verified]
\end{tracecode}

\smallskip
\textbf{Model output}\quad
\textcolor{successframe}{\textbf{B. dark blue/white $\checkmark$}}
\end{tracebox}

\clearpage
\subsection*{Case 10: Comparing distances across three linked regions}
\caseprompt{TreeBench}{}
{Is the green tree nearer to the leafless tree or to the T-junction road?}
{A. nearer the leafless tree \quad B. equidistant \quad
C. farther from the leafless tree than from the road \quad
D. the road is nearer to the leafless tree}
{C. farther from the leafless tree than from the road}

\begin{tracebox}{failbg}{failframe}{Full-history replay}
\textbf{Evidence acquisition 1}
\begin{traceitems}
  \item \textbf{Source}\quad Separate crops localize the green tree, leafless
  tree, and T-junction road.
  \item \textbf{Observation}\quad The green tree initially appears nearer to
  the leafless tree.
  \item \textbf{Candidate}\quad A. nearer the leafless tree.
  \item \textbf{Verification}\quad DISPUTE. The comparison does not preserve
  all three reference regions in one geometric state.
\end{traceitems}

\smallskip
\textbf{Candidate review}
\begin{traceitems}
  \item \textbf{Source}\quad The same three localized regions are presented to
  the Verifier.
  \item \textbf{Observation}\quad The full-history run accepts the first
  pairwise interpretation.
  \item \textbf{Candidate}\quad A. nearer the leafless tree remains terminal.
\end{traceitems}

\smallskip
\textbf{Terminal context}\quad The initial and revised pairwise comparisons
remain distributed across the raw history, and the final call returns to the
first relation.

\smallskip
\textbf{Model output}\quad
\textcolor{failframe}{\textbf{A. nearer the leafless tree $\times$}}
\end{tracebox}

\begin{tracebox}{successbg}{successframe}{ESTA-Mem source-resolved replay}
\textbf{Task binding}
\begin{traceitems}
  \item $T_1$ binds the green tree, $T_2$ the leafless tree, and $T_3$ the
  T-junction road.
  \item The requested comparison keeps $T_1$ as subject and $T_2,T_3$ as the
  two reference alternatives.
\end{traceitems}

\smallskip
\textbf{Audited update}
\begin{traceitems}
  \item Candidate A is kept with the three-region comparison and marked
  rejected when the Verifier entails C.
  \item Candidate C is then recorded as a separate answer state and accepted
  under the same three task referents.
\end{traceitems}

\smallskip
\textbf{Compiled terminal view}
\begin{tracecode}{successbg}
State    S1 [three regions localized]\\
Source   Ptree,Proad -> E1 -> T1,T2,T3\\
Ledger   A [rejected] -> C [verified]
\end{tracecode}

\smallskip
\textbf{Model output}\quad
\textcolor{successframe}{\textbf{C. farther from the leafless tree $\checkmark$}}
\end{tracebox}

\end{document}